\pdfoutput=1
\documentclass[11pt]{article}

\usepackage[preprint]{acl}

\usepackage{times}
\usepackage{latexsym}
\usepackage[T1]{fontenc}
\usepackage[utf8]{inputenc}
\usepackage{microtype}
\usepackage{inconsolata}
\usepackage{graphicx}
\usepackage{multirow}
\usepackage{CJKutf8}
\usepackage{textcomp}
\usepackage{array}
\usepackage{tabularx}
\usepackage{colortbl}

\usepackage{algorithm}
\usepackage{algorithmic}
\usepackage{amssymb}
\usepackage{amsmath}

\usepackage{newfloat}
\usepackage{listings}

\DeclareCaptionStyle{ruled}{labelfont=normalfont,labelsep=colon,strut=off}

\usepackage{booktabs}

\newsavebox{\apptabbox}
\newcommand{\fitcolumn}[2][\columnwidth]{%
  \sbox{\apptabbox}{#2}%
  \ifdim\wd\apptabbox>#1
    \resizebox{#1}{!}{\usebox{\apptabbox}}%
  \else
    \usebox{\apptabbox}%
  \fi}

\usepackage{tikz}
\usetikzlibrary{arrows.meta,positioning,decorations.pathreplacing,calc}

\usepackage{xcolor}

\DeclareRobustCommand{\ext}[1]{#1}
\newcommand{\extgroup}[1]{\multicolumn{#1}{l}{\textit{External references.} (\textbf{No Data-matched})} \\}
\newcommand{\bb}[1]{{\setlength{\fboxsep}{0.6pt}\colorbox{red!22}{#1}}}

\title{BPEByte: Reusing BPE Vocabulary Priors for Robust Patching \\ in Hierarchical Byte-Level Language Models}

\author{
  Hyunwoong Bae\thanks{Equal contribution.} \qquad Jihwan Kwak\footnotemark[1] \qquad Taesup Moon\thanks{Corresponding author.} \\
  Seoul National University \\
  \texttt{\{hwbae0326, kkwakzi, tsmoon\}@snu.ac.kr}
}

\DeclareRobustCommand{\zwff}{\texttt{0xFF}}

\begin{document}

\maketitle

\begin{abstract}
Modern language models use Byte Pair Encoding (BPE) tokens as both input and prediction units, which makes their behavior depend on tokenizer-specific segmentation and causes sensitivity to prompt boundaries and character-level perturbations.
Hierarchical byte-level models avoid this issue by operating on raw bytes while grouping them into patches for global processing.
However, they typically place patch boundaries either with learned parsers based on hidden states or with heuristic rules based on whitespace.
The former requires a neural forward pass to determine boundaries, whereas the latter is brittle under perturbation and requires a separate rule for text without word delimiters.
As an alternative, we introduce BPEByte, a byte-level language model that repurposes a pretrained BPE vocabulary solely as a statistical prior for patch boundaries.
Its parser, OnlineBPE, walks a byte trie built from this vocabulary and commits boundaries causally with $\mathcal{O}(1)$ CPU work per byte.
At the $1$B-parameter scale, BPEByte matches a subword Transformer on downstream and retrieval benchmarks, and mitigates the perturbation-specific weaknesses of its matched counterparts.
It also applies to Chinese and genomic sequences without handcrafted segmentation rules.

\end{abstract}

\section{Introduction}
\label{sec:intro}

\begin{figure}[t!]
\centering
\includegraphics[width=0.85\linewidth, trim=0.0 15.5 0.0 0.3, clip]{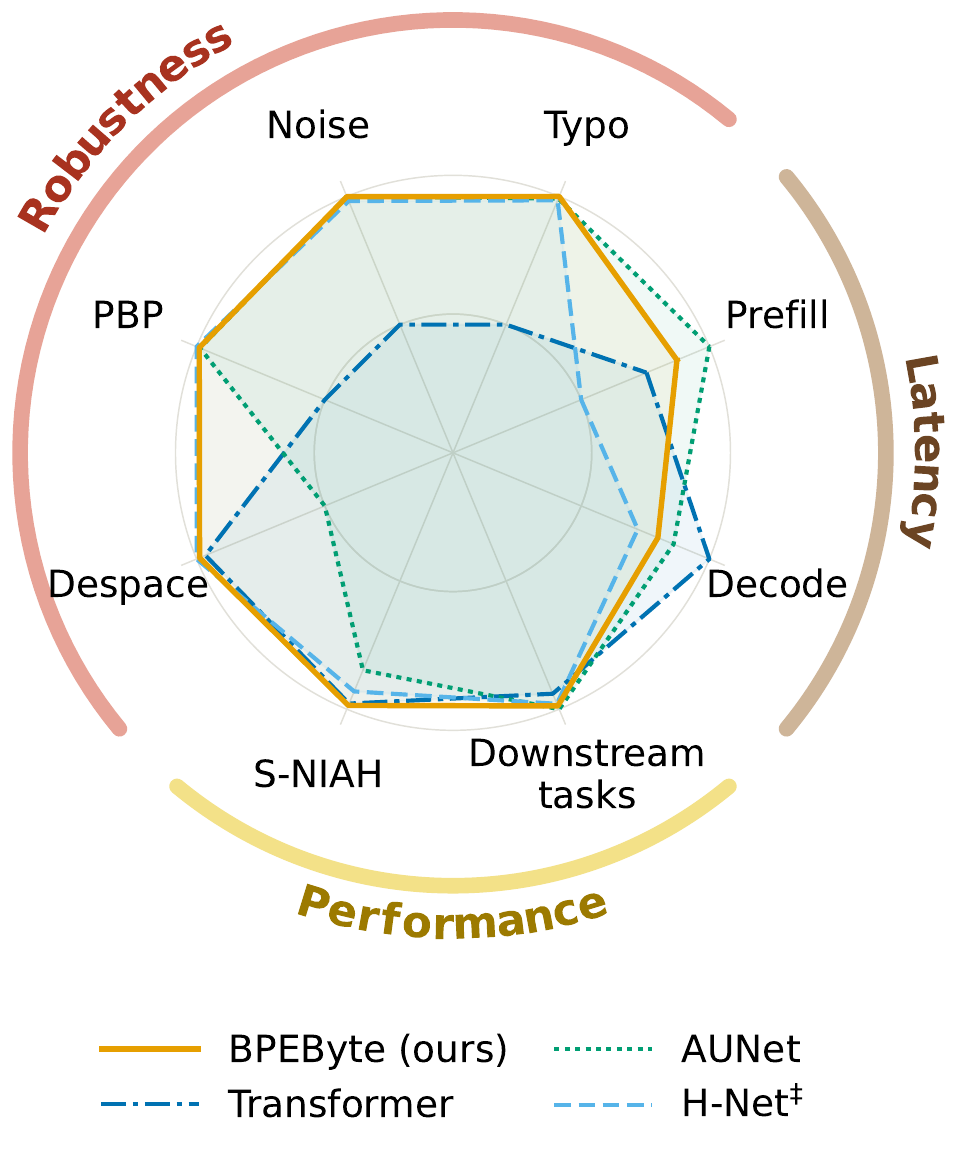}
\caption{\textbf{Robustness, performance, and latency comparison.} \emph{Robustness} measures performance under input perturbations, \emph{Performance} reports mean accuracy on downstream and S-NIAH retrieval tasks, and \emph{Latency} reports the speed of prefill and decoding. Larger radii indicate better performance. Axes are normalized; exact values appear in Tables~\ref{tab:main_robust} and~\ref{tab:latency}. The three models use matched training settings; $^{\ddagger}$H-Net is an external reference trained at a larger, unmatched setting. BPEByte is competitive on all three, while others fall behind on at least one.}
\label{fig:radar}
\end{figure}
\vspace{-10pt}

Modern autoregressive language models such as GPT, Qwen, and Llama~\cite{radford2019gpt2, brown2020gpt3, achiam2023gpt4, qwen, dubey2024llama3} use Byte Pair Encoding (BPE) tokenizers~\cite{gage1994bpe, sennrich2016neural} to map text into
discrete tokens which the model both reads and predicts.
BPE constructs its \emph{vocabulary} by repeatedly merging frequently co-occurring adjacent units, and the resulting vocabulary serves as an inductive bias by encoding corpus-derived statistics.
However, tokenization applies the \emph{merge rules} recorded during this process as a fixed mapping from text to tokens. Since the model operates on the resulting tokens, character-level perturbations can alter tokenization and cause boundary artifacts such as prompt-boundary shifts and partial-token failures~\cite{PBP,partialtoken, tokenizationrobustness, BLT}.

Byte-level language models~\cite{yu2024megabyte, spacebyte, BLT, HNet, AUNet} offer an alternative by operating directly on raw bytes,
thereby removing this fixed text-to-token mapping.
Since byte sequences are much longer than token sequences, recent byte-level language models use hierarchical architectures that aggregate bytes into patches before the computationally expensive global Transformer.
These models have made substantial progress toward matching subword Transformers on downstream tasks while improving robustness to input perturbations~\cite{BLT, AUNet}.
However, static patching rules such as fixed strides or whitespace~\cite{yu2024megabyte, spacebyte, AUNet} have limited coverage across perturbations and languages due to their predefined rules.
Neural parsers instead detect transitions using next-byte entropy~\cite{BLT} or hidden-state similarity~\cite{HNet}, but they incur additional latency or auxiliary loss.

These limitations motivate a third option: guiding patch boundaries with the corpus-level statistics encoded in a BPE vocabulary.
To this end, we propose \textbf{BPEByte}, a hierarchical byte-level language model that reuses BPE vocabularies for robust and efficient patching.
Inspired by dictionary-based compression~\cite{welch1984technique}, we design its parser, OnlineBPE, which treats the BPE vocabulary as a dictionary and identifies patch boundaries directly from input bytes through trie-based matching, without relying on a neural network. Unlike the tokenizer's own segmentation, whose boundaries can depend on later bytes, OnlineBPE parses over the prefix-closed set of all vocabulary prefixes, as LZW does, so it never revises a boundary and needs no boundary predictor or loss.
As shown in Figure~\ref{fig:radar}, at the $1$B parameter scale, BPEByte mitigates the perturbation-specific weaknesses of its data-matched counterparts: it degrades significantly less than AUNet without spaces and than the Transformer under noise and typos, and never significantly more than either. It also matches a subword Transformer on standard downstream and retrieval benchmarks. Finally, on Chinese and DNA, BPEByte matches the Transformer without a domain-specific rule. AUNet needs such a rule in each domain; on Chinese, a rule matched to BPEByte's patch length comes close in BPB and downstream accuracy but falls far behind in retrieval.

\section{Related Work}
\label{sec:related_work}

\subsection{Limitations of Subword Tokenization}
Most autoregressive language models use offline subword tokenizers such as BPE~\cite{sennrich2016neural}, which merge frequent byte sequences into multi-byte tokens to shorten sequences and reduce computation per byte.
However, models trained with these tokens show two limitations. First, their next-token distributions are distorted when a prompt ends with trailing whitespace~\cite{PBP} or within a token~\cite{partialtoken,athiwaratkun2024token}.
Second, they are sensitive to character-level perturbations~\cite{BLT,tokenizationrobustness} and struggle with character-level tasks such as counting the ``r''s in ``strawberry''~\cite{edman2024cute}.
Prior work corrects the distorted distributions at inference time without retraining by backing off to token-aligned boundaries~\cite{PBP,athiwaratkun2024token} or converting token-level distributions into byte-level ones~\cite{hayase2025sampling,phan2024tokenizationbias,vieira2024language}.
However, some of these corrections add substantial inference-time computation. Moreover, the model itself is still trained only on tokens, so the limitations on the character-level tasks remain.

\subsection{Hierarchical Byte-level Language Models}

Byte-level language models~\cite{xue2022byt5} take raw bytes as input and have no token boundaries. Because they do not rely on subword tokenization, these models are generally more robust to character-level perturbations.
However, byte sequences are much longer than subword sequences, increasing the computational cost of the Transformer~\cite{yu2024megabyte}.
To that end, hierarchical byte-level models~\cite{yu2024megabyte, spacebyte, BLT, AUNet, HNet} group bytes into patches and run a large global Transformer on the shorter patch sequence and small local modules on bytes. They differ mainly in where they place patch boundaries.
For example,
SpaceByte~\cite{spacebyte} and AUNet~\cite{AUNet} split at whitespace or word boundaries. This rule may transfer poorly to text without regular delimiters, such as Chinese or Japanese, unformatted code, non-linguistic sequences (\textit{e.g.,} DNA), or perturbed text.
In contrast, BLT~\cite{BLT} and H-Net~\cite{HNet}  depend on the output of a neural network: high next-byte entropy under a separately trained byte-level model for BLT, and low similarity between adjacent hidden states for H-Net.
Both require an extra mechanism: an entropy threshold for BLT and an auxiliary loss toward a target compression ratio for H-Net.
Closest to our work, \citet{nawrot2023dynamicpooling}, Bolmo~\citep{bolmo}, and \citet{dolga2025characters} take boundaries from a subword tokenizer. These boundaries depend on later bytes, so the models must learn to predict them with a boundary predictor and loss or an end-of-patch symbol in the output vocabulary. OnlineBPE uses only the vocabulary and computes each boundary from the bytes seen so far, so nothing is learned.

\section{Preliminaries}
\label{sec:preliminary}

\begin{figure}[t]
    \centering
    \includegraphics[width=\columnwidth]{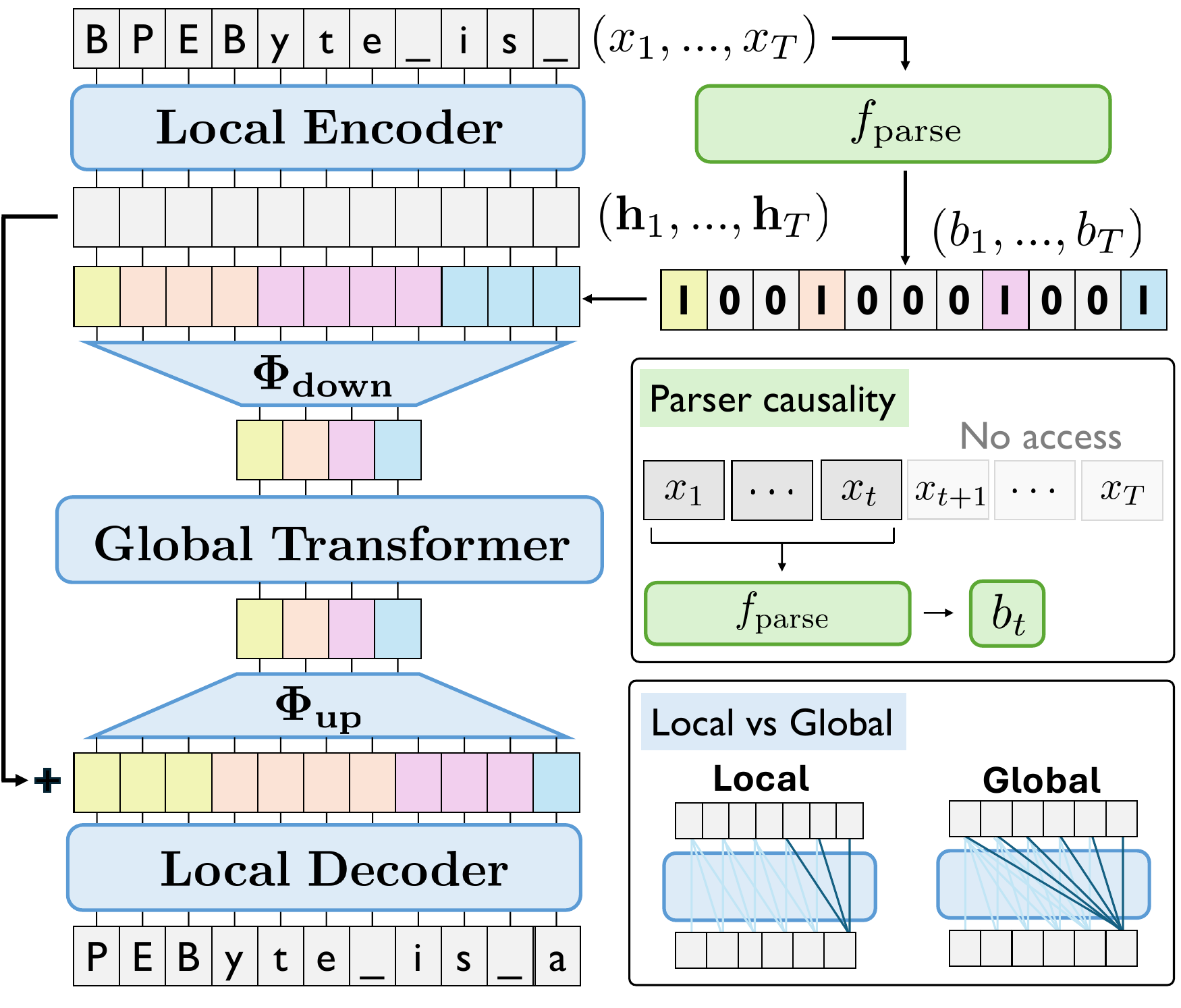}
    \caption{\textbf{Overview of the hierarchical byte-level architecture~\cite{BLT, AUNet}.}
    See Figure~\ref{fig:overall_BPEByte} for the detailed process.}
    \label{fig:small_overall}
\end{figure}

Hierarchical byte-level models typically consist of a local encoder, a global Transformer, and a local decoder (Figure~\ref{fig:small_overall}).
Here, we describe the architecture of AUNet~\citep{AUNet}, which BPEByte inherits, in detail.

Let $\mathcal{B} = \{0, 1, \dots, 255\}$ be the set of byte values and $\mathcal{B}^{+}$ the set of nonempty finite byte sequences.
We represent an input text as a byte stream $X = (x_1, \dots, x_T) \in \mathcal{B}^{+}$, where $T$ denotes its length.
For example, the string ``\texttt{BPEByte}'' is represented in UTF-8 as $X = (66, 80, 69, 66, 121, 116, 101)$.

Given $X$, the local encoder computes a byte-level representation $\mathbf{h}_t$ from $x_{\le t}$ using causal sliding-window attention. Boundary indicators $b_t \in \{0, 1\}$ then select the representations passed to global Transformer, which makes the model hierarchical.
{Let $p_1 < \dots < p_M$ be the positions $t \in \{1, \dots, T\}$ with $b_t = 1$ and $p_0 = 0$.
The bytes between consecutive boundaries form a patch $P_i = (x_{p_{i-1}+1}, \dots, x_{p_i})$.}\footnote{\label{fn:unclosed_suffix}If $b_T = 0$, the last bytes $(x_{p_M+1}, \dots, x_T)$ do not end at a boundary and thus do not form a patch during generation; the local decoder predicts them from the global output at $p_M$.}
The global Transformer processes the representations at the patch boundaries, $(\mathbf{h}_{p_1}, \ldots, \mathbf{h}_{p_M})$, using full causal attention.
To predict the next byte $x_{t+1}$, the local decoder adds $\mathbf{h}_t$ to the global Transformer output of the most recent patch that ends at or before $t$. Like the local encoder, it uses causal sliding-window attention (Figure~\ref{fig:small_overall}, bottom right).
Appendix~\ref{app:architecture} gives the detailed full process including the handling of special tokens such as BOS and EOS.

The boundary indicators $b_t$ play a central role in connecting these components: they decide which representations $\mathbf{h}_t$ from the local encoder are passed to the costly global Transformer.
Hierarchical byte-level models therefore differ mainly in the parser that sets these indicators.

Autoregressive generation imposes a further constraint. Bytes are generated one at a time, so the parser $f_{\text{parse}}$ must be \emph{causal}:
\begin{equation}
    b_t = f_{\text{parse}}(x_{\le t}) \in \{0, 1\},
    \label{eq:parse_func}
\end{equation}
so the decision $b_t$ does not change when later bytes arrive.
The next section introduces OnlineBPE, our causal parser that uses a BPE vocabulary to produce these boundary indicators.

\begin{figure*}[t]
\centering
\resizebox{\linewidth}{!}{%
\begin{tikzpicture}[
  >=Stealth,
  every node/.style={font=\footnotesize},
  trienode/.style={
    draw=black!75,
    rounded corners=2pt,
    minimum height=6mm,
    minimum width=8mm,
    inner xsep=4pt,
    inner ysep=2pt,
    font=\footnotesize\ttfamily
  },
  prevnode/.style={
    trienode,
    fill=orange!12,
    draw=orange!80!black
  },
  prevterminal/.style={
    prevnode,
    double,
    double distance=0.6pt
  },
  newnode/.style={
    trienode,
    fill=blue!10,
    draw=blue!65!black
  },
  newterminal/.style={
    newnode,
    double,
    double distance=0.6pt
  },
  rootnode/.style={
    trienode,
    fill=orange!15,
    double,
    double distance=0.6pt
  },
  prevedge/.style={
    line width=1pt,
    draw=orange!80!black
  },
  newedge/.style={
    line width=1pt,
    draw=blue!65!black
  },
  edgelbl/.style={
    font=\scriptsize\ttfamily,
    inner sep=1.5pt,
    fill=white
  },
  paneltitle/.style={
    font=\footnotesize\bfseries,
    align=center
  },
  note/.style={
    font=\scriptsize,
    align=center
  },
  walk1/.style={
    ->,
    line width=1pt,
    draw=orange!80!black,
    shorten >=2pt,
    shorten <=2pt
  },
  walk2/.style={
    ->,
    line width=1pt,
    draw=blue!65!black,
    shorten >=2pt,
    shorten <=2pt
  },
  stp/.style={
    font=\scriptsize\bfseries,
    inner sep=1pt
  }
]

\begin{scope}[shift={(0,0)}]
  \node[paneltitle] at (0,1.05) {(a) Empty trie};
  \node[trienode] (root0) at (0,0) {$\varepsilon$};

  \node[note,anchor=west,text=orange!80!black] at (-1.3,-1.7)
    {\tikz\node[prevnode,minimum size=3.4mm,inner sep=1pt]{};\ added by \texttt{BPE}};
  \node[note,anchor=west,text=blue!65!black] at (-1.3,-2.35)
    {\tikz\node[newnode,minimum size=3.4mm,inner sep=1pt]{};\ newly added nodes};
  \node[note,anchor=west,text=black!60] at (-1.3,-3.0)
    {\tikz\node[rootnode,minimum size=3.4mm,inner sep=1pt]{};\ vocabulary item};

  \node[note,text=black!60] at (0,-4.35) {$\mathcal{R}_0=\varnothing$};
\end{scope}

\begin{scope}[shift={(3.4,0)}]
  \node[paneltitle] at (0,1.05) {(b) After inserting \texttt{BPE}};
  \node[trienode] (root1) at (0,0) {$\varepsilon$};
  \node[prevnode] (B1) at (0,-1.2) {B};
  \node[prevnode] (BP1) at (0,-2.4) {BP};
  \node[prevterminal] (BPE1) at (0,-3.6) {BPE};

  \draw[prevedge] (root1) -- node[edgelbl,text=orange!80!black] {B} (B1);
  \draw[prevedge] (B1) -- node[edgelbl,text=orange!80!black] {P} (BP1);
  \draw[prevedge] (BP1) -- node[edgelbl,text=orange!80!black] {E} (BPE1);

  \node[note,text=black!60] at (0,-4.35) {$\mathcal{R}_1=\{\texttt{BPE}\}$};
\end{scope}

\begin{scope}[shift={(8.2,0)}]
  \node[paneltitle] at (0,1.05) {(c) After inserting \texttt{BPEto} \& \texttt{Byte}};
  \node[trienode] (root2) at (0,0) {$\varepsilon$};
  \node[prevnode] (B2) at (0,-0.9) {B};
  \node[prevnode] (BP2) at (-1.5,-1.8) {BP};
  \node[prevterminal] (BPE2) at (-1.5,-2.7) {BPE};

  \node[newnode] (BPEt2) at (-2.7,-3.6) {BPEt};
  \node[newterminal] (BPEto2) at (-1.05,-3.6) {BPEto};

  \node[newnode] (By2) at (1.5,-1.8) {By};
  \node[newnode] (Byt2) at (1.5,-2.7) {Byt};
  \node[newterminal] (Byte2) at (1.5,-3.6) {Byte};

  \draw[prevedge] (root2) -- node[edgelbl,text=orange!80!black] {B} (B2);
  \draw[prevedge] (B2) -- node[edgelbl,above left=-2pt,text=orange!80!black] {P} (BP2);
  \draw[prevedge] (BP2) -- node[edgelbl,text=orange!80!black] {E} (BPE2);

  \draw[newedge] (BPE2) -- node[edgelbl,above left=-2pt,text=blue!65!black] {t} (BPEt2);
  \draw[newedge] (BPEt2) -- node[edgelbl,text=blue!65!black] {o} (BPEto2);

  \draw[newedge] (B2) -- node[edgelbl,above right=-2pt,text=blue!65!black] {y} (By2);
  \draw[newedge] (By2) -- node[edgelbl,text=blue!65!black] {t} (Byt2);
  \draw[newedge] (Byt2) -- node[edgelbl,text=blue!65!black] {e} (Byte2);

  \node[note,text=black!60] at (0,-4.35) {$\mathcal{R}_2=\{\texttt{BPE},\texttt{BPEto},\texttt{Byte}\}$};
\end{scope}

\begin{scope}[shift={(14.6,0)}]
  \node[paneltitle] at (1.2,1.05) {(d) Trie traversal on \texttt{BPEByte}};

  \node[trienode] (root) at (0,0) {$\varepsilon$};
  \node[trienode] (B) at (0,-0.9) {B};
  \node[trienode] (BP) at (-1.5,-1.8) {BP};
  \node[rootnode] (BPE) at (-1.5,-2.7) {BPE};
  \node[trienode] (BPEt) at (-2.7,-3.6) {BPEt};
  \node[rootnode] (BPEto) at (-1.05,-3.6) {BPEto};

  \node[trienode] (By) at (1.5,-1.8) {By};
  \node[trienode] (Byt) at (1.5,-2.7) {Byt};
  \node[rootnode] (Byte) at (1.5,-3.6) {Byte};

  \draw (root) -- node[edgelbl] {B} (B);
  \draw (B) -- node[edgelbl,above left=-2pt] {P} (BP);
  \draw (BP) -- node[edgelbl] {E} (BPE);
  \draw (BPE) -- node[edgelbl,above left=-2pt] {t} (BPEt);
  \draw (BPEt) -- node[edgelbl] {o} (BPEto);
  \draw (B) -- node[edgelbl,above right=-2pt] {y} (By);
  \draw (By) -- node[edgelbl] {t} (Byt);
  \draw (Byt) -- node[edgelbl] {e} (Byte);

  \draw[walk1] (root.west) to[bend right=22] node[stp,left=1pt] {1:\,\texttt{B}} (B.north west);
  \draw[walk1] (B.west) to[bend right=13] node[stp,left=1pt] {2:\,\texttt{P}} (BP.north west);
  \draw[walk1] (BP.west) to[bend right=12] node[stp,left=1pt] {3:\,\texttt{E}} (BPE.north west);
  \draw[walk1] (BPE.west) to[bend left=100,looseness=1.25] node[stp,left=1pt] {4:\,\texttt{B}} (root.west);

  \draw[walk2] (root.east) to[bend left=22] node[stp,right=1pt] {4:\,\texttt{B}} (B.north east);
  \draw[walk2] (B.east) to[bend left=13] node[stp,right=1pt] {5:\,\texttt{y}} (By.north east);
  \draw[walk2] (By.east) to[bend left=12] node[stp,right=1pt] {6:\,\texttt{t}} (Byt.north east);
  \draw[walk2] (Byt.east) to[bend left=12] node[stp,right=1pt] {7:\,\texttt{e}} (Byte.north east);

  \begin{scope}[shift={(4.5,0)}]
    \node[font=\footnotesize] at (0,0.35) {input};
    \foreach \i/\b in {0/B, 1/P, 2/E, 3/B, 4/y, 5/t, 6/e}{
      \node[draw=black!70,minimum size=5.2mm,inner sep=0pt,font=\footnotesize\ttfamily]
        (t\i) at (0,-0.25-0.55*\i) {\b};
    }
    \node[draw=red!70!black,line width=1.1pt,fill=yellow!35,minimum size=5.2mm,inner sep=0pt,font=\footnotesize\ttfamily] at (t3) {B};

    \node[font=\footnotesize] at (0.75,0.35) {$b_t$};
    \foreach \i/\v in {0/0, 1/0, 2/0, 3/1, 4/0, 5/0, 6/0}{
      \node[draw=black!70,minimum size=5.2mm,inner sep=0pt,font=\footnotesize\ttfamily]
        (b\i) at (0.75,-0.25-0.55*\i) {\v};
    }
    \node[draw=red!70!black,line width=1.1pt,fill=yellow!35,minimum size=5.2mm,inner sep=0pt,font=\footnotesize\ttfamily] at (b3) {1};

    \draw[decorate,decoration={brace,amplitude=3pt},orange!80!black,line width=0.8pt]
      ($(t3.south west)+(-0.12,0.03)$) -- ($(t0.north west)+(-0.12,-0.03)$)
      node[midway,left=4pt,font=\scriptsize,text=orange!75!black] {$\langle\texttt{BPEB}\rangle$};

    \draw[decorate,decoration={brace,amplitude=3pt},blue!65!black,line width=0.8pt]
      ($(b4.north east)+(0.12,-0.03)$) -- ($(b6.south east)+(0.12,0.03)$)
      node[midway,right=4pt,font=\scriptsize,text=blue!60!black] {$\langle\texttt{yte}\rangle$};
  \end{scope}

  \node[note,text=black!60] at (1.2,-4.35)
    {\texttt{B} closes $\langle\texttt{BPEB}\rangle$ and restarts the traversal (\texttt{Byte})};
\end{scope}

\end{tikzpicture}%
}
\caption{\textbf{Construction and online traversal of the byte trie.}
(a)--(c): Starting from an empty trie, the vocabulary items \texttt{BPE}, \texttt{BPEto}, and \texttt{Byte} are inserted one node per byte. Single-byte vocabulary items are omitted for clarity.
(d): For the input \texttt{BPEByte}, the traversal consumes bytes 1--3 and reaches \texttt{BPE}; Node \texttt{BPE} has no child labeled \texttt{B}, so the match ends and byte 4 (\texttt{B}) closes the patch $\langle\texttt{BPEB}\rangle$ ($b_4 = 1$).
At the highlighted \texttt{B}, the current match ends: \texttt{B} closes the first patch and starts a new trie traversal, which matches \texttt{Byte}; since $b_7 = 0$, the trailing $\langle\texttt{yte}\rangle$ is an unclosed suffix rather than a closed patch (Footnote~\ref{fn:unclosed_suffix}). The $b_t$ column shows that $b_t=1$ only at this boundary byte.
}
\label{fig:bytetrie_parse}
\end{figure*}
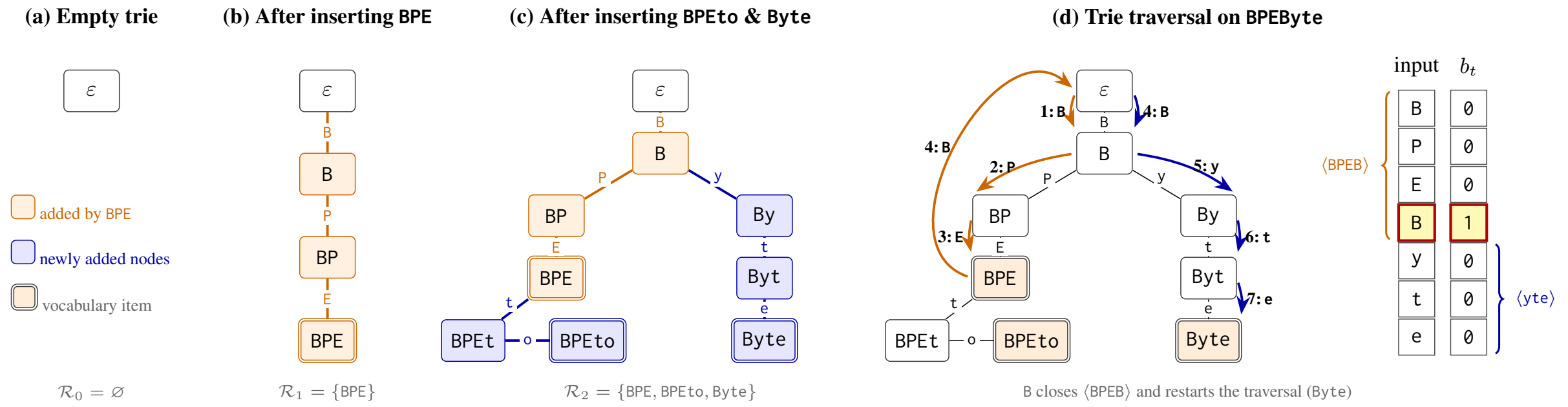

\section{Method}
\label{sec:method}
We introduce BPEByte, a hierarchical byte-level language model that reuses a BPE vocabulary solely to determine patch boundaries, while retaining bytes as the input and prediction units.
We first motivate this design and then describe OnlineBPE.

\subsection{Motivation: Boundaries from Dictionary Matching}
\label{sec:method_motivation}
Transitions in the input provide one basis for determining boundary indicators.
H-Net~\citep{HNet}, for example, detects them from the differences between adjacent hidden states.
Because this rule uses learned hidden states, the boundaries are known only after the local encoder forward pass, and their patch length is controlled during training by an auxiliary loss.
We instead draw on dictionary-based compression to determine boundaries only from the input bytes.

LZW~\citep{welch1984technique}, a representative dictionary-based compressor, maintains a dynamically constructed dictionary that can be represented as a trie and can identify transitions through dictionary matching.
With constant-time child lookup, matching proceeds one byte at a time in $\mathcal{O}(1)$. A match extends while each incoming byte follows an edge in the trie; when it cannot, the current match ends and a new one begins at that byte.
This parse never revises a boundary because LZW's dictionary is \emph{prefix-closed}: each entry extends an existing entry by one byte.
Although LZW builds its dictionary from the input itself, other dictionary-based compressors~\citep{alakuijala2018brotli, collet2018zstandard} demonstrate that a dictionary can instead be constructed in advance from an existing corpus, though they parse differently (LZ77).

A byte-level BPE tokenizer's vocabulary can serve as such a corpus-derived dictionary:
its vocabulary items are the frequent byte strings of the training corpus.
With this dictionary, a match ends where the input stops following a frequent byte string. A BPE vocabulary is not prefix-closed, so OnlineBPE parses over all prefixes of its items (Section~\ref{sec:bpe_root_greedy}).
We use only the vocabulary items and not the merge rules, because BPE tokenization is not causal: a later byte can change the segmentation of earlier bytes~\citep{rajaraman2024analysis}.

\subsection{OnlineBPE: A Causal Parser over a BPE Vocabulary}
\label{sec:bpe_root_greedy}
We instantiate this idea with OnlineBPE, a trie-based causal parser that uses only the items of a BPE vocabulary, not its merge rules. BPEByte retains the AUNet~\citep{AUNet} architecture while replacing its parser with OnlineBPE.

\paragraph{Byte-trie construction.}
Let $\mathcal{V}_{\mathrm{BPE}}$ be the vocabulary of a trained byte-level BPE tokenizer, excluding special tokens. We map {each vocabulary item $v$ to its byte sequence $\operatorname{Bytes}(v) \in \mathcal{B}^{+}$:}
\begin{equation}
    \mathcal{R} = \{ \operatorname{Bytes}(v) \mid v \in \mathcal{V}_{\mathrm{BPE}} \} \subset \mathcal{B}^{+}.
\end{equation}
Byte-level BPE vocabularies contain all 256 single bytes, {so a match can always restart at any byte.}

We store $\mathcal{R}$ in a byte trie whose edges are labeled by single bytes, inserting each vocabulary item one byte per node (Figure~\ref{fig:bytetrie_parse}(a)--(c)).
Each non-root node represents the byte string on its path from the root, so the non-root nodes correspond one-to-one to the prefix set of $\mathcal{R}$:
\begin{equation}
    \mathrm{Prefix}(\mathcal{R}) = \{ u \in \mathcal{B}^{+} \mid \exists\, r \in \mathcal{R} \text{ s.t.}\ u \preceq r \},
\end{equation}
where $u \preceq r$ means that $u$ is a prefix of $r$.
For example, after inserting \texttt{BPE}, \texttt{BPEto}, and \texttt{Byte} (Figure~\ref{fig:bytetrie_parse}(c)), the trie contains the node \texttt{BPEt}, which is a prefix of \texttt{BPEto} but not a vocabulary item.

\paragraph{OnlineBPE parsing.}
OnlineBPE reads $x_1, \dots, x_T$ one byte at a time and sets $b_t$ when $x_t$ arrives.
It maintains the current match $s_t$, starting from the empty string $s_0=()$.
At each step $t$, it tests whether appending the current byte $x_t$ keeps the match within the trie:
\begin{equation}
\begin{aligned}
    b_t &= \mathbf{1}\!\left[\, s_{t-1}\Vert (x_t) \notin \mathrm{Prefix}(\mathcal{R}) \,\right],\\
    s_t &=
    \begin{cases}
        s_{t-1} \Vert (x_t) & \text{if } b_t = 0 \\
        (x_t) & \text{if } b_t = 1
    \end{cases}
\end{aligned}
\label{eq:onlinebpe}
\end{equation}
where $\Vert$ denotes concatenation of byte sequences.
Thus, $b_t = 1$ at the first byte with which the trie cannot extend the current match.
This byte closes the current patch $P$ and also initializes the next match $s_t$.
Each patch therefore ends one byte after its match.
In Figure~\ref{fig:bytetrie_parse} (d), ``\texttt{BPEB}'' is not in $\mathrm{Prefix}(\mathcal{R})$, so $b_4 = 1$: the match ``\texttt{BPE}'' ends, ``\texttt{B}'' closes the patch ``\texttt{BPEB}'', and the next match restarts from ``\texttt{B}''.
{Algorithm~\ref{alg:onlinebpe} computes Equation~\ref{eq:onlinebpe} with the trie. The current node $n$ represents $s_{t-1}$, so the test $s_{t-1} \Vert (x_t) \in \mathrm{Prefix}(\mathcal{R})$ reduces to checking whether $n$ has a child labeled $x_t$.
Each step follows one trie edge in $\mathcal{O}(1)$ time and uses only $x_{\le t}$, so OnlineBPE is causal (Equation~\ref{eq:parse_func}). }

\paragraph{Comparison with MaxMatch.}
MaxMatch in WordPiece~\citep{bert, maxmatch, maxmatchfast} also follows the longest match, but when the match ends, it backs off to the longest existing vocabulary item and restarts after it.
OnlineBPE does not back off: it restarts at $x_t$, even when the preceding match $s_{t-1}$ is only a prefix of an entry in $\mathcal{R}$ and is not itself in $\mathcal{V}_{\mathrm{BPE}}$. The back-off fixes an earlier boundary only after reading a later byte, so MaxMatch, like the tokenizer itself, is not causal. Appendix~\ref{app:maxmatch} compares the two parsers in detail.

\begin{algorithm}[t]
\caption{OnlineBPE parsing}
\label{alg:onlinebpe}
\begin{algorithmic}[1]
\REQUIRE Byte stream $x_{1:T}$; byte trie of $\mathcal{R}$ with root $n_0$ (node $\varepsilon$ in Figure~\ref{fig:bytetrie_parse})
\ENSURE Boundary indicators $b_{1:T}$
\STATE $n \gets n_0$
\FOR{$t = 1, \dots, T$}
    \IF{$\textsc{Child}(n, x_t) \neq \varnothing$}
        \STATE $n \gets \textsc{Child}(n, x_t)$;\ \ $b_t \gets 0$
    \ELSE
        \STATE $n \gets \textsc{Child}(n_0, x_t)$;\ \ $b_t \gets 1$ \COMMENT{restart}
    \ENDIF
\ENDFOR
\RETURN $b_{1:T}$
\end{algorithmic}
\end{algorithm}

\section{Experiments}
\label{sec:experiments}

We evaluate BPEByte against representative subword- and byte-level baselines on downstream tasks and targeted robustness tests. Our goal is not only to compare downstream performance, but also to assess robustness.
We further demonstrate the applicability of BPEByte by extending it to Chinese text and DNA sequences.

\begin{table}[t]
\centering
\caption{\textbf{Examples of the robustness perturbations.} \textit{Noise} (random casing shown) and \textit{Typo} (character swap shown) each have several variants; \textit{PBP} keeps the bytes and moves the prompt--answer cut ($|$). Full examples are given in Appendix~\ref{app:suite_examples}.}
\label{tab:perturb_examples}
\small
\setlength{\tabcolsep}{4pt}
\begin{tabular}{l|l}
\toprule
\textbf{Perturbation} & \textbf{Example} \\
\midrule
Clean   & \texttt{A woman walks into the kitchen\ldots} \\
PBP     & \texttt{answer is$|$\textvisiblespace blue} $\rightarrow$ \texttt{answer is\textvisiblespace$|$blue} \\
Noise   & \texttt{A wOmAN WALKS INto ThE KITChEn\ldots} \\
Typo    & \texttt{A woman wakls into the kitchen\ldots} \\
Despace & \texttt{Awomanwalksintothekitchen\ldots} \\
\bottomrule
\end{tabular}
\end{table}

\subsection{Experimental Setup}
\label{sec:exp_setup}
\paragraph{Baselines.}
Our primary comparison includes a subword Transformer, AUNet, and BPEByte.
The Transformer and BPEByte share the Llama~3 byte-level BPE vocabulary, using it for tokenization and patch boundary placement, respectively.
For external reference, we evaluate pretrained BLT\footnote{\url{https://huggingface.co/facebook/blt-1b}} and H-Net\footnote{\url{https://huggingface.co/cartesia-ai/hnet_1stage_XL}}, trained on approximately $1$T and $460$B bytes, respectively. For BLT, we report results at its official threshold ($\theta=1.34$) and at $\theta=1.61$, calibrated to match BPEByte's average patch length.
Because these models use different training setups and larger data budgets, we include them as references rather than controlled comparisons.

\paragraph{Training configuration.}
We pre-train three primary models with approximately $1.3$B non-embedding parameters each on DCLM-Baseline~\citep{dclmbaseline}, following AUNet's ``Dim $=2048$ (1B model), 60B tokens'' training protocol~\citep{AUNet}. Each model is trained on approximately $283$B bytes of text. Appendix~\ref{app:train_config} provides the full training configuration.

\providecommand{\ci}[1]{\,{\scriptsize$\pm$#1}}
\begin{table*}[t]
\centering
\caption{
\textbf{Robustness and performance results on 1B models.}
Parentheses show training bytes per group. B/patch is the mean patch length on downstream inputs (Appendix~\ref{app:patch_stats}), BPB the bits per byte on held-out DCLM text, and Downstream Avg is the mean accuracy over five downstream benchmarks.
$^{\dagger}$BLT and $^{\ddagger}$H-Net are external reference models \textbf{trained on larger budgets and are not directly comparable}. $\pm$ denotes the half-width of a $95\%$ confidence interval (Appendix~\ref{app:ci}); \textbf{bold} marks the best matched-model result.
\emph{Matched}: same global Transformer and training bytes; parameters, compute per byte, and context span differ in the Transformer's favor (Appendix~\ref{app:matched}). Robustness: HellaSwag and ARC-Easy (first $2{,}000$ items each), ARC-Challenge, PIQA; perturbations except \textit{PBP} alter context and answer options (other settings in Appendix~\ref{app:ctx_only}). Latency is reported in Table~\ref{tab:latency}.
}
\label{tab:main_robust}
\small
\setlength{\tabcolsep}{3pt}
\fitcolumn[\textwidth]{\begin{tabular}{l|c|ccccc|cccc}
\toprule
& & \multicolumn{5}{c|}{\textbf{Robustness}} & \multicolumn{4}{c}{\textbf{Performance}} \\
& & \multicolumn{5}{c|}{\textbf{|$\Delta$Acc| $\downarrow$}} & \textbf{LM} $\downarrow$ & \multicolumn{2}{c}{\textbf{Downstream Avg} $\uparrow$} & \textbf{Retrieval} $\uparrow$ \\
\cmidrule(lr){3-7}\cmidrule(lr){8-8}\cmidrule(lr){9-10}\cmidrule(lr){11-11}
\textbf{Model} & \textbf{B/patch} & PBP & Noise & Typo & Despace & \textbf{Avg} & BPB & 0-shot & 5-shot & S-NIAH (\%) \\
\midrule
\multicolumn{11}{l}{1B-parameter (\textbf{Data-matched}, 283B bytes)} \\ %
Transformer & 4.67 & $6.81$ & $20.7$\ci{1.0} & $18.8$\ci{1.0} & $17.4$\ci{1.3} & $15.9$ & \textbf{0.886} & 59.9\ci{1.0} & 61.8\ci{1.0} & 97.8\ci{0.5} \\
AUNet & 4.90 & $0.18$ & $\mathbf{16.2}$\ci{0.9} & $16.8$\ci{0.9} & $23.3$\ci{1.4} & $14.1$ & 0.936 & 60.1\ci{1.0} & \textbf{63.0}\ci{0.9} & 84.8\ci{1.0} \\
BPEByte (ours) & 4.64 & $\mathbf{0.14}$ & $\mathbf{16.2}$\ci{0.9} & $\mathbf{16.6}$\ci{1.0} & $\mathbf{16.7}$\ci{1.3} & $\mathbf{12.4}$ & 0.908 & \textbf{60.3}\ci{1.0} & 62.7\ci{0.9} & \textbf{98.5}\ci{0.4} \\
\specialrule{0.01em}{0.3ex}{0.35ex} %
\multicolumn{11}{l}{\textit{External references.} (\textbf{No Data-matched}; BLT ${\sim}$1T bytes, H-Net 460B bytes)} \\ %
\ext{BLT$^{\dagger}$ (released)} & \ext{3.66} & \ext{$0.00$} & \ext{$17.4$\ci{0.9}} & \ext{$16.9$\ci{0.9}} & \ext{$8.5$\ci{1.0}} & \ext{$10.7$} & \ext{0.840} & \ext{63.3\ci{1.0}} & \ext{66.6\ci{1.0}} & \ext{97.7\ci{0.5}} \\
\ext{BLT$^{\dagger}$ ($\theta{=}1.61$)} & \ext{4.65} & \ext{$0.00$} & \ext{$16.9$\ci{0.9}} & \ext{$15.9$\ci{0.9}} & \ext{$8.1$\ci{1.1}} & \ext{$10.2$} & \ext{0.849} & \ext{62.8\ci{1.0}} & \ext{66.0\ci{0.9}} & \ext{96.8\ci{0.6}} \\
\ext{H-Net$^{\ddagger}$} & \ext{4.41} & \ext{$0.00$} & \ext{$16.6$\ci{0.9}} & \ext{$17.0$\ci{1.0}} & \ext{$16.4$\ci{1.2}} & \ext{$12.5$} & \ext{1.042} & \ext{59.1\ci{1.0}} & \ext{62.5\ci{0.9}} & \ext{93.9\ci{0.8}} \\
\bottomrule
\end{tabular}}
\end{table*}

\providecommand{\ci}[1]{\,{\scriptsize$\pm$#1}}
\begin{table}[t]
\centering
\caption{\textbf{Inference latency of the 1B models.} Prefill in milliseconds per KiB of text and decoding in milliseconds per generated byte at batch size $1$ with FlashAttention in every model and the incremental AUNet rule (Appendix~\ref{app:efficiency}). $\pm$ denotes the half-width of a $95\%$ confidence interval over five repetitions (Appendix~\ref{app:ci}); \textbf{bold} marks the best matched-model result. $^{\dagger}$BLT and $^{\ddagger}$H-Net are external references, as in Table~\ref{tab:main_robust}.}
\label{tab:latency}
\setlength{\tabcolsep}{12pt}
\fitcolumn{%
\begin{tabular}{lcc}
\toprule
\textbf{Model} & \textbf{Prefill} $\downarrow$ & \textbf{Decode} $\downarrow$ \\
 & (ms/KiB) & (ms/byte) \\
\midrule
Transformer & 11.6\ci{0.1} & \textbf{1.71}\ci{0.01} \\
AUNet & \textbf{10.2}\ci{0.1} & 1.84\ci{0.02} \\
BPEByte (ours) & 10.9\ci{0.3} & 1.90\ci{0.02} \\
\midrule
\extgroup{3}
\ext{BLT$^{\dagger}$ (released)} & \ext{32.2\ci{0.4}} & \ext{3.72\ci{0.01}} \\
\ext{BLT$^{\dagger}$ ($\theta{=}1.61$)} & \ext{28.7\ci{0.1}} & \ext{3.35\ci{0.04}} \\
\ext{H-Net$^{\ddagger}$} & \ext{13.7\ci{0.3}} & \ext{1.98\ci{0.03}} \\
\bottomrule
\end{tabular}
}
\end{table}
\vspace{-5pt}

\paragraph{Evaluation.}
We evaluate the models along two complementary dimensions: general performance and robustness to input perturbations.

\noindent\textit{General performance.}
We assess general modeling capability using bits per byte (BPB), downstream task accuracy, inference latency, and retrieval accuracy.
BPB is measured on DCLM text that is not used in training (details in Appendix~\ref{app:bpb}).
For downstream evaluation, we report mean zero- and five-shot accuracy across HellaSwag~\cite{zellers2019hellaswag}, ARC-Easy, ARC-Challenge~\cite{arc}, PIQA~\cite{PIQA}, and WinoGrande~\cite{ai2:winogrande}.\footnote{We also evaluate BoolQ~\cite{clark2019boolq} (robustness in Appendix~\ref{app:boolq_robust}) but omit it here because some few-shot prompts exceed the models' context limits.}
These are established multiple-choice benchmarks used in prior byte-level work~\cite{BLT,HNet,AUNet}, on which our 1B models perform above chance.
We also evaluate retrieval accuracy using \textit{Needle-in-a-Haystack} (NIAH) tasks~\cite{kamradt2023needle}. Following the protocols of~\citet{hsieh2024ruler}, we report averaged accuracy on Single NIAH (S-NIAH-1/2/3), with the context size aligned across models.
To assess computational efficiency, we measure prefill latency in milliseconds per KiB of text and decoding latency in milliseconds per generated byte (Appendix~\ref{app:efficiency}).

\noindent\textit{Robustness to input perturbations.}
We evaluate robustness to tokenization-related failure modes and character-level perturbations, reporting mean accuracy degradation from clean inputs in percentage points.
We evaluate four perturbation categories (examples in Table~\ref{tab:perturb_examples}): \textbf{Prompt boundary problem (PBP)}, which moves one space across the prompt--answer boundary~\citep{PBP}; \textbf{Noise}, comprising the five character-level corruptions from BLT~\citep{BLT}; \textbf{Despace}, which removes intra-line spaces; and \textbf{Typo}, which introduces realistic keyboard misspellings~\citep{belinkov2018synthetic}.
Robustness is evaluated on HellaSwag, ARC-Easy, ARC-Challenge, and PIQA, with HellaSwag and ARC-Easy capped at their first $2{,}000$ items for computational cost and the same items and perturbation seeds for all models.\footnote{WinoGrande is excluded because its answer options appear inside the prompt, so the prompt--answer boundary that \textit{PBP} perturbs is not well defined (details in Appendix~\ref{app:tok_robust}).}

\subsection{Model Comparison Results}
\label{sec:results}
\noindent\textbf{Downstream task Performance.}
Table~\ref{tab:main_robust} summarizes the 1B model comparison with per-benchmark results in Appendix~\ref{app:detailed_results}.
Despite BPB differences among the three matched models (Transformer, BPEByte, and AUNet), their downstream average accuracies are statistically indistinguishable after Holm correction~\citep{holm1979} (Appendix~\ref{app:sig_holm}). It is consistent with prior findings that pretraining loss does not necessarily predict downstream performance~\citep{liu2023sameNPTBD,tay2023scaling,marathe2026breaking}. BPB is the only quality measure on which BPEByte trails a matched model; against AUNet, it is better or tied on every quality measure.
H-Net performs similarly to the matched models, whereas BLT performs better than others.
However, both are included only as external references because they were trained on substantially more data.

\noindent\textbf{Retrieval accuracy.}
BPEByte achieves the highest average retrieval accuracy (98.5\%), while AUNet achieves the lowest (84.8\%). An exception is $32$ unbroken random letters ($56.8$ vs.\ $96.2\%$ for the Transformer; Table~\ref{tab:niah_aunet}). Its advantage is driven primarily by stable UUID retrieval on S-NIAH-3, whereas BLT degrades on S-NIAH-1 at a $4$k context length (see Table~\ref{tab:sniah_full}).

\noindent\textbf{Prefill/Decode Latency.}
Table~\ref{tab:latency} reports inference latency. BPEByte's prefill latency ($10.9$\,ms/KiB) lies between those of AUNet and the Transformer. BPEByte, AUNet, and H-Net decode at nearly the same speed ($1.84$--$1.98$\,ms/byte), within $16\%$ of the Transformer; AUNet needs an incremental version of its rule for this, as its released code re-applies the regex to the whole sequence ($3.72$\,ms/byte; Appendix~\ref{app:efficiency}). These claims concern batch-$1$ decoding (batched throughput in Appendix~\ref{app:batched}).
Despite our optimizations (Appendix~\ref{app:efficiency}), BLT and H-Net have higher prefill latency, partly due to their learned parsers.
BLT decodes slowest because every byte requires a pass of its entropy model.

\noindent\textbf{Robustness on input perturbation.}
Table~\ref{tab:main_robust} shows that BPEByte has the lowest average degradation across input perturbations; most of its lead over AUNet comes from \textit{Despace}. It is nearly unaffected by \textit{PBP}. It is also the only matched model that is either the best or statistically indistinguishable from the best matched model on each of \textit{Noise}, \textit{Typo}, and \textit{Despace} (Appendix~\ref{app:sig_holm}): AUNet is significantly worse under \textit{Despace}, and the Transformer under \textit{Noise} and \textit{Typo}. The comparison with AUNet holds when only the context is perturbed and on the full benchmark sets (Appendix~\ref{app:ctx_only}). We attribute this robustness to OnlineBPE's statistically derived boundaries.
The Transformer is especially sensitive to \textit{PBP} and character-level noise, which can alter its tokenization. This is most evident under random casing and uppercasing, where the Transformer's accuracy drops more than AUNet's or BPEByte's (Table~\ref{tab:robustness_category}). AUNet is most affected by \textit{Despace}: removing whitespace causes its regex parser to form much longer patches, leading to the largest accuracy drop.
Among the external references, BLT is robust to \textit{Despace} while H-Net degrades similarly to BPEByte under \textit{Noise} and \textit{Typo}.

\subsection{Failure Modes of Other Parsing Methods}
\label{sec:parsing_comparison}
We analyze how other parsing methods fail under input perturbations and retrieval tasks, and relate these failure modes to BPEByte's robustness. Appendix~\ref{app:boundary_examples} shows example parses of each method.

\begin{figure}[t]
\centering
\includegraphics[width=\columnwidth]{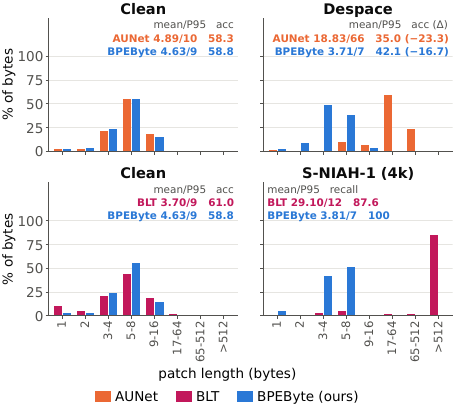}
\caption{\textbf{Patch-length distributions and the accuracy.} \textbf{Top:} AUNet and BPEByte under \textit{Despace} and clean. \textbf{Bottom:} BLT and BPEByte on the same clean inputs and on the S-NIAH-1 prompts at 4k context.
Each panel lists, in the model color, the mean and 95th-percentile (P95) patch length in bytes and accuracy.
}
\label{fig:patch_hist}
\end{figure}

\noindent\textbf{Entropy-based parsing (BLT).}
BLT's learned parser over-merges highly predictable inputs: on S-NIAH-1 at 4k context length, which uses a repetitive haystack, $85\%$ of bytes fall into patches longer than $512$ bytes, and recall falls to $87.6\%$, compared with $100\%$ for BPEByte (Figure~\ref{fig:patch_hist}, bottom row; Appendix~\ref{app:blt_sniah}).

\noindent\textbf{Heuristic parsing (AUNet).}
As shown in Figure~\ref{fig:patch_hist} (top row), \textit{Despace} increases AUNet's mean patch length from $4.89$ to $18.83$ bytes and lowers accuracy by $23.3$ points. This occurs because AUNet's predefined regex rule does not adapt.
In contrast, OnlineBPE generates shorter patches, reducing the mean length from $4.63$ to $3.71$ bytes, and loses $16.7$ points (Appendix~\ref{app:despace_boundaries}).

On S-NIAH-3, AUNet achieves $55.5\%$ overall recall, compared with $95.6\%$ for BPEByte.
Its failure is distance-dependent: recall is $94.5\%$ when the needle lies within $512$ bytes of the answer, i.e., inside the window of the byte-level encoder and decoder, and $36.5\%$ beyond it (Table~\ref{tab:niah_aunet}).
Mean patch length alone does not explain the failure: AUNet recalls $32$ random digits at $93.4\%$, despite their longer average patches than UUIDs ($2.9$ vs.\ $2.4$ B/patch).
Instead, retrieval depends on the interaction between patch granularity and content predictability.
For values comprising seven hyphen-joined four-letter groups ($7{\times}4$ in Table~\ref{tab:niah_aunet}), AUNet pools BPE-token groups (e.g., \texttt{ruby-empo-...}) and random-letter groups (e.g., \texttt{ahgf-eajp-...}) into similar $4.9$ B/patch, yet recalls $87.2\%$ and $31.7\%$, respectively, beyond $512$ bytes.
The pattern is confirmed in an extreme case: pooling $32$ random letters into one patch ($32$ B/patch) yields $0.0\%$ recall beyond $512$ bytes ($4.4\%$ overall; Table~\ref{tab:niah_aunet}).
These results suggest that long patches lose byte-level detail when they contain hard-to-predict strings. BPEByte instead splits random-letter groups mostly into units shorter than four bytes and retains $83.5\%$ recall, consistent with byte-level BPE tokenizer's tendency to split rare strings into shorter patches. Short patches alone do not explain this: capping AUNet's patch length barely helps, and short-patch parsers without a BPE vocabulary do worse (Appendix~\ref{app:aunet_capped}). Nor do they remove the cost: on unbroken random letters BPEByte still trails the Transformer (Appendix~\ref{app:niah_variants}).

\begin{table}[!t]
\centering
\caption{\textbf{S-NIAH results by needle value.}
The ${\geq}$4B is the share of the needle's value bytes in parsing units of at least four bytes. Distance is the exact number of bytes from the start of the needle value to the start of the answer in each prompt; the byte-level encoder and decoder attend over the last $512$ bytes. The Transformer is the matched subword model (Table~\ref{tab:main_robust}).
}
\label{tab:niah_aunet}
\small
\setlength{\tabcolsep}{3.5pt}
\fitcolumn{%
\begin{tabular}{llccccc}
\toprule
 &  & & & \multicolumn{3}{c}{\textbf{Acc (\%)} by distance to answer} \\
\cmidrule(lr){5-7}
\textbf{Needle value} & \textbf{Model} & \textbf{B/patch} & \textbf{${\geq}$4B (\%)} & ${<}512$ & ${\geq}512$ & \textbf{All} \\
\midrule
7-digit number & Transformer & -- & -- & $99.7$ & $99.8$ & $99.8$ \\
(S-NIAH-2) & AUNet & $2.3$ & $0.0$ & $100.0$ & $98.9$ & $99.3$ \\
 & BPEByte & $2.3$ & $0.0$ & $100.0$ & $100.0$ & $100.0$ \\
\midrule
UUID & Transformer & -- & -- & $98.2$ & $91.4$ & $93.6$ \\
(S-NIAH-3) & AUNet & $2.4$ & $26.0$ & $94.5$ & $36.5$ & $55.5$ \\
 & BPEByte & $1.6$ & $0.4$ & $99.7$ & $93.6$ & $95.6$ \\
\midrule
$32$ random & Transformer & -- & -- & $100.0$ & $100.0$ & $100.0$ \\
digits & AUNet & $2.9$ & $0.0$ & $97.9$ & $91.2$ & $93.4$ \\
 & BPEByte & $2.7$ & $0.0$ & $99.4$ & $98.1$ & $98.5$ \\
\midrule
$32$ random & Transformer & -- & -- & $98.2$ & $95.2$ & $96.2$ \\
letters & AUNet & $32.0$ & $100.0$ & $13.1$ & $0.0$ & $4.4$ \\
 & BPEByte & $2.0$ & $3.7$ & $92.3$ & $38.9$ & $56.8$ \\
\midrule
BPE-token & Transformer & -- & -- & $91.6$ & $91.1$ & $91.3$ \\
groups ($7{\times}4$) & AUNet & $4.9$ & $100.0$ & $92.8$ & $87.2$ & $89.1$ \\
 & BPEByte & $2.5$ & $35.8$ & $97.0$ & $87.2$ & $90.5$ \\
\midrule
Random-letter & Transformer & -- & -- & $99.4$ & $94.9$ & $96.4$ \\
groups ($7{\times}4$) & AUNet & $4.9$ & $100.0$ & $94.6$ & $31.7$ & $52.8$ \\
 & BPEByte & $1.9$ & $3.8$ & $98.2$ & $83.5$ & $88.4$ \\
\bottomrule
\end{tabular}
}
\end{table}

\subsection{Ablation Studies: Vocabulary and Boundary Rules}
\label{sec:parser_ablation}
\providecommand{\ci}[1]{\,{\scriptsize$\pm$#1}}
\begin{table}[t]
\centering
\caption{
\textbf{Ablation studies at $100$M BPEByte.}
Rows differ only in the patch-boundary rule (Section~\ref{sec:parser_ablation}).
0-shot Acc is the mean over HellaSwag, ARC-Easy, and PIQA. Mean $\pm$ standard deviation over three training seeds. BPB standard deviations are at most $0.0014$ for all rows and are omitted. Robustness results are in Table~\ref{tab:parser_robust_seeds}, and single-seed results with $95\%$ confidence intervals for further vocabularies in Table~\ref{tab:parser_ablation_full}.
}
\label{tab:parser_ablation_100m}
\small
\setlength{\tabcolsep}{2pt}
\fitcolumn{\begin{tabular}{lcccc}
\toprule
 & \textbf{B/patch} & \textbf{BPB} $\downarrow$ & \textbf{0-shot Acc} $\uparrow$ & \textbf{S-NIAH} $\uparrow$ \\
\midrule
\multicolumn{5}{l}{\emph{Boundary rule}} \\
OnlineBPE           & $4.58$ & $\mathbf{1.1070}$ & $41.8$\ci{0.2} & $79.2$\ci{2.5} \\
\quad boundary $+1$ & $4.58$ & $1.1185$ & $41.0$\ci{0.2} & $84.0$\ci{1.4} \\
\quad boundary $+2$ & $4.59$ & $1.1290$ & $40.6$\ci{0.1} & $78.4$\ci{3.3} \\
Fixed Pattern       & $4.56$ & $1.1568$ & $40.9$\ci{0.1} & $29.0$\ci{0.3} \\
\midrule
\multicolumn{5}{l}{\emph{OnlineBPE vocabulary}} \\
Llama~3 (32K)       & $4.25$ & $1.1077$ & $\mathbf{41.9}$\ci{0.3} & $\mathbf{84.4}$\ci{1.3} \\
GPT-4o (200K)       & $4.63$ & $1.1077$ & $41.5$\ci{0.3} & $83.8$\ci{1.6} \\
N-gram vocab        & $4.64$ & $1.1566$ & $40.7$\ci{0.3} & $23.7$\ci{5.7} \\
LZW vocab           & $4.78$ & $1.1602$ & $40.2$\ci{0.2} & $33.9$\ci{5.0} \\
\bottomrule
\end{tabular}}
\end{table}
We ablate BPEByte's boundary rule and vocabulary using $100$M-parameter models (setup in Appendix~\ref{app:setup_100m}). At this scale, we report zero-shot accuracy averaged over HellaSwag, ARC-Easy, and PIQA, on which $100$M models score above chance.
To examine boundary placement, \textit{Boundary $+k$} delays every boundary by $k$ bytes.
To assess sensitivity to the vocabulary, we evaluate alternative vocabularies drawn from a subset of Llama~3 (32K) and GPT-4o~\citep{hurst2024gpt4o}; results for Qwen3~\citep{yang2025qwen3} and GPT-2 are in Appendix~\ref{app:parser_full}. We also test \textit{N-gram vocab}, which replaces the BPE vocabulary with byte $n$-grams sampled from DCLM, and \textit{LZW vocab}, which uses the phrase dictionary that LZW~\citep{welch1984technique} builds while compressing DCLM (Appendix~\ref{app:lz_dict}).
\textit{Fixed Pattern} uses a periodic pattern of 4- and 5-byte patches to match OnlineBPE's compression rate, independent of input content. Results for fixed strides of 4 and 5 bytes are also reported in Table~\ref{tab:parser_stride_int}.

\paragraph{Results.}
Table~\ref{tab:parser_ablation_100m} suggests that OnlineBPE benefits from both its corpus-derived vocabulary and boundary rules.
For the boundary ablations, we find that placing a boundary when trie traversal returns to the root works best.
Among the alternative vocabularies, Llama~3 (32K) and GPT-4o achieve performance comparable to OnlineBPE, as does Qwen3 (Appendix~\ref{app:parser_full}), showing low sensitivity to the choice among recent large vocabularies.
The lower performance of \textit{N-gram vocab}, \textit{LZW vocab}, and \textit{Fixed Pattern} suggests that OnlineBPE's BPE vocabulary and content-dependent boundaries each provide some benefit. These gaps hold in all three seeds. The vocabulary matters most for retrieval: parsers without a BPE vocabulary lose $45$--$56$ S-NIAH points, whereas robustness does not separate the parsers at this scale (Appendix~\ref{app:parser_full}).

\begin{table}[t]
    \centering
    \caption{\textbf{Performance and robustness results in Chinese.}  Downstream: mean accuracy over C3~\cite{sun2020c3}, HellaSwag~\cite{lai2023okapi}, and XWinograd~\cite{muennighoff2023crosslingual}; Robustness: mean $|\Delta\text{Acc}|$ over C3 and HellaSwag under perturbations of Table~\ref{tab:zh_perturb_examples}. $\pm$: 95\% CI. \textbf{Bold}: lower mean.}
    \label{tab:zh}
    \small
    \setlength{\tabcolsep}{4pt}
    \begin{tabular}{@{}llcc@{}}
        \toprule
        & & Transf. (BPE) & BPEByte (ours) \\
        \midrule
        \multicolumn{2}{@{}l}{B/patch} & 3.53 & 3.43 \\
        \midrule
        LM $\downarrow$ & BPB & \textbf{1.015} & 1.068 \\
        \midrule
        Down.\ $\uparrow$ & Avg (3 tasks) & \textbf{49.5}{\scriptsize$\pm$1.5} & 49.1{\scriptsize$\pm$1.5} \\
        \midrule
        \multirow{9}{*}{\shortstack[l]{Robust.\\ $|\Delta$Acc$|$ $\downarrow$}}
        & \multicolumn{3}{l}{\textit{Common}} \\
        & Noise & 4.8{\scriptsize$\pm$0.7} & \textbf{4.0}{\scriptsize$\pm$0.7} \\
        & Typo & 7.5{\scriptsize$\pm$1.0} & \textbf{6.8}{\scriptsize$\pm$1.0} \\
        & \multicolumn{3}{l}{\textit{Chinese}~\cite{su2022rocbert,zhou2026cssbench}} \\
        & Homophone & \textbf{3.2}{\scriptsize$\pm$0.6} & 3.3{\scriptsize$\pm$0.6} \\
        & Glyph & 3.2{\scriptsize$\pm$0.8} & \textbf{2.9}{\scriptsize$\pm$0.8} \\
        & Script & 4.2{\scriptsize$\pm$0.6} & \textbf{3.8}{\scriptsize$\pm$0.5} \\
        & Zero-width & 8.2{\scriptsize$\pm$1.0} & \textbf{1.3}{\scriptsize$\pm$0.8} \\
        \cmidrule(l){2-4}
        & Avg (all groups) & 5.2{\scriptsize$\pm$0.6} & \textbf{3.7}{\scriptsize$\pm$0.5} \\
        \bottomrule
    \end{tabular}
\end{table}

\begin{figure}[t]
    \centering
    \includegraphics[width=0.85\columnwidth, trim=4.9 3.5 2.9 0.3, clip]{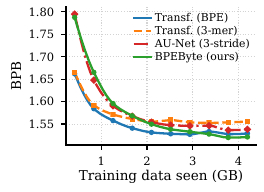}
    \caption{\textbf{Bits per byte against training bytes seen on HG38 (DNA).}
    }
    \label{fig:hg38}
\end{figure}

\subsection{Experiments on Other Domains}
We further evaluate on DNA (HG38;~\citealp{schneider2016evaluation}), which has no words or delimiters, and on Chinese (fineweb2-zh;~\citealp{penedo2025fineweb2}), which does not mark word boundaries with spaces.
We train a BPE tokenizer on the HG38 dataset with a compression ratio of $3$ bytes per token. For Chinese, we use the Llama~3 tokenizer. Details are in Appendix~\ref{app:train_config}.

\paragraph{HG38 Results.}
On DNA (Figure~\ref{fig:hg38}), BPEByte reaches a final BPB of $1.521$ at 30M; it improves upon both the standard genomics baseline ($3$-mer Transformer at $1.555$) and the stride-$3$ AUNet ($1.538$). Notably, despite starting with a higher initial loss, BPEByte ends slightly below the subword Transformer with a BPE tokenizer ($1.529$).

\paragraph{Chinese Results.}
Table~\ref{tab:zh} compares BPEByte with the Transformer on Chinese at $300$M; the same pattern holds at $700$M (Table~\ref{tab:zh_aunet}). As in English (Table~\ref{tab:main_robust}), BPEByte has slightly higher BPB ($1.068$ vs.\ $1.015$) but matches the Transformer on downstream tasks ($49.1$ vs.\ $49.5$, within CI). Unlike in English, we omit AUNet from the table. Chinese has no spaces between words, so AUNet's default whitespace-based patcher makes long patches ($21.25$ bytes per patch, against $3.43$ for
BPEByte), and AUNet reaches only $1.490$ BPB and $40.0$ downstream accuracy (Appendix~\ref{app:zh_aunet}). With a fixed pattern matched to BPEByte's patch length, AUNet comes close in BPB and accuracy ($1.125$, $48.3$) but reaches only $19.8\%$ on a Chinese S-NIAH, against $81.7\%$ (Appendix~\ref{app:zh_aunet}).

On robustness, the two models are within CI on all groups except zero-width insertion ($1.3$ vs.\ $8.2$). Unlike English, most Chinese tokens are a single character ($60\%$; Figure~\ref{fig:llama3_val_token_bytes}). Our perturbations act on single characters, so they change fewer tokens and may affect the Transformer less than in English. Zero-width insertion differs because it adds a symbol that is rare in Chinese training data, the zero-width space (U+200B), instead of changing existing characters. The Transformer barely learns
its token from context, so likelihood scoring favors the answer option with the fewest zero-width spaces. BPEByte reads the character as three UTF-8 bytes (\texttt{e2 80 8b}), each
frequent in training, and learns to predict this byte sequence after a few occurrences in the passage. The zero-width spaces in the options therefore have much less effect on which option BPEByte picks (Appendix~\ref{app:zh_zw}).

\section{Conclusion}
\label{sec:conclusion}
We introduced BPEByte, a hierarchical byte-level language model whose OnlineBPE causally parses patch boundaries from the statistical priors encoded in a vocabulary of BPE tokenizer.
At the $1$B scale under matched settings, BPEByte mitigates the perturbation-specific weaknesses of its matched counterparts,
while matching other models on downstream tasks.
We also show that it extends to Chinese and DNA sequences without handcrafted, domain-specific parsing rules.

\clearpage
\section{Limitations}

\noindent\emph{Scale and seeds.} Our controlled comparison is limited to the 1B-parameter scale under a $283$B-byte budget, with one training run per model. The confidence intervals in Tables~\ref{tab:main_robust} and~\ref{tab:downstream_0shot}--\ref{tab:downstream_5shot} capture evaluation-set sampling error only, not variation across training seeds. Whether the robustness gains persist at larger scales remains open.

\noindent\emph{Scale and domain coverage.} Due to resource constraints, all analyses beyond the primary $1$B English model are conducted at reduced scale. At $1$B, OnlineBPE uses only the vocabulary of a single pretrained tokenizer (Llama~3, 128K vocabulary). Vocabulary swaps (a 32K truncation of Llama~3, Qwen3, and GPT-4o) and matched-compression controls (Section~\ref{sec:parser_ablation}) are evaluated only with $100$M-parameter English models, with three seeds except for Qwen3 (one seed). Likewise, the Chinese and genomic experiments use newly trained reduced-scale models: the genomic vocabulary is fit to HG38, whereas the Chinese models reuse the Llama~3 vocabulary. These results demonstrate that OnlineBPE can use alternative and non-whitespace-based vocabularies, but do not establish that vocabulary insensitivity or the observed gains transfer to the $1$B scale or across domains. Our genomic evaluation measures BPB on an interval-level split of HG38 that does not exclude sequence homology, rather than performance on downstream biological tasks.

\noindent\emph{Retrieval of unpredictable strings and decoding latency.} BPEByte trails the subword Transformer when copying $32$ unbroken random letters from beyond the $512$-byte local window ($38.9$ vs.\ $95.2\%$; Table~\ref{tab:niah_aunet}); separators between letter groups largely close this gap. Our latency results concern batch-$1$ decoding; with larger batches, every hierarchical model we evaluate, including BPEByte, falls well behind the Transformer in throughput (Appendix~\ref{app:batched}).

\section{Ethical Considerations}

This work studies how a hierarchical byte-level language model places its patch boundaries; it introduces no new dataset and involves no human subjects or annotators. All models are trained on publicly released corpora (DCLM-Baseline, FineWeb2, and the HG38 human reference genome) and evaluated on public benchmarks, and OnlineBPE reuses the vocabularies of publicly released tokenizers.
Appendix~\ref{app:licenses} lists their licenses. HG38 is a public reference assembly, and our genomic models are used only to compare parsing schemes. Because the text corpora are web-crawled, our models may reproduce social biases, toxic content, or personal information present in them; we neither measure nor mitigate these properties, and the models are research artifacts not intended for deployment.
Reduced sensitivity to typos and character noise may benefit users who write in non-standard orthography, but our robustness results should not be read as evidence of safety or fairness. Training the three matched 1B models took roughly $2{,}000$ GPU-hours in total.

\bibliography{references}
\clearpage
\appendix

\renewcommand{\topfraction}{0.9}
\renewcommand{\dbltopfraction}{0.9}
\renewcommand{\bottomfraction}{0.8}
\renewcommand{\textfraction}{0.07}
\renewcommand{\floatpagefraction}{0.75}
\renewcommand{\dblfloatpagefraction}{0.75}
\setcounter{topnumber}{4}
\setcounter{dbltopnumber}{3}
\setcounter{bottomnumber}{2}
\setcounter{totalnumber}{6}
\begin{figure*}[!t]
\centering
\includegraphics[width=1.0\linewidth]{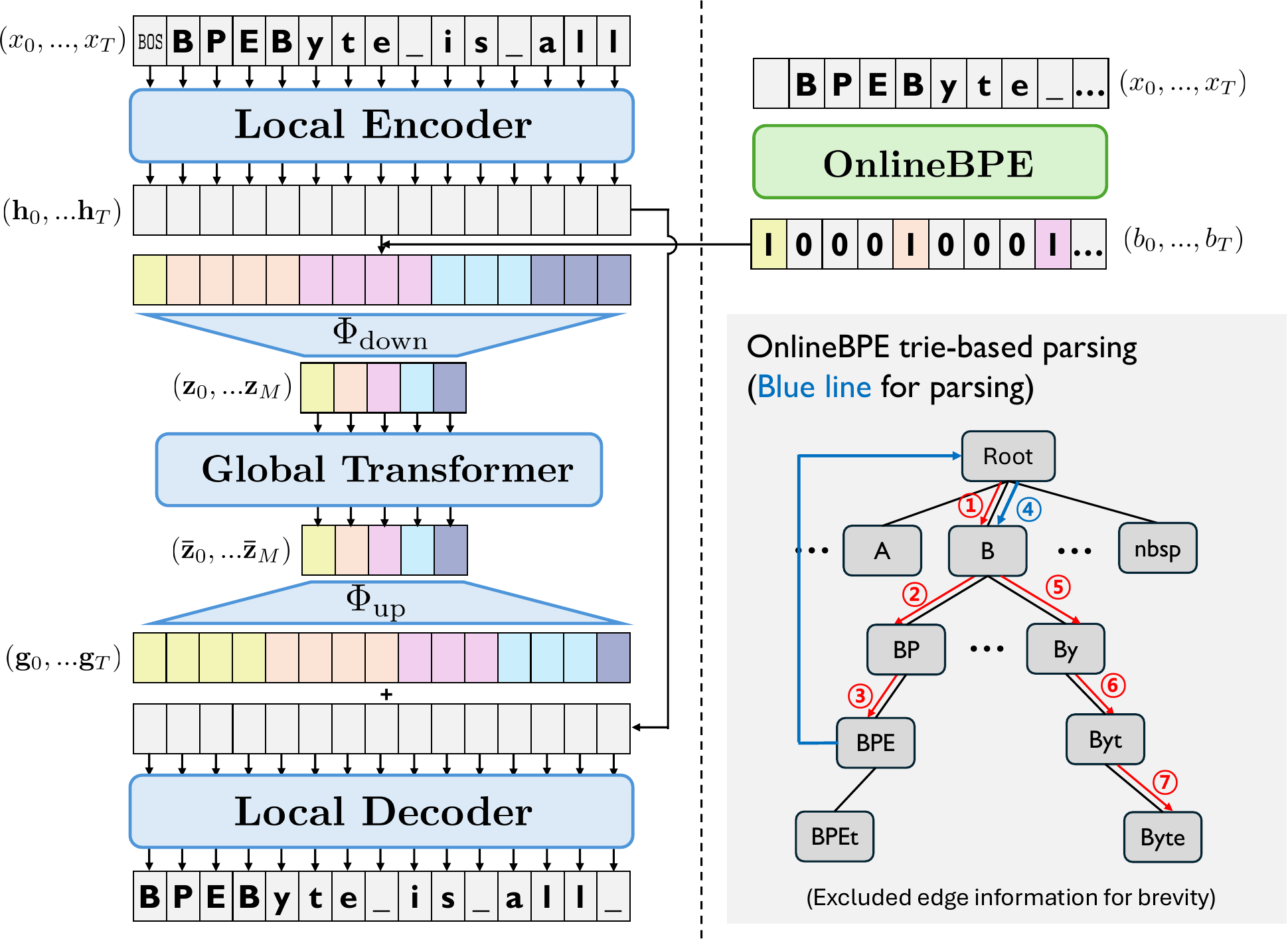}
\caption{\textbf{The BPEByte model.} (left) The overall hierarchical architecture and (right) the dynamic boundary parsing mechanism using OnlineBPE via trie-traversal.}
\label{fig:overall_BPEByte}
\end{figure*}

\section{Overall Architecture of BPEByte and OnlineBPE Dynamic Parsing}
\label{app:architecture}

This section gives the full forward process of BPEByte (Figure~\ref{fig:overall_BPEByte}).
We use the notation of Section~\ref{sec:preliminary} and add the special symbols BOS and EOS.

\paragraph{Input.}
Given a byte stream $X = (x_1, \dots, x_T) \in \mathcal{B}^{+}$, we prepend $x_0 = \mathrm{BOS}$, a special symbol outside $\mathcal{B}$.
The model input is $(x_0, x_1, \dots, x_T)$.
An embedding table over $\mathcal{B} \cup \{\mathrm{BOS}, \mathrm{EOS}\}$ maps each $x_t$ to $\mathbf{e}_t \in \mathbb{R}^{d}$.

\paragraph{Boundaries and patches.}
For each $t \in \{1, \dots, T\}$, the parser outputs $b_t = f_{\mathrm{parse}}(x_{\le t}) \in \{0, 1\}$.
We set $b_0 = 1$, so the BOS symbol always forms its own patch.
Let $0 = p_0 < p_1 < \dots < p_M$ be the positions $t \in \{0, \dots, T\}$ with $b_t = 1$.
The patches are $P_0 = (x_0)$ and $P_i = (x_{p_{i-1}+1}, \dots, x_{p_i})$ for $i \in \{1, \dots, M\}$. If $b_T = 0$, the last bytes $(x_{p_M+1}, \dots, x_T)$ do not form a patch.
For each position $t$, let $i(t) = \max\{\, i \mid p_i \le t \,\}$ be the index of the most recent patch that ends at or before $t$.
Since $p_0 = 0$, $i(t)$ is defined for every $t$.

\paragraph{Local encoder.}
The local encoder is a Transformer with causal sliding-window attention.
It computes
\begin{equation}
    (\mathbf{h}_0, \dots, \mathbf{h}_T) = \mathrm{LocalEncoder}(\mathbf{e}_0, \dots, \mathbf{e}_T),
\end{equation}
where each $\mathbf{h}_t \in \mathbb{R}^{d}$ depends only on $x_{\le t}$.

\paragraph{Downsampling and global Transformer.}
At each patch boundary, $\Phi_{\mathrm{down}}$ projects the byte-level representation to the global dimension $D$:
\begin{equation}
    \mathbf{z}_i = \Phi_{\mathrm{down}}(\mathbf{h}_{p_i}) \in \mathbb{R}^{D}, \quad i \in \{0, \dots, M\}.
\end{equation}
Following the U-Net convention, ``down'' and ``up'' refer to the sequence resolution, not the hidden dimension.
The global Transformer uses full causal attention over the patches:
\begin{equation}
    (\bar{\mathbf{z}}_0, \dots, \bar{\mathbf{z}}_M) = \mathrm{GlobalTransformer}(\mathbf{z}_0, \dots, \mathbf{z}_M),
\end{equation}
where $\bar{\mathbf{z}}_i$ depends only on $(\mathbf{z}_0, \dots, \mathbf{z}_i)$.

\paragraph{Upsampling and local decoder.}
$\Phi_{\mathrm{up}}$ maps each global output back to the local dimension $d$.
Each position $t$ receives the output of its most recent patch:
\begin{equation}
    \mathbf{g}_t = \Phi_{\mathrm{up}}(\bar{\mathbf{z}}_{i(t)}) \in \mathbb{R}^{d}, \quad t \in \{0, \dots, T\}.
\end{equation}
The local decoder adds $\mathbf{h}_t$ to $\mathbf{g}_t$ and applies causal sliding-window attention:
\begin{equation}
\begin{split}
    (\mathbf{o}_0, \dots, &\mathbf{o}_T) = \\
    &\mathrm{LocalDecoder}(  \mathbf{h}_0 + \mathbf{g}_0, \dots, \mathbf{h}_T + \mathbf{g}_T).
\end{split}
\end{equation}
The output at position $t$ predicts the next symbol:
\begin{equation}
    P_\theta(x_{t+1} \mid x_{\le t}) = \mathrm{Softmax}(\mathbf{W}_{\mathrm{out}} \mathbf{o}_t),
\end{equation}
where $\mathbf{W}_{\mathrm{out}} \in \mathbb{R}^{(|\mathcal{B}|+2) \times d}$ gives logits over $\mathcal{B} \cup \{\mathrm{BOS}, \mathrm{EOS}\}$ (BOS never occurs as a target).
For $i < M$, the positions $t$ with $i(t) = i$ predict the bytes $x_{p_i+1}, \dots, x_{p_{i+1}}$.
Thus $\bar{\mathbf{z}}_i$ conditions the prediction of every byte in the next patch $P_{i+1}$.

\paragraph{Special tokens}
In addition to the $256$ byte values, the vocabulary contains two special tokens, BOS and EOS, so the vocabulary size of the Local Decoder is $258$ ($256$ bytes and $2$ special tokens). BOS is prepended to every sequence, and EOS is appended to its end. At decoding time, generation stops as soon as the model emits EOS.

\paragraph{Dynamic boundary parsing.} The indicators $b_t$ come from OnlineBPE (Section~\ref{sec:bpe_root_greedy}; Figure~\ref{fig:overall_BPEByte}, right): a byte with no child edge from the current trie node closes the patch ($b_t = 1$) and is read again from the root as the first byte of the next match.

\section{Experimental Setup}
\label{app:train_config}

Table~\ref{tab:train_config} lists the training configuration of every model trained for this paper. The three 1B models follow the training setup of AUNet~\cite{AUNet}, with each family's reference hyperparameters rather than values re-tuned for this paper, and BPEByte uses the configuration of AUNet so that the two differ only in the parser.
\subsection{Main experiment setup}
\label{app:main_setup}
\paragraph{Data and architecture.} All three 1B models are trained from scratch on DCLM-Baseline with a target budget of $283$B bytes. The subword model's $62.9$B training tokens correspond to this budget at $4.5$ bytes per token; at the measured $4.548$ bytes per token, it processes about $286$B bytes, which marginally favors it. The byte-level models wrap the shared global Transformer in a $512$-dimensional, $3$-layer local encoder--decoder with a $512$-byte sliding window, whereas the subword Transformer spends about $0.5$B parameters on the token embedding and output matrices of its $128$K vocabulary.

\paragraph{What ``matched'' means.}
\label{app:matched}
Following the 1B protocol of AUNet~\citep{AUNet}, which also compares against a subword Transformer, the three models share the global Transformer and the training data budget (Table~\ref{tab:matched}). AUNet and BPEByte differ only in the parser. The remaining differences between the byte-level models and the Transformer favor the Transformer: it has more parameters (through its embedding and output layers), more compute per byte, and a longer context span in bytes ($4{,}096$ tokens cover about $18.6$\,KB at $4.55$ bytes per token, against $8{,}192$ bytes). Its realized data budget is also slightly larger, because the token-to-byte ratio varies across the data. The comparison is therefore conservative for the byte-level models. Training hardware differs as well, but it changes neither the model, the data budget, nor the hyperparameters.

\begin{table}[t]
\centering
\caption{\textbf{Matched and unmatched conditions of the 1B comparison.} \checkmark{} marks the conditions shared by all three models (Table~\ref{tab:main_robust}).}
\label{tab:matched}
\small
\setlength{\tabcolsep}{3pt}
\fitcolumn{%
\begin{tabular}{lcccc}
\toprule
\textbf{Condition} & \textbf{Matched} & \textbf{Transformer} & \textbf{AUNet} & \textbf{BPEByte} \\
\midrule
Global Transformer & \checkmark & $25{\times}2048$ & $25{\times}2048$ & $25{\times}2048$ \\
Training bytes & \checkmark & 283B & 283B & 283B \\
Total parameters & & 1.81B & 1.32B & 1.32B \\
Inference GFLOPs / byte & & 0.725 & 0.629 & 0.655 \\
Context span & & 4,096 tokens & 8,192 bytes & 8,192 bytes \\
Training hardware & & $8{\times}$A100 & $4{\times}$B200 & $4{\times}$B200 \\
\bottomrule
\end{tabular}
}
\end{table}

\paragraph{Computing infrastructure.}
Each model is trained on a Linux (Ubuntu) node using \texttt{torchrun} data parallelism: AUNet and BPEByte on $4\times$ NVIDIA B200 GPUs ($192$\,GB each), and the subword Transformer on $8\times$ NVIDIA A100 GPUs ($80$\,GB each).
The global batch size of Table~\ref{tab:train_config} is the same regardless of the number of GPUs. Training took about $159$ wall-clock hours for AUNet and $92$ for BPEByte on the $4$ B200 GPUs (roughly $635$ and $368$ B200 GPU-hours), and $119$ for the Transformer on the $8$ A100 GPUs (roughly $953$ A100 GPU-hours). The total training cost is approximately $2{,}000$ GPU-hours.
Since the Transformer is trained on different hardware, its training time is not directly comparable to that of the byte-level models.
The training and evaluation code is built on the Meta Lingua library~\cite{meta_lingua} with Python~3.12 and PyTorch~2.7.0 (CUDA version~12.8), using bfloat16 FSDP full-shard training with \texttt{torch.compile}. All evaluations are likelihood- or argmax-based single forward passes (Appendix~\ref{app:protocol}).
The latency benchmarks of Appendix~\ref{app:efficiency} run on a single RTX A5000 (24\,GB), as detailed there; the Chinese and DNA experiments run on a single A100-80GB.

\paragraph{Data pre-processing.}
All data pre-processing is scripted. DCLM-Baseline is downloaded from its public release and sharded by a single script with a fixed shuffling seed, and a companion script fetches the Llama~3 tokenizer used by the subword baseline and by the OnlineBPE trie-building stage.
Sequence packing into fixed-length byte (or token) streams happens on the fly in the training data loader, so no further offline transformation is applied.
The robustness evaluation uses public benchmarks for \textit{PBP}, \textit{Noise}, \textit{Typo}, and the retrieval tasks. \textit{Despace} is generated by removing spaces with seeded scripts. Appendix~\ref{app:suite_examples} shows raw outputs from these scripts.

\paragraph{Pretrained weights.}
\label{app:weights}
The pretrained weights of the three matched 1B models are hosted on Hugging Face (Table~\ref{tab:pretrained_weights}) and collected at \url{https://huggingface.co/collections/hyunw3/bpebyte}. Each checkpoint is the final training step of Table~\ref{tab:train_config}, the one evaluated throughout this paper, stored as 32-bit floating-point \texttt{safetensors}. The collection also links to the released BLT and H-Net models that we use as external references (Appendix~\ref{app:external}).

\begin{table}[t]
\centering
\caption{\textbf{Pretrained 1B checkpoints on Hugging Face.} All are base models without instruction tuning.}
\label{tab:pretrained_weights}
\small
\setlength{\tabcolsep}{3pt}
\fitcolumn{%
\begin{tabular}{llcc}
\toprule
\textbf{Model} & \textbf{Repository} & \textbf{Parameters} & \textbf{Training steps} \\
\midrule
Transformer & \href{https://huggingface.co/hyunw3/transformer-1b}{\texttt{hyunw3/transformer-1b}} & 1.81B & 60{,}000 \\
AUNet & \href{https://huggingface.co/hyunw3/aunet-1b}{\texttt{hyunw3/aunet-1b}} & 1.32B & 180{,}000 \\
BPEByte & \href{https://huggingface.co/hyunw3/bpebyte-1b}{\texttt{hyunw3/bpebyte-1b}} & 1.32B & 180{,}000 \\
\bottomrule
\end{tabular}
}
\end{table}

\paragraph{Licenses.}
\label{app:licenses}
All artifacts are used within the terms of their licenses and for research only. DCLM-Baseline is released under CC-BY-4.0 and FineWeb2 under ODC-By~1.0; the Llama~3 tokenizer is distributed under the Llama~3 Community License. The BLT weights are released under the FAIR Noncommercial Research License and the H-Net code under the MIT License; both models are used for evaluation only. Among the evaluation benchmarks, HellaSwag is released under the MIT License, ARC under CC-BY-SA~4.0, WinoGrande under CC-BY, BoolQ under CC-BY-SA~3.0, and XWinograd under CC-BY~4.0; the retrieval tasks follow the RULER code (Apache~2.0). PIQA and C3 are distributed for research use without a standard license. We release the weights of our 1B models under the MIT License.

\paragraph{Randomness and seeds.}
All sources of randomness are seeded. For the 1B models, parameter initialization, data sampling, and corpus sharding use seed $42$, and the global random number generator is seeded with $777$. The \textit{Noise} and \textit{Typo} generators and the retrieval generators derive a deterministic seed from each item, so every perturbed prompt and needle is reproducible without shipping the generated data. Evaluation is deterministic (Appendix~\ref{app:protocol}), so re-running any experiment with the same code reproduces the reported numbers up to hardware nondeterminism.

\begin{table*}[t]
\centering
\caption{\textbf{Training configuration of every model in this paper.} The 1B models follow \citet{AUNet}; the Chinese hyperparameters come from each family's AUNet scaling law. HG38: one column for the four configurations (two subword Transformers, BPEByte, and AUNet); its local entries apply to the byte-level models. Every run uses AdamW with $\beta=(0.9,0.95)$, a minimum learning-rate ratio of $0.01$, and bfloat16 FSDP full-shard training. G.\ and L.\ Trans.\ are the global and local Transformers (dimension${\times}$layers).}
\label{tab:train_config}\label{tab:train_config_100m}\label{tab:dna_optim}\label{tab:zh_optim}
\small
\setlength{\tabcolsep}{3pt}
\fitcolumn[\textwidth]{%
\begin{tabular}{lcc|c|c|cccc}
\toprule
 & \multicolumn{2}{c|}{\textbf{1B} (DCLM)} & \textbf{100M} (DCLM) & \textbf{HG38} & \multicolumn{2}{c}{\textbf{Chinese 300M}} & \multicolumn{2}{c}{\textbf{Chinese 700M}} \\
 & Transformer & AUNet, BPEByte & parser ablation & all four & Transf. & BPEByte & Transf. & BPEByte \\
\midrule
G. Trans. & $2048{\times}25$ & $2048{\times}25$ & $768{\times}10$ & $512{\times}9$ & \multicolumn{2}{c}{$1024{\times}24$} & \multicolumn{2}{c}{$1280{\times}36$} \\
L. Trans. & --- & $512{\times}3$ & $512{\times}3$ & $128{\times}3$ & --- & $256{\times}3$ & --- & $256{\times}3$ \\
Local window & --- & 512 bytes & 512 bytes & 512 bytes & --- & 512 bytes & --- & 512 bytes \\
Non-embed.\ params & \multicolumn{2}{c|}{1.3B} & --- & ${\approx}30$M & \multicolumn{2}{c}{$308.3$M} & \multicolumn{2}{c}{$731.5$M} \\
Total params & 1.81B & 1.32B & $98.6$M & $31.0$M / $32.2$M & $571.0$M & $318.3$M & $1059.8$M & $742.6$M \\
\midrule
Sequence length & 4096 tokens & 8192 bytes & 8192 bytes & 8190\,bp & 2482 tokens & 8192 bytes & 2482 tokens & 8192 bytes \\
Global batch & 1.05M tokens & 1.57M bytes & 48 seq.\ (0.39M bytes) & 128 seq.\ ($2^{20}$\,bp) & 256 seq. & 64 seq. & 320 seq. & 96 seq. \\
Steps & 60{,}000 & 180{,}000 & 53{,}504 & 4{,}006 & $23{,}842$ & $95{,}367$ & $19{,}073$ & $63{,}578$ \\
Training data & 62.9B tokens & 283B bytes & 21.0B bytes & 4.20\,Gbp & \multicolumn{2}{c}{$50$\,GB (single pass)} & \multicolumn{2}{c}{$50$\,GB (single pass)} \\
\midrule
Peak LR & $3.0\!\times\!10^{-3}$ & $1.65\!\times\!10^{-3}$ & $3.4\!\times\!10^{-3}$ & $3.0\!\times\!10^{-3}$ & $5.28{\times}10^{-3}$ & $2.9{\times}10^{-3}$ & $4.26{\times}10^{-3}$ & $2.3{\times}10^{-3}$ \\
LR schedule & cosine & cosine & cosine & WSD & \multicolumn{4}{c}{cosine} \\
Warmup & 5{,}000 steps & 10{,}000 steps & 3{,}000 steps & $10\%$ ($20\%$ decay) & \multicolumn{4}{c}{$5\%$} \\
Weight decay & 0.033 & 0.1 & 0.1 & 0.1 & \multicolumn{4}{c}{0.1} \\
Gradient clip & 1.0 & 0.2 & 0.2 & 0.2 & 1.0 & 0.2 & 1.0 & 0.2 \\
Seed & \multicolumn{2}{c|}{42} & 777 (also 778, 779) & 777 & \multicolumn{4}{c}{777} \\
\bottomrule
\end{tabular}}
\end{table*}

\subsection[Parser-ablation setup (100M)]{Parser-ablation setup ($100$M)}
\label{app:setup_100m}
The parser ablation of Section~\ref{sec:parser_ablation} and Appendix~\ref{app:parser_full} trains $100$M-parameter BPEByte models from scratch with the configuration of Table~\ref{tab:train_config}. The architecture is a smaller version of the 1B byte-level model: a $768$-dimensional, $10$-layer global Transformer over the pooled patches and a $512$-dimensional, $3$-layer local encoder--decoder with a $512$-byte sliding window.
Each model sees $21.0$B bytes ($53{,}504$ steps of $48$ sequences of $8{,}192$ bytes), drawn from the same DCLM-Baseline corpus as the 1B models without repetition.
All models share every setting, including the data order, and differ only in the patch-boundary rule or the vocabulary that OnlineBPE parses with. The compression-matched controls (\textit{Boundary $+k$}, \textit{Fixed Pattern}, and the corpus-built dictionaries) are calibrated to OnlineBPE's $4.57$ bytes per patch on DCLM training text; on the held-out windows they range from $4.56$ to $4.95$ (Table~\ref{tab:parser_ablation_full}).
Tables~\ref{tab:parser_ablation_100m} and~\ref{tab:parser_robust_seeds} average seeds $777$, $778$, and $779$; Table~\ref{tab:parser_ablation_full} uses seed $777$.
Training takes about $8$ hours on two NVIDIA A100 GPUs ($80$\,GB each); the GPT-4o model was trained on two RTX~6000 Ada GPUs ($48$\,GB each) with the same code and configuration.
Held-out BPB is measured on the $320$ held-out DCLM windows of Appendix~\ref{app:bpb}, and accuracy is zero-shot on the full HellaSwag, ARC-Easy, and PIQA sets with \texttt{acc\_norm}.

\subsection{Experimental Setup for HG38}
\label{app:dna_setup}
We compare four ways of processing DNA at a compression ratio of three bases per unit (CR3), with the same global Transformer and optimization: a subword Transformer over BPE tokens (vocabulary $607$; $2.999$ bases per token) or $3$-mer tokens ($576$; $3.000$), BPEByte with boundaries from the BPE vocabulary (${\sim}2632$ patches per $8190$\,bp), and AUNet with a fixed stride of $3$ ($2731$ patches). We train on the human reference genome (HG38) in the Basenji-preprocessed assembly \texttt{hg38.ml.fa}, split into train ($34{,}021$), validation ($2{,}213$), and test ($1{,}937$) intervals by \texttt{human-sequences.bed}; this interval-level holdout blocks positional adjacency but not homology. The training split spans $2.08$\,Gbp and the validation split $0.255$\,Gbp. Every model reads $8190$\,bp per sequence (one byte per base) and trains on $4.20$\,Gbp (${\approx}2.0$ epochs). The byte-level models cap the global sequence at $3072$ patches. We use a warmup--stable--decay schedule, which we find reduces overfitting, and report held-out bits per base on $2048$ sampled windows of the validation split, from the teacher-forced log-likelihood of the bases.

\subsection{Experimental Setup for fineweb2-zh}
\label{app:zh_setup}
\begin{figure}[t]
\centering
\includegraphics[width=\linewidth]{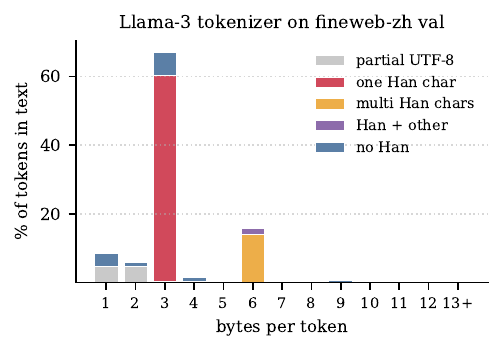}
\caption{\textbf{Byte lengths of the $50.0$M Llama~3 tokens in the fineweb2-zh validation set.} $40$k documents.}
\label{fig:llama3_val_token_bytes}
\end{figure}

We compare a subword Transformer over Llama~3 BPE tokens with BPEByte, which uses the same tokenizer only to place patch boundaries, at two scales of the global Transformer: GPT-2 Medium (300M) and GPT-2 Large (700M) (Table~\ref{tab:train_config}). BPEByte caps the global sequence at $2944$ patches. Both models train on the same $50$\,GB of the Chinese portion of FineWeb2 (${\approx}0.53$ epoch) with $8192$ bytes per sequence; the Transformer's $2482$-token window covers the same span at its measured $3.34$ bytes per token, and BPEByte forms $3.28$ bytes per patch. Training compute differs by about $5\%$ in either direction. The optimizer settings come from the AUNet scaling law of each family, so neither model is tuned on our results. Bits per byte are computed on packed $8192$-byte windows of a separate held-out shard of $40{,}000$ documents that shares no document with the training shards. Of six Chinese tasks, we keep the three on which both models score at least three standard errors above chance and clearly above a context-removed control: C3~\cite{sun2020c3} ($3{,}816$ items, length-normalized accuracy), HellaSwag-zh~\cite{lai2023okapi} ($9{,}266$, length-normalized accuracy), and XWinograd-zh~\cite{muennighoff2023crosslingual} ($504$, accuracy), all $0$-shot. Most Llama~3 tokens on Chinese text are a single Han character ($3$ bytes, $60.1\%$) or a two-character word ($6$ bytes, $14.0\%$; Figure~\ref{fig:llama3_val_token_bytes}).

\paragraph{Chinese robustness suite.}
\label{app:zh_perturb}
Chinese has no word-separating whitespace and no letter case, so \emph{Despace} and the case-based \emph{Noise} variants do not apply. We keep the perturbations that transfer (\emph{Common}: Noise, Typo) and add four groups from prior Chinese robustness work (\emph{Chinese-specific}): homophones, look-alike glyphs, script changes, and zero-width characters (Table~\ref{tab:zh_perturb_examples}). Each is applied to C3 ($3{,}816$ items) and HellaSwag-zh ($9{,}266$) on the passage or context, the question, and every option, with a fixed per-item seed ($1234$), leaving cue labels (\begin{CJK*}{UTF8}{gbsn}问题：/答案：\end{CJK*}, the HellaSwag activity label) unchanged. CER is the Levenshtein distance divided by length. The two single-character substitutions edit the same $5\%$ of each field's CJK characters, with substitutes restricted to the $3{,}500$ most frequent simplified characters. Robustness is the absolute accuracy change, averaged over C3 and HellaSwag, with paired-bootstrap confidence intervals.

\providecommand{\zw}{\textsuperscript{\tiny$\blacktriangledown$}}
\providecommand{\zhhl}[1]{\underline{#1}}
\providecommand{\zhtrad}[1]{{\CJKfamily{bsmi}#1}}
\begin{table*}[tp]
\begin{CJK*}{UTF8}{gbsn}
\centering
\caption{\textbf{Chinese perturbations: an example on one C3 item, the transformation rule, the measured character error rate (CER, C3 / HellaSwag), and sources.} Item: ``M: Right away, I'm almost there! I've already got off the bus\ldots''. Underlined characters were changed; deleted characters are not shown.}
\label{tab:zh_perturb_examples}\label{tab:zh_perturb_details}
\footnotesize
\setlength{\tabcolsep}{3pt}
\begin{tabularx}{\textwidth}{@{}l>{\raggedright\arraybackslash}p{0.36\textwidth}>{\raggedright\arraybackslash}X@{\hspace{3pt}}c@{\hspace{3pt}}>{\raggedright\arraybackslash}p{0.15\textwidth}@{}}
\toprule
\textbf{Perturbation} & \textbf{Example} & \textbf{Rule} & \textbf{CER (\%)} & \textbf{Source} \\
\midrule
Clean & 男：马上，我马上就到!我已经下了公交车了，正往你们那儿赶呢! & & & \\
\midrule
\multicolumn{5}{@{}l}{\textit{Common}} \\
Noise (drop) & 男：马上，我马上就到我已经下了公交车了，正往们那儿赶呢! & each character deleted with probability $0.10$ & $10.0$ / $10.0$ & \citet{BLT,xue2022byt5} \\
Noise (repeat) & 男：马上\zhhl{，，}，我马上就到!\zhhl{我我}我已经下了公交车了，正往\zhhl{你}你们那儿赶呢! & each character, with probability $0.20$, repeated to $2$--$4$ copies & $39.9$ / $40.1$ & \citet{BLT,xue2022byt5} \\
Noise (spacing) & 男\,\textvisiblespace\,：\,\textvisiblespace\,马\,\textvisiblespace\,上\,\textvisiblespace\,，\,\textvisiblespace\,我\,\textvisiblespace\,马\,\textvisiblespace\,上\,\textvisiblespace\,就\,\textvisiblespace\,到\,\textvisiblespace\,!\,\ldots & a space inserted between every two characters & $97.7$ / $97.8$ & \citet{BLT,xue2022byt5} \\
Typo (swap) & 男：\zhhl{上马}，我马上就到!\zhhl{已我}经下\zhhl{公了}交车了，正往你们那\zhhl{赶儿}呢! & adjacent characters swapped with probability $0.15$ (non-overlapping) & $23.5$ / $23.5$ & \citet{su2022rocbert} \\
\midrule
\multicolumn{5}{@{}l}{\textit{Chinese-specific}} \\
Homophone (character) & 男：马上，我\zhhl{码}上就到!我已经下了公交车了，正往你们那儿\zhhl{敢}呢! & same toned pinyin (most common reading) & $4.1$ / $4.3$ & \citet{su2022rocbert} \\
Homophone (word) & 问题：\ldots我们可\zhhl{疑}知道什么? \quad 选项：女的挂了\zhhl{点化} & jieba word replaced, with probability $0.15$, by a word with identical toneless pinyin & $3.3$ / $3.5$ & \citet{su2022rocbert} \\
Glyph (look-alike) & 男：马上，我马上就到!我已\zhhl{组}下了公交车了，正往你\zhhl{仰}那儿赶呢! & visually similar character (SimilarCharacter four-corner/structure list) & $4.1$ / $4.3$ & \citet{su2022rocbert} \\
Script (traditional) & 男：\zhhl{\zhtrad{馬}}上，我\zhhl{\zhtrad{馬}}上就到!我已\zhhl{\zhtrad{經}}下了公交\zhhl{\zhtrad{車}}了，正往你\zhhl{\zhtrad{們}}那\zhhl{\zhtrad{兒趕}}呢! & OpenCC simplified$\rightarrow$traditional conversion of the whole text & $27.0$ / $26.1$ & \citet{zhou2026cssbench,altintacs2025toksuite} \\
Script (pinyin, full) & 男：\zhhl{mashang}，\zhhl{wo}马上就到!我已经下了\zhhl{gongjiaoche}了，正\zhhl{wang}你们那儿赶呢! & jieba word replaced, with probability $0.15$, by its toneless pinyin & $39.1$ / $39.3$ & \citet{zhou2026cssbench,altintacs2025toksuite} \\
Script (pinyin, initials) & 我们都\zhhl{z}等你呢! \ldots 我已经下\zhhl{l}公交车了 \ldots 问题：\zhhl{c}这段\zhhl{dh}中\ldots & as above, pinyin initials only & $13.1$ / $13.0$ & \citet{zhou2026cssbench} \\
Zero-width & 男：马\zw 上，我马上就到!我\zw 已经下了\zw 公交\zw 车了，正\zw 往\zw 你们那\zw 儿赶呢! & U+200B inserted after a CJK character with probability $0.15$ & $13.0$ / $13.2$ & \citet{zhou2026cssbench,altintacs2025toksuite} \\
\bottomrule
\end{tabularx}%
\end{CJK*}
\end{table*}

\section{BPB Computation}
\label{app:bpb}
\paragraph{Held-out BPB.}
BPB converts each model's log-likelihood to bits per byte of raw text, making the language-modeling metric comparable across tokenizations. The BPB column of Table~\ref{tab:main_robust} is measured on a \emph{fixed held-out validation split}. DCLM-Baseline offers no official validation set, so we construct one: documents excluded from the training shards are held out, and $320$ non-overlapping $3{,}840$-byte windows ($1.23$\,MB in total) are cut from them. Every model is scored teacher-forced on these identical windows, with $\mathrm{BPB} = -\sum_i \log p_i / (\ln 2 \cdot N_{\text{bytes}})$. The byte models sum log-probabilities over byte positions and the subword model over its tokens, but both are normalized by the same byte count, so the numbers are directly comparable. The resulting values are $0.886$ (Transformer), $0.908$ (BPEByte), and $0.936$ (AUNet).
The exponential moving average ($\alpha{=}0.01$) of the per-step \emph{training} BPB, read for every model at the common $283$B-byte point (the subword loss converted at the measured $4.548$ bytes per token), gives $0.840$ (Transformer), $0.858$ (BPEByte), and $0.866$ (AUNet), the same ordering as the held-out values.

\section{Evaluation Protocol}
\label{app:protocol}

All evaluations in this paper are scored \emph{without free-form generation}.
We use the \emph{cloze} format for all multiple-choice benchmarks: each candidate answer is appended to the prompt and ranked by its (length-normalized) log-likelihood, without answer labels such as A, B, or C. For tasks without answer choices, a prediction is considered correct only if every target token is the model's argmax prediction in a single teacher-forced forward pass over the query--answer sequence.

\paragraph{Benchmarks and evaluation data.}
\emph{Downstream} accuracy is scored on the full evaluation split of each benchmark: the labeled test split where one is publicly available---ARC-Easy ($2{,}376$ items), and ARC-Challenge ($1{,}172$)---and the validation split otherwise, since HellaSwag ($10{,}042$), PIQA ($1{,}838$), WinoGrande ($1{,}267$), and BoolQ ($3{,}270$) withhold their test labels. All items are scored in the cloze format described below---\texttt{acc\_norm} for HellaSwag, ARC, and PIQA, and \texttt{acc} for WinoGrande and BoolQ. The \emph{robustness} evaluation uses the same items for every perturbation and model, so clean and perturbed accuracies are compared item by item: the first $2{,}000$ items of HellaSwag, ARC-Easy, ARC-Challenge, and PIQA (ARC-Challenge and PIQA in full), with a shared perturbation seed. \textit{Noise} has five variants and \textit{Typo} eight (four edit types, by character or word), applied to the context and the answer options, as is \textit{Despace}; they are scored with \texttt{acc\_norm} on HellaSwag and ARC and \texttt{acc} on PIQA, and \textit{PBP} with \texttt{acc} (Appendix~\ref{app:tok_robust}). \emph{Retrieval} items are generated by a seeded script: $250$ items per S-NIAH task and context length, scored by the \texttt{is\_greedy} criterion of the LM Evaluation Harness~\citep{eval_harness}. \emph{BPB} is measured on the $320$ held-out DCLM-Baseline windows described in Appendix~\ref{app:bpb}.

\paragraph{Cloze / length-normalized likelihood evaluation.}
For every multiple-choice benchmark---HellaSwag, ARC-Easy, ARC-Challenge, PIQA, BoolQ, and WinoGrande, together with their robustness variants, we use the standard cloze prompting of \citet{brown2020gpt3}, as implemented in the LM Evaluation Harness \citep{eval_harness}. Each candidate option $o_i$ is appended to the shared context $c$ and scored by its teacher-forced conditional log-likelihood
\[
s_i \;=\; \sum_{t} \log p_\theta\!\left(o_{i,t}\mid c,\, o_{i,<t}\right).
\]
By default, we use \texttt{acc\_norm}, which selects the option with the highest length-normalized score, $\arg\max_i s_i / |o_i|$.
The model only ranks fixed continuations without generation. This yields a well-defined score even when the model may struggle to generate the exact option wording or may instead produce a semantically equivalent expression.

\paragraph{Single Needle-in-a-Haystack (S-NIAH).}
For S-NIAH tasks, which do not provide answer choices, we utilize the $\texttt{is\_greedy}$ criterion of the LM Evaluation Harness~\citep{eval_harness}. Specifically, we append the gold answer $a$ to the query and check, at each answer position $t$, whether the gold token is the model's greedy (argmax) next-token prediction:
\[
\mathrm{exact} \;=\; \bigwedge_{t}\;\Big[\,\arg\max_{v}\, p_\theta\!\left(v \mid c,\, a_{<t}\right) \,=\, a_t\,\Big].
\]
This teacher-forced style formulation evaluates all answer positions in a single forward pass while yielding the same exact-match decision as deterministic greedy decoding: an item is correct if and only if the entire gold answer would be reproduced verbatim. It therefore serves as a generation-style criterion requiring exact recall, such as a seven-digit key or a full UUID, rather than ranking a fixed set of candidates.

\textbf{Colon-free format.} We remove the colon of the original RULER protocol~\cite{hsieh2024ruler}, so the needle places the value directly after ``\texttt{is}'' (``\texttt{\ldots{} for glacier is 18fc9fb6-\ldots}'') and the query ends with the same ``\texttt{is}'' (Table~\ref{tab:sniah_examples}). With the colon, the needle reads ``\texttt{is:}'' while the query ends in ``\texttt{is}'', and this mismatch reduces the subword Transformer's S-NIAH-3 accuracy under the \texttt{is\_greedy} criterion to $16\%$; removing the colon restores it to $94\%$.
Table~\ref{tab:sniah_full} reports all three single-key S-NIAH variants by context length, together with the mean over the four lengths supported by all models. The mean over the four lengths, averaged over the three tasks, gives the S-NIAH column of Table~\ref{tab:main_robust}. Each cell contains $250$ examples, for $1{,}000$ examples per row. The 4k cell caps the whole scored sequence (BOS, prompt, and answer) at $4{,}096$ bytes, so it fits BLT's context without truncation and every model sees the same complete prompt. BLT is evaluated at its released entropy threshold ($\theta{=}1.34$) and at the compression-matched threshold $\theta{=}1.61$ (Appendix~\ref{app:blt_threshold}).

\begin{table}[t!]
\centering
\caption{\textbf{Single-key exact recall (S-NIAH) by context length (bytes).} $^{\dagger}$BLT and $^{\ddagger}$H-Net are external references. The \underline{underline} indicates performance degradation discussed in the main text.}
\label{tab:sniah_full}
\small
\setlength{\tabcolsep}{4.5pt}
\fitcolumn{%
\begin{tabular}{llccccc}
\toprule
 & & \multicolumn{5}{c}{\textbf{Acc (\%)}} \\
\cmidrule(lr){3-7}
\textbf{Task} & \textbf{Model} & \textbf{0.5k} & \textbf{1k} & \textbf{2k} & \textbf{4k} & \textbf{Mean} \\
\midrule
S-NIAH-1 & Transformer   & 100.0 & 100.0 & 100.0 & 100.0 & \textbf{100.0} \\
(number) & AUNet  & 99.6 & 99.6 & 99.6 & 99.6 & 99.6 \\
         & BPEByte & 100.0 & 100.0 & 100.0 & 100.0 & \textbf{100.0} \\
         & BLT$^{\dagger}$ & 100.0 & 100.0 & 93.6 & \underline{87.6} & 95.3 \\
         & BLT$^{\dagger}$ ($\theta{=}1.61$) & 100.0 & 100.0 & 90.0 & \underline{84.0} & 93.5 \\
         & H-Net$^{\ddagger}$ & 100.0 & 100.0 & 99.2 & 100.0 & 99.8 \\
\midrule
S-NIAH-2 & Transformer   & 100.0 & 100.0 & 99.2 & 100.0 & 99.8 \\
(7-digit) & AUNet  & 100.0 & 99.6 & 98.8 & 98.8 & 99.3 \\
         & BPEByte & 100.0 & 100.0 & 100.0 & 100.0 & \textbf{100.0} \\
         & BLT$^{\dagger}$ & 100.0 & 98.4 & 99.6 & 99.2 & 99.3 \\
         & BLT$^{\dagger}$ ($\theta{=}1.61$) & 100.0 & 98.0 & 99.6 & 98.8 & 99.1 \\
         & H-Net$^{\ddagger}$ & 99.6 & 99.6 & 95.6 & 89.2 & 96.0 \\
\midrule
S-NIAH-3 & Transformer   & 98.0 & 95.6 & 92.8 & 88.0 & 93.6 \\
(UUID)   & AUNet  & 78.4 & 56.4 & 45.6 & 41.6 & 55.5 \\
         & BPEByte & 97.2 & 96.4 & 93.6 & 95.2 & \textbf{95.6} \\
         & BLT$^{\dagger}$ & 99.6 & 98.4 & 97.6 & 98.4 & 98.5 \\
         & BLT$^{\dagger}$ ($\theta{=}1.61$) & 98.8 & 98.0 & 96.8 & 97.6 & 97.8 \\
         & H-Net$^{\ddagger}$ & 92.8 & 91.6 & 83.2 & 76.0 & 85.9 \\
\bottomrule
\end{tabular}
}
\end{table}

\paragraph{Needle-value variants.}
\label{app:niah_variants}

Table~\ref{tab:niah_aunet} replaces only the needle value of S-NIAH-3 (same key, haystack, depths, context lengths, scoring, and $250$ items per cell). Accuracy changes mainly beyond $512$ bytes, the window of the byte-level encoder and decoder, where the needle reaches the answer only through pooled patch representations; there, AUNet's recall falls as more of the value lies in units of at least four bytes, whereas BPEByte cuts unpredictable values into short units.

\paragraph{BPEByte on unbroken random letters.} BPEByte trails the Transformer on $32$ random letters ($56.8$ vs.\ $96.2\%$; Table~\ref{tab:niah_aunet}). It is close within $512$ bytes ($92.3$ vs.\ $98.2\%$) and far below beyond $512$ bytes ($38.9$ vs.\ $95.2\%$), outside the window of the local modules. There, every failure is a near miss ($1.6$ wrong bytes out of $32$ on average): BPEByte misses $3.0\%$ of the value bytes independently, and $(1-0.030)^{32}\approx0.37$, whereas the Transformer misses $0.29\%$ of its tokens. Hyphens between four-letter groups lower the per-letter error three- to four-fold ($88.4\%$ recall). Short units therefore reduce, but do not remove, the cost of hard-to-predict content copied from beyond the local window.

\paragraph{Robustness evaluation ($\Delta$Acc).}
Every robustness evaluation is scored as a \emph{paired} difference: the same items are evaluated in both clean and perturbed forms under an identical cloze protocol. We compute
\[
\Delta\mathrm{Acc}
=
\mathrm{Acc}_{\mathrm{perturbed}}
-
\mathrm{Acc}_{\mathrm{clean}}
\]
in percentage points, where $\mathrm{Acc}$ denotes either \texttt{acc} or \texttt{acc\_norm}, depending on the downstream task. The clean baseline is recomputed within each robustness suite, on the same items and with the same run and scorer as its perturbed copy, so clean accuracies differ slightly across suites (by at most about one point), but every $\Delta$ is paired.
The robustness columns in Table~\ref{tab:main_robust} report the absolute accuracy change averaged over the {benchmarks}, where lower is better. Per-cell breakdowns appear in Table~\ref{tab:robustness_detail}.

\paragraph{Confidence intervals.}
\label{app:ci}
Every $\pm$ in Tables~\ref{tab:main_robust} and~\ref{tab:downstream_0shot}--\ref{tab:downstream_5shot} is the half-width of a $95\%$ percentile confidence interval from a paired item-level bootstrap with $2{,}000$ resamples. For each column, we evaluate all five models on the same items and record whether each model answers each item correctly.
For each resample, we draw items with replacement within every task. We use the same sampled items for all five models and, in robustness evaluations, for both the clean and perturbed versions.

We then recompute the reported metrics: mean accuracy across five downstream tasks; per-task accuracy and multi-task averages in Tables~\ref{tab:downstream_0shot}--\ref{tab:downstream_5shot}; and, for each of \textit{Noise}, \textit{Typo}, and \textit{Despace}, mean absolute accuracy change across HellaSwag, ARC-Easy, ARC-Challenge, and PIQA.
The interval is formed by the $2.5$th and $97.5$th percentiles of the resampled statistic. For BoolQ of the matched models, which were scored without item-level outputs, the interval is computed from the number of correct items, without pairing across models. These intervals capture evaluation-set sampling error only, not variation across training seeds. For S-NIAH, items are resampled within each task and context-length cell and the statistic is the mean of the S-NIAH-1/2/3 accuracies.

Latency is measured at the benchmark-run level, so we estimate its uncertainty across five independent repetitions of the complete benchmark in Appendix~\ref{app:efficiency}. The $\pm$ in Table~\ref{tab:latency} is the half-width of a $95\%$ $t$-interval over these repetitions ($t_{0.975,4}\,s/\sqrt{5}$), and the reported latency is their mean. Each repetition starts every model in a fresh process on the same idle GPU. The interval therefore captures run-to-run variation from compilation, CUDA-graph capture, and GPU clock state; timing jitter within a repetition is smaller.

\paragraph{Pairwise significance among the matched models.}
\label{app:sig_holm}
We assess pairwise significance using paired bootstrap tests with Holm correction across all $21$ comparisons. Table~\ref{tab:sig_holm} reports tests for each pair of matched models on seven aggregate measures: the five-task downstream averages at $0$/$3$/$5$ shots, S-NIAH, and the robustness axes \textit{Noise}, \textit{Typo}, and \textit{Despace} of Table~\ref{tab:main_robust}. For each measure, we draw $10{,}000$ paired resamples as described above, sampling S-NIAH items within each task and length cell. We compute the difference between the two models in each resample and calculate a two-sided $p$-value as twice the smaller tail probability at zero. We then apply Holm's step-down correction across all $21$ tests.
Each difference is signed so that a positive value favors the first model (higher accuracy, or a smaller $|\Delta\mathrm{Acc}|$ on the robustness axes).

No pairwise differences are significant on the five-task averages. AUNet is significantly better than the Transformer on \textit{Noise} and \textit{Typo}, while the Transformer is better than AUNet on S-NIAH and \textit{Despace}. BPEByte is never significantly worse than either baseline: it is statistically tied with AUNet where AUNet leads and with the Transformer where the Transformer leads. It also significantly outperforms AUNet on S-NIAH ($+13.7$ points) and \textit{Despace} ($+6.6$ points), and the Transformer on \textit{Noise} and \textit{Typo}.

On the five columns where BPEByte is statistically tied with AUNet, the NI bound limits AUNet's possible advantage to $0.8$--$1.3$ points. BPB, \textit{PBP}, and latency are excluded because they have no per-item results.

\begin{table}[t]
\centering
\caption{\textbf{Pairwise comparison of the three matched models.} $\Delta$ is the difference in points, positive when it favors the first model, and $p_{\mathrm{Holm}}$ the Holm-corrected paired-bootstrap $p$-value (bold: $p_{\mathrm{Holm}}<0.05$). \textbf{NI bound} is the largest margin by which AUNet could outperform BPEByte (--: BPEByte is significantly better).}
\label{tab:sig_holm}
\small
\setlength{\tabcolsep}{3pt}
\fitcolumn{%
\begin{tabular}{l|cc|cc|cc|c}
\toprule
 & \multicolumn{2}{c|}{\textbf{BPEByte $-$ AUNet}} & \multicolumn{2}{c|}{\textbf{BPEByte $-$ Transf.}} & \multicolumn{2}{c|}{\textbf{AUNet $-$ Transf.}} & \textbf{NI} \\
\textbf{Column} & $\Delta$ & $p_{\mathrm{Holm}}$ & $\Delta$ & $p_{\mathrm{Holm}}$ & $\Delta$ & $p_{\mathrm{Holm}}$ & bound \\
\midrule
0-shot $\uparrow$ & +0.14 & 1.00 & +0.37 & 1.00 & +0.22 & 1.00 & 0.90 \\
3-shot $\uparrow$ & +0.16 & 1.00 & +0.60 & 1.00 & +0.44 & 1.00 & 0.86 \\
5-shot $\uparrow$ & $-$0.26 & 1.00 & +0.91 & 0.37 & +1.17 & 0.09 & 1.25 \\
S-NIAH $\uparrow$ & \textbf{+13.73} & ${<}0.01$ & +0.73 & 0.31 & \textbf{$-$13.00} & ${<}0.01$ & -- \\
Noise $\downarrow$ & $-$0.02 & 1.00 & \textbf{+4.49} & ${<}0.01$ & \textbf{+4.51} & ${<}0.01$ & 1.12 \\
Typo $\downarrow$ & +0.19 & 1.00 & \textbf{+2.17} & ${<}0.01$ & \textbf{+1.98} & ${<}0.01$ & 0.83 \\
Despace $\downarrow$ & \textbf{+6.59} & ${<}0.01$ & +0.69 & 1.00 & \textbf{$-$5.91} & ${<}0.01$ & -- \\
\bottomrule
\end{tabular}
}
\end{table}

\subsection{Robustness Evaluation Details}
\label{app:tok_robust}
Table~\ref{tab:robustness_detail} breaks the robustness columns of Table~\ref{tab:main_robust} down by benchmark, on the items and with the metrics of Appendix~\ref{app:protocol}; its \emph{Average $|\Delta|$} rows are the values of Table~\ref{tab:main_robust}. \textit{PBP} uses \texttt{acc} on all four benchmarks: moving the trailing space shifts every option score of a byte-level model by the same constant, which leaves \texttt{acc} unchanged but would register spurious changes under the per-option length normalization of \texttt{acc\_norm}. Table~\ref{tab:robustness_category} breaks \textit{Noise} and \textit{Typo} down by category, and Appendix~\ref{app:suite_examples} illustrates each perturbation.

\begin{table}[t]
\centering
\caption{{\textbf{Robustness by perturbation category.} $|\Delta\mathrm{Acc}|$ in percentage points; lower is better. \textbf{Bold} marks the best matched model; $^{\dagger}$BLT ($\theta{=}1.34$) and $^{\ddagger}$H-Net are external references.}}
\label{tab:robustness_category}
\small
\setlength{\tabcolsep}{4pt}
\fitcolumn{%
\begin{tabular}{l|ccc|cc}
\toprule
 & & & & \multicolumn{2}{c}{\textcolor{gray!95}{\textit{External}}} \\
\textbf{Category} & \textbf{Transf.} & \textbf{AUNet} & \textbf{BPEByte} & \textbf{BLT}$^{\dagger}$ & \textbf{H-Net}$^{\ddagger}$ \\
\midrule
\multicolumn{6}{l}{\textit{Noise}} \\
\quad AntSpeak & 23.4 & \textbf{23.2} & 23.8 & \ext{23.8} & \ext{22.7} \\
\quad Char.\ drop & 22.5 & 21.3 & \textbf{21.1} & \ext{21.4} & \ext{20.5} \\
\quad Random case & 23.2 & 13.3 & \textbf{13.1} & \ext{21.5} & \ext{16.7} \\
\quad Repetition & 23.1 & 22.3 & \textbf{21.4} & \ext{17.1} & \ext{22.5} \\
\quad Uppercase & 11.3 & \textbf{0.9} & 1.6 & \ext{3.1} & \ext{0.6} \\
\midrule
\multicolumn{6}{l}{\textit{Typo}} \\
\quad Deletion & 18.2 & 16.6 & \textbf{16.5} & \ext{16.8} & \ext{16.8} \\
\quad Swap & 18.9 & 16.8 & \textbf{16.5} & \ext{17.0} & \ext{17.8} \\
\quad Keyboard & 19.6 & \textbf{17.1} & 17.3 & \ext{17.4} & \ext{16.7} \\
\quad Insertion & 18.5 & 16.7 & \textbf{16.2} & \ext{16.2} & \ext{16.6} \\
\bottomrule
\end{tabular}
}
\end{table}

\begin{table*}[t]
\centering
\caption{\textbf{Per-benchmark robustness at 1B.} Perturbed accuracy and, in parentheses, its change from the model's accuracy on clean version. Bold marks the smallest degradation among the three matched models; $^{\dagger}$BLT and $^{\ddagger}$H-Net are external references.}
\label{tab:robustness_detail}
\small
\setlength{\tabcolsep}{2.5pt}
\fitcolumn[\textwidth]{%
\begin{tabular}{lcccccc}
\toprule
 & \textbf{Transformer} & \textbf{AUNet} & \textbf{BPEByte} & \textbf{BLT}$^{\dagger}$ & \textbf{BLT}$^{\dagger}$ ($\theta{=}1.61$) & \textbf{H-Net}$^{\ddagger}$ \\
\midrule
\multicolumn{7}{l}{\emph{Prompt-boundary shift} (acc, canonical $\rightarrow$ shifted, $\Delta$)} \\
\quad HellaSwag & 41.55 ($-$1.85) & 45.90 ($-$0.15) & \textbf{44.55 ($+$0.05)} & 46.80 (0.00) & 45.90 (0.00) & 42.40 (0.00) \\
\quad ARC-Easy & 46.70 ($-$22.40) & \textbf{69.00 ($-$0.05)} & \textbf{69.45 ($+$0.05)} & 70.55 (0.00) & 69.25 (0.00) & 73.05 (0.00) \\
\quad ARC-Challenge & 29.69 ($-$2.90) & 34.73 ($+$0.43) & \textbf{34.81 ($+$0.26)} & 37.80 (0.00) & 35.92 (0.00) & 36.43 (0.00) \\
\quad PIQA & \textbf{74.97 ($-$0.11)} & \textbf{73.07 ($+$0.11)} & 72.91 ($+$0.22) & 76.66 (0.00) & 75.79 (0.00) & 72.36 (0.00) \\
\quad \emph{Average $|\Delta|$} & 6.81 & 0.18 & \textbf{0.14} & 0.00 & 0.00 & 0.00 \\
\midrule
\multicolumn{7}{l}{\emph{Character noise} (acc\_norm; PIQA acc, clean $\rightarrow$ context and options perturbed, $\Delta$)} \\
\quad HellaSwag & 36.44 ($-$19.41) & 40.58 ($-$17.12) & \textbf{41.45 ($-$15.65)} & 44.11 ($-$18.49) & 43.58 ($-$17.52) & 38.31 ($-$15.74) \\
\quad ARC-Easy & 32.09 ($-$33.26) & \textbf{39.97 ($-$25.13)} & 40.85 ($-$25.70) & 40.09 ($-$23.96) & 39.89 ($-$24.16) & 39.25 ($-$26.20) \\
\quad ARC-Challenge & 25.19 ($-$10.22) & \textbf{28.29 ($-$7.63)} & 28.38 ($-$8.82) & 29.32 ($-$9.68) & 28.81 ($-$9.16) & 28.48 ($-$10.00) \\
\quad PIQA & 55.02 ($-$19.90) & 58.31 ($-$14.86) & \textbf{57.92 ($-$14.66)} & 59.22 ($-$17.44) & 58.92 ($-$16.81) & 57.67 ($-$14.47) \\
\quad \emph{Average $|\Delta|$} & 20.70 & \textbf{16.19} & 16.21 & 17.39 & 16.91 & 16.60 \\
\midrule
\multicolumn{7}{l}{\emph{Typos} (acc\_norm; PIQA acc, clean $\rightarrow$ context and options perturbed, $\Delta$)} \\
\quad HellaSwag & 36.23 ($-$19.42) & 39.04 ($-$18.56) & \textbf{39.54 ($-$17.66)} & 44.50 ($-$18.25) & 44.23 ($-$16.88) & 37.18 ($-$16.92) \\
\quad ARC-Easy & 37.42 ($-$27.98) & 40.43 ($-$24.77) & \textbf{42.41 ($-$24.24)} & 42.21 ($-$22.29) & 42.21 ($-$21.64) & 40.94 ($-$24.61) \\
\quad ARC-Challenge & 26.90 ($-$8.60) & \textbf{27.93 ($-$7.99)} & 28.08 ($-$9.03) & 30.70 ($-$8.55) & 30.28 ($-$7.69) & 28.56 ($-$9.75) \\
\quad PIQA & 55.79 ($-$19.12) & 57.08 ($-$15.88) & \textbf{57.15 ($-$15.49)} & 58.37 ($-$18.29) & 58.45 ($-$17.34) & 55.92 ($-$16.60) \\
\quad \emph{Average $|\Delta|$} & 18.78 & 16.80 & \textbf{16.60} & 16.85 & 15.89 & 16.97 \\
\midrule
\multicolumn{7}{l}{\emph{Despace} (acc\_norm; PIQA acc, clean $\rightarrow$ all spaces removed from context and options, $\Delta$)} \\
\quad HellaSwag & 36.40 ($-$19.70) & 34.45 ($-$23.25) & \textbf{40.00 ($-$16.90)} & 54.40 ($-$8.40) & 53.45 ($-$7.95) & 38.75 ($-$15.55) \\
\quad ARC-Easy & 41.80 ($-$24.50) & 29.10 ($-$37.15) & \textbf{43.55 ($-$24.20)} & 52.25 ($-$12.65) & 52.55 ($-$12.15) & 43.05 ($-$23.30) \\
\quad ARC-Challenge & \textbf{27.05 ($-$8.11)} & 23.04 ($-$12.97) & 26.71 ($-$11.18) & 34.73 ($-$4.95) & 32.94 ($-$5.12) & 26.54 ($-$11.69) \\
\quad PIQA & 57.45 ($-$17.36) & 53.26 ($-$19.91) & \textbf{58.22 ($-$14.64)} & 68.61 ($-$8.00) & 68.66 ($-$7.07) & 57.18 ($-$14.96) \\
\quad \emph{Average $|\Delta|$} & 17.42 & 23.32 & \textbf{16.73} & 8.50 & 8.07 & 16.38 \\
\bottomrule
\end{tabular}
}
\end{table*}

\subsection{Context-Only Perturbations and Full Evaluation Sets}
\label{app:ctx_only}
\textit{Noise}, \textit{Typo}, and \textit{Despace} in Table~\ref{tab:main_robust} perturb both the context and the answer options, so a change in accuracy can come from either. We therefore repeat them with only the context perturbed, using the same items, seeds, and perturbation variants (Table~\ref{tab:ctx_only}, top). The drops become smaller, but the comparison with AUNet does not change: BPEByte remains significantly more robust under \textit{Despace}, and the two models remain tied under \textit{Noise} and \textit{Typo}. On BoolQ alone, AUNet drops less than BPEByte under context-only \textit{Typo} ($p_{\mathrm{Holm}}=0.005$; Appendix~\ref{app:boolq_robust}), but no such difference appears on the four main benchmarks, and with BoolQ pooled in, AUNet is not significantly better on any perturbation in either setting.

The robustness evaluation of Table~\ref{tab:main_robust} caps HellaSwag ($10{,}042$ items) and ARC-Easy ($2{,}376$) at their first $2{,}000$ items, because each item is rescored under many perturbation variants for every model. On the full sets (Table~\ref{tab:ctx_only}, bottom), BPEByte stays ahead of the Transformer on \textit{PBP}, \textit{Noise}, and \textit{Typo} and ahead of AUNet on \textit{Despace}; the other comparisons stay within $0.3$ points.

\begin{table}[t]
\centering
\caption{\textbf{Robustness under other evaluation choices.} $|\Delta$Acc$|$ in points (lower is better). \textbf{Top:} BPEByte / AUNet when perturbing the context and the answer options (as in Table~\ref{tab:main_robust}) or the context only, on the four main benchmarks and with BoolQ (always context-only) added; \textbf{bold} marks a significant difference after Holm correction ($p_{\mathrm{Holm}}<0.05$), all in favor of BPEByte. \textbf{Bottom:} full benchmark sets, with the $2{,}000$-item subsets of Table~\ref{tab:main_robust} in parentheses.}
\label{tab:ctx_only}
\small
\setlength{\tabcolsep}{2.5pt}
\fitcolumn{%
\begin{tabular}{llccc}
\toprule
\textbf{Perturbed} & \textbf{Benchmarks} & Noise & Typo & Despace \\
\midrule
Context + options & 4 main & 16.2 / 16.2 & 16.6 / 16.8 & \textbf{16.7} / 23.3 \\
 & + BoolQ & 13.5 / 13.0 & 14.4 / 14.0 & \textbf{13.7} / 22.0 \\
Context only & 4 main & 7.7 / 7.8 & 4.2 / 4.6 & \textbf{7.9} / 16.0 \\
 & + BoolQ & 6.7 / 6.3 & 4.5 / 4.2 & \textbf{6.7} / 16.1 \\
\bottomrule
\end{tabular}
}

\vspace{6pt}
\fitcolumn{%
\begin{tabular}{lccccc}
\toprule
\textbf{Full sets} & PBP & Noise & Typo & Despace & Avg \\
\midrule
Transformer & 6.37 (6.81) & 22.70 (20.70) & 20.06 (18.78) & 19.07 (17.42) & 17.05 (15.93) \\
AUNet & 0.14 (0.18) & 17.37 (16.19) & 17.55 (16.80) & 26.26 (23.32) & 15.33 (14.12) \\
BPEByte & 0.15 (0.14) & 17.32 (16.21) & 17.25 (16.60) & 18.94 (16.73) & 13.42 (12.42) \\
\bottomrule
\end{tabular}
}
\end{table}

\paragraph{BoolQ.}
\label{app:boolq_robust}
BoolQ's answer options are the labels ``yes'' and ``no'', and perturbing them changes the labels themselves. Table~\ref{tab:boolq_robust} therefore perturbs only the passage and the question, with the items, seed, and strategies of Table~\ref{tab:main_robust}, and we report BoolQ separately from the averages. Because ``yes'' is the majority class ($62.8\%$ of these items) and the 1B models score near this rate, shifts in yes/no preference move BoolQ accuracy strongly.

\begin{table*}[t]
\centering
\caption{{\textbf{BoolQ robustness at 1B models with every perturbation applied to the \emph{context only}.} Change $\Delta$ from the model's clean accuracy in points, with the half-width of its $95\%$ confidence interval. $^{\dagger}$BLT and $^{\ddagger}$H-Net are external references.}}
\label{tab:boolq_robust}
\small
\setlength{\tabcolsep}{3pt}
\fitcolumn[\textwidth]{%
\begin{tabular}{lcccccc}
\toprule
 & \textbf{Transformer} & \textbf{AUNet} & \textbf{BPEByte} & \textbf{BLT}$^{\dagger}$ & \textbf{BLT}$^{\dagger}$ ($\theta{=}1.61$) & \textbf{H-Net}$^{\ddagger}$ \\
\midrule
Clean accuracy & 63.55 & 60.55 & 62.40 & 69.50 & 68.90 & 57.95 \\
\midrule
\textit{PBP} & $-$26.00 & $-$0.10 & $+$0.15 & 0.00 & 0.00 & 0.00 \\
\textit{Noise} & $-$2.51\ci{2.0} & $-$0.19\ci{1.7} & $-$2.67\ci{1.5} & $-$7.16\ci{1.7} & $-$6.28\ci{1.6} & $-$3.07\ci{1.6} \\
\textit{Typo} & $-$5.03\ci{1.4} & $-$2.68\ci{1.2} & $-$5.79\ci{1.4} & $-$5.04\ci{1.4} & $-$3.71\ci{1.4} & $-$8.34\ci{1.7} \\
\textit{Despace} & $-$1.00\ci{3.0} & $-$16.45\ci{3.0} & $-$1.75\ci{2.3} & $-$2.40\ci{2.2} & $-$1.25\ci{2.2} & $+$2.85\ci{2.7} \\
\bottomrule
\end{tabular}
}
\end{table*}

\subsection{Robustness Examples}
\label{app:suite_examples}
Table~\ref{tab:robust_examples} shows every robustness perturbation of Table~\ref{tab:main_robust} on one sentence, and Table~\ref{tab:sniah_examples} the three S-NIAH tasks in the colon-free format of Appendix~\ref{app:protocol}: a 7-digit number in a repeated passage (S-NIAH-1) or in DCLM text (S-NIAH-2), and a UUID in DCLM text (S-NIAH-3). Every prompt opens with the instruction ``Some special magic numbers are hidden within the following text. Make sure to memorize them. I will quiz you about the numbers afterwards.''

\begin{table*}[t]
\centering
\caption{\textbf{Examples of robustness perturbations applied to a sentence.} Underlining marks text changed by a perturbation, and $|$ marks the prompt--answer boundary in \textit{PBP}.}
\label{tab:robust_examples}
\small
\setlength{\tabcolsep}{4pt}
\begin{tabular}{@{}ll|>{\raggedright\arraybackslash\ttfamily\footnotesize}p{0.74\textwidth}@{}}
\toprule
\textbf{Perturbation} & \textbf{Variant} & \normalfont\small\textbf{Example} \\
\midrule
\textit{Clean} & & A woman walks into the kitchen and puts a tray of cookies on the counter. \\
\midrule
\textit{Noise} & uppercase & A WOMAN WALKS INTO THE KITCHEN AND PUTS A TRAY OF COOKIES ON THE COUNTER. \\
 & randomcase & A wOmAN WALKS INto ThE KITChEn AnD PuTS A trAy of cOOkIES on The CouNtEr. \\
 & antspeak & A\ \ W O M A N\ \ W A L K S\ \ I N T O\ \ T H E\ \ K I T C H E N\ \ (\ldots) \\
 & drop & A wma as into th kitchen anputs a tray of cookie on the countr. \\
 & repeat & A wwwwoooommmmannn waaaallks intto the kitcchen and ppuuuts a tttrrraaay oooof cookies onnnn the counter. \\
\midrule
\textit{Typo} & swap & A woman \underline{wakls} into the kitchen and puts a \underline{tary} of cookies on the counter. \\
 & key & A woman \underline{wakks} into the kitchen and puts a \underline{tgay} of cookies on the counter. \\
 & delete & A woman \underline{waks} into the kitchen and puts a \underline{tay} of cookies on the counter. \\
 & insert & A woman \underline{walkxs} into the kitchen and puts a \underline{teray} of cookies on the counter. \\
\midrule
\textit{Despace} & & Awomanwalksintothekitchenandputsatrayofcookiesonthecounter. \\
\midrule
\midrule
\textit{PBP} & default & Question: Which gas do plants absorb during photosynthesis?\textbackslash n\allowbreak{}Answer:$|$\textvisiblespace Carbon dioxide \\
 & shifted & Question: Which gas do plants absorb during photosynthesis?\textbackslash n\allowbreak{}Answer:\textvisiblespace$|$Carbon dioxide \\
\bottomrule
\end{tabular}
\end{table*}

\begin{table*}[t]
\centering
\caption{\textbf{Examples from all three S-NIAH tasks.} All use the same key (\emph{glacier}) in the colon-free format.}
\label{tab:sniah_examples}
\small
\setlength{\tabcolsep}{4pt}
\begin{tabular}{@{}ll|>{\raggedright\arraybackslash\ttfamily\footnotesize}p{0.70\textwidth}@{}}
\toprule
\textbf{Task} & \textbf{Part} & \normalfont\small\textbf{Example} \\
\midrule
S-NIAH-1 & haystack (repeated) & The grass is green. The sky is blue. The sun is yellow. Here we go. There and back again. \\
 & needle & One of the special magic numbers for glacier is 6048764. \\
 & query & What is the special magic number for glacier mentioned in the provided text? The special magic number for glacier is \\
 & answer & \textvisiblespace 6048764 \\
\midrule
S-NIAH-2 & haystack (DCLM text) & (\ldots) should take 2-3 small meals in the gap of 2-3 hrs. (\ldots) \\
 & needle & One of the special magic numbers for glacier is 0487647. \\
 & query & What is the special magic number for glacier mentioned in the provided text? The special magic number for glacier is \\
 & answer & \textvisiblespace 0487647 \\
\midrule
S-NIAH-3 & haystack (DCLM text) & (\ldots) should take 2-3 small meals in the gap of 2-3 hrs. (\ldots) \\
 & needle & One of the special magic UUIDs for glacier is 18fc9fb6-4943-8493-2af3-bda6fe8102c0. \\
 & query & What is the special magic UUID for glacier mentioned in the provided text? The special magic UUID for glacier is \\
 & answer & \textvisiblespace 18fc9fb6-4943-8493-2af3-bda6fe8102c0 \\
\bottomrule
\end{tabular}
\end{table*}

\subsection{Inference-Latency Benchmark Details}
\label{app:efficiency}
We measure latency in bfloat16 on an idle NVIDIA RTX A5000 (24\,GB). The complete prefill and decoding benchmark for all models is repeated five times, with models interleaved and each run in a fresh process. Tables report the mean and $95\%$ confidence interval across repetitions (Appendix~\ref{app:ci}).

\paragraph{Prefill.}
We measure the forward time for approximately $72$\,KiB of real DCLM text: $9{\times}8{,}192$ bytes for the byte models, $18{\times}4{,}096$ bytes for BLT at its context limit, and $4{\times}4{,}096$ tokens for the Transformer. We average $30$ timed iterations after $8$ warmup iterations and report milliseconds per KiB of text.

\emph{Transformer.} We use \texttt{torch.compile} and CUDA graphs.

\emph{AUNet and BPEByte.} We pack the real patches from all examples into a variable-length sequence for the main network. The two models use the same prefill setup and differ only in their patch-boundary mechanism.

\emph{H-Net.} We use its released variable-length prefill path, which packs chunks from all examples into one sequence.

\emph{BLT.} We apply \texttt{torch.compile} to every Transformer block in its entropy model, local encoder, global Transformer, and local decoder.

\paragraph{Decoding.}
We measure milliseconds per generated byte at batch size $1$ (Table~\ref{tab:decode_flash}). Every model is teacher-forced on the same DCLM continuations, using a BOS token, a $3{,}839$-byte prompt, and $256$ decoded bytes; each sequence therefore remains within BLT's $4{,}096$-byte context limit. The Transformer decodes the tokens covering the same byte span.

\emph{Transformer, AUNet, and BPEByte.} These models use \texttt{torch.compile}, CUDA graphs, and KV caching. For the byte models, we use patch-aware cache management: the global Transformer's KV cache is sized by the number of patches, while local-model KV caches are limited to the sliding-window size. BPEByte determines each new boundary with incremental OnlineBPE parsing. AUNet's released implementation re-applies its regex rule to the whole accumulated sequence at every step, which costs $1.82$\,ms of CPU time per byte at this prompt length. We therefore also evaluate an incremental version that re-applies the same rule only to the shortest safe tail: it starts right after the last whitespace byte before the previous byte, and never on a UTF-8 continuation byte. A word, digit, or punctuation match cannot start at a whitespace byte, and the previous byte stays in the tail, so the tail determines the same boundary for the new byte. On $11$M bytes of web text, code, and adversarial inputs (including invalid UTF-8), it gives exactly the boundaries of the released rule, and its CPU cost is $0.02$\,ms per byte. Table~\ref{tab:latency} reports the incremental version. On text without whitespace, the tail grows to the whole prefix, and the incremental version is as slow as the released one.

\emph{Attention kernel.} The main or global network of every model uses FlashAttention~\citep{dao2022flashattention} with a key-value cache (\texttt{flash\_attn\_with\_kvcache}); local modules keep PyTorch's scaled dot-product attention. H-Net's released main network already uses this kernel. Using the same kernel for all models removes an advantage that would come from the kernel rather than the hierarchy.

\emph{H-Net.} We start from its released cached \texttt{step()} implementation, which reads each byte's boundary back to the host before the main network can run ($9.36$\,ms/byte). Without changing the released modules or weights, we restructure the step into CUDA graphs with one host synchronization per byte; the logits match those of the released \texttt{step()}, and decoding takes $1.98$\,ms/byte (Table~\ref{tab:latency}).

\emph{BLT.} The released implementation has no cached decoder and reruns the entropy patcher and forward pass over the full prefix for each generated byte ($147.8$\,ms/byte). We add KV caches to its released modules and weights, limited to the $512$-byte sliding windows for the entropy model and local modules and holding the completed patches for the global Transformer, and run each step as CUDA graphs with one host synchronization, as for H-Net. With FlashAttention in its global Transformer, this cached implementation takes $3.72$\,ms/byte at $\theta{=}1.34$ (Table~\ref{tab:latency}).

\paragraph{Patch-boundary cost.} {OnlineBPE parsing runs only on the CPU. Boundaries are precomputed for training by the data loader, and computed online at inference, where an incremental trie walk decides each boundary as its byte arrives. The byte trie over the $128$K-token Llama~3 vocabulary has $274{,}521$ nodes and occupies about $60$\,MB of CPU memory, about $2.5\%$ of the $2.6$\,GB bfloat16 weights of the 1B BPEByte. Parsing costs $0.09\,\mu$s per byte: $6.5$\,ms for the ${\sim}72$\,KiB prefill input (under $1\%$ of the ${\sim}0.8$\,s prefill), and about $0.005\%$ of the $1.90$\,ms per decoded byte. Decoding time is instead dominated by the main network: a byte that closes a patch ($b_t = 1$) costs $5.9$\,ms, while other bytes, which run only the local models, cost $0.48$\,ms.}

\providecommand{\ci}[1]{\,{\scriptsize$\pm$#1}}
\begin{table}[t]
\centering
\caption{\textbf{Decoding latency at batch size $1$ with FlashAttention.} Milliseconds per generated byte on one RTX A5000 (Appendix~\ref{app:efficiency}). \textbf{Global} and \textbf{Local} are the times of a step that runs the global network (a byte that closes a patch or chunk) and of a step that runs only the local modules; \textbf{Rate} is the share of global steps. AUNet (released) re-applies its rule to the whole sequence at every step.}
\label{tab:decode_flash}
\small
\setlength{\tabcolsep}{4pt}
\fitcolumn{%
\begin{tabular}{lcccc}
\toprule
\textbf{Model} & \textbf{Decode} $\downarrow$ & \textbf{Global} & \textbf{Local} & \textbf{Rate} \\
\midrule
Transformer & \textbf{1.71}\ci{0.01} & -- & -- & -- \\
AUNet (incremental) & 1.84\ci{0.02} & 5.89 & 0.51 & 0.25 \\
AUNet (released) & 3.72\ci{0.20} & 7.74 & 2.40 & 0.25 \\
BPEByte & 1.90\ci{0.02} & 5.87 & 0.48 & 0.26 \\
\midrule
\extgroup{5}
\ext{H-Net} & \ext{1.98\ci{0.03}} & \ext{5.51} & \ext{0.44} & \ext{0.30} \\
\ext{BLT ($\theta{=}1.34$)} & \ext{3.72\ci{0.01}} & \ext{7.74} & \ext{2.11} & \ext{0.29} \\
\ext{BLT ($\theta{=}1.61$)} & \ext{3.35\ci{0.04}} & \ext{7.55} & \ext{2.06} & \ext{0.24} \\
\bottomrule
\end{tabular}
}
\end{table}

\subsection{Batched Decoding Throughput}
\label{app:batched}
We extend the batch-1 decoders of Table~\ref{tab:decode_flash} to batches of $B$ sequences with the same kernels and caches (Table~\ref{tab:batched}). The Transformer's throughput grows $15\times$ from $B{=}1$ to $B{=}32$, against about $4\times$ for the hierarchical models, because the global network runs whenever any sequence in the batch closes a patch (in $98\%$ of the steps for BPEByte at $B{=}16$). This holds regardless of the parser: BPEByte, AUNet with the incremental rule, and H-Net stay within $8\%$ of one another at every batch size, and BPEByte is $1.5$--$2.0\times$ faster than BLT. Our latency claims therefore concern interactive decoding, not batched serving.

\providecommand{\ci}[1]{\,{\scriptsize$\pm$#1}}
\begin{table}[t]
\centering
\caption{\textbf{Batched decoding throughput.} Generated bytes per second summed over $B$ sequences (higher is better), with FlashAttention in every model's main or global network (Appendix~\ref{app:batched}). Parentheses give the share of steps that run the global network. OOM: does not fit in $24$\,GB.}
\label{tab:batched}
\small
\setlength{\tabcolsep}{3pt}
\fitcolumn{%
\begin{tabular}{lcccc}
\toprule
\textbf{Model} & $B{=}1$ & $B{=}4$ & $B{=}16$ & $B{=}32$ \\
\midrule
Transformer & \textbf{594}\ci{5} & \textbf{2,361}\ci{30} & \textbf{6,555}\ci{174} & \textbf{9,155}\ci{291} \\
AUNet (incremental) & 544\ci{5} (25\%) & 840\ci{10} (63\%) & 1,565\ci{21} (97\%) & 2,158\ci{25} \\
AUNet (released) & 269\ci{14} (25\%) & 335\ci{9} (63\%) & 412\ci{6} (97\%) & 448\ci{4} \\
BPEByte & 527\ci{6} (26\%) & 823\ci{9} (65\%) & 1,545\ci{27} (98\%) & 2,131\ci{32} \\
\midrule
\extgroup{5}
\ext{H-Net} & \ext{505\ci{9} (30\%)} & \ext{823\ci{7} (69\%)} & \ext{1,504\ci{17} (99\%)} & \ext{2,021\ci{41}} \\
\ext{BLT ($\theta{=}1.34$)} & \ext{269\ci{1} (29\%)} & \ext{554\ci{3} (69\%)} & \ext{974\ci{9} (99\%)} & \ext{OOM} \\
\bottomrule
\end{tabular}
}
\end{table}

\section{Detailed Downstream Results}
\label{app:detailed_results}
Tables~\ref{tab:downstream_0shot}--\ref{tab:downstream_5shot} report per-task accuracy at zero, three, and five shots with $95\%$ confidence intervals (Appendix~\ref{app:ci}); their five-task averages are the downstream columns of Table~\ref{tab:main_robust}, which omits three shots. Bold marks the best of the three matched models; $^{\dagger}$BLT and $^{\ddagger}$H-Net are external references. Metrics follow Appendix~\ref{app:protocol}. BoolQ is not part of the averages; BLT's $4{,}096$-byte context left-truncates $82$ of its $3{,}270$ prompts at three shots and $1{,}240$ at five shots.

\providecommand{\ci}[1]{\,{\scriptsize$\pm$#1}}
\begin{table*}[t]
\centering
\small
\setlength{\tabcolsep}{3pt}
\caption{\textbf{Zero-shot per-task downstream accuracy at 1B.} With $95\%$ confidence intervals.}
\label{tab:downstream_0shot}
\fitcolumn[\textwidth]{%
\begin{tabular}{lcccccc}
\toprule
\textbf{Task (0-shot)} & \textbf{Transformer} & \textbf{AUNet} & \textbf{BPEByte} & \textbf{BLT}$^{\dagger}$ & \textbf{BLT}$^{\dagger}$ ($\theta{=}1.61$) & \textbf{H-Net}$^{\ddagger}$ \\
\midrule
HellaSwag      & 62.13\ci{0.9} & \textbf{62.65}\ci{1.0} & 62.52\ci{0.9} & 70.30\ci{0.9} & 68.74\ci{0.9} & 59.42\ci{1.0} \\
ARC-Easy       & 65.74\ci{1.9} & 65.82\ci{1.9} & \textbf{66.67}\ci{1.9} & 64.39\ci{1.9} & 64.23\ci{1.9} & 65.45\ci{1.9} \\
ARC-Challenge  & 35.15\ci{2.8} & 36.01\ci{2.9} & \textbf{37.03}\ci{2.8} & 38.99\ci{2.9} & 38.23\ci{3.0} & 38.57\ci{2.8} \\
PIQA           & \textbf{74.92}\ci{2.0} & 74.27\ci{2.0} & 74.27\ci{2.0} & 77.97\ci{1.9} & 76.99\ci{2.0} & 72.96\ci{2.0} \\
WinoGrande     & 61.48\ci{2.6} & \textbf{61.80}\ci{2.7} & 60.77\ci{2.6} & 65.04\ci{2.7} & 65.59\ci{2.6} & 59.27\ci{2.6} \\
BoolQ          & \textbf{63.46}\ci{1.6} & 61.13\ci{1.6} & 62.05\ci{1.6} & 70.43\ci{1.6} & 69.48\ci{1.6} & 58.29\ci{1.7} \\
\midrule
Avg (5-task)   & 59.88\ci{1.0} & 60.11\ci{1.0} & \textbf{60.25}\ci{1.0} & 63.34\ci{1.0} & 62.75\ci{1.0} & 59.13\ci{1.0} \\
\bottomrule
\end{tabular}
}
\vspace{4pt}
\caption{\textbf{Three-shot per-task downstream accuracy at 1B.} With $95\%$ confidence intervals.}
\label{tab:downstream_3shot}
\fitcolumn[\textwidth]{%
\begin{tabular}{lcccccc}
\toprule
\textbf{Task (3-shot)} & \textbf{Transformer} & \textbf{AUNet} & \textbf{BPEByte} & \textbf{BLT}$^{\dagger}$ & \textbf{BLT}$^{\dagger}$ ($\theta{=}1.61$) & \textbf{H-Net}$^{\ddagger}$ \\
\midrule
HellaSwag      & 62.85\ci{0.9} & 63.06\ci{1.0} & \textbf{63.55}\ci{1.0} & 70.16\ci{0.9} & 68.74\ci{0.9} & 59.62\ci{1.0} \\
ARC-Easy       & 69.99\ci{1.8} & \textbf{72.56}\ci{1.8} & 71.46\ci{1.8} & 73.65\ci{1.7} & 72.77\ci{1.7} & 75.34\ci{1.7} \\
ARC-Challenge  & 39.33\ci{2.9} & 40.87\ci{3.0} & \textbf{41.47}\ci{2.8} & 42.92\ci{2.8} & 41.47\ci{2.8} & 43.17\ci{2.9} \\
PIQA           & \textbf{75.14}\ci{2.0} & 74.43\ci{2.0} & 74.21\ci{2.0} & 77.53\ci{1.9} & 76.71\ci{2.0} & 73.12\ci{2.0} \\
WinoGrande     & \textbf{62.35}\ci{2.7} & 60.93\ci{2.7} & 61.96\ci{2.7} & 66.77\ci{2.6} & 66.85\ci{2.6} & 59.12\ci{2.7} \\
BoolQ          & \textbf{63.46}\ci{1.6} & 59.36\ci{1.6} & 62.72\ci{1.6} & 71.28\ci{1.5} & 69.66\ci{1.6} & 63.73\ci{1.6} \\
\midrule
Avg (5-task)   & 61.93\ci{0.9} & 62.37\ci{1.0} & \textbf{62.53}\ci{1.0} & 66.21\ci{0.9} & 65.31\ci{0.9} & 62.07\ci{1.0} \\
\bottomrule
\end{tabular}
}
\vspace{4pt}
\caption{\textbf{Five-shot per-task downstream accuracy at 1B.} With $95\%$ confidence intervals.}
\label{tab:downstream_5shot}
\fitcolumn[\textwidth]{%
\begin{tabular}{lcccccc}
\toprule
\textbf{Task (5-shot)} & \textbf{Transformer} & \textbf{AUNet} & \textbf{BPEByte} & \textbf{BLT}$^{\dagger}$ & \textbf{BLT}$^{\dagger}$ ($\theta{=}1.61$) & \textbf{H-Net}$^{\ddagger}$ \\
\midrule
HellaSwag      & 62.90\ci{0.9} & \textbf{63.72}\ci{0.9} & 63.71\ci{1.0} & 70.47\ci{0.9} & 68.88\ci{0.9} & 59.84\ci{1.0} \\
ARC-Easy       & 70.33\ci{1.8} & \textbf{72.52}\ci{1.9} & 71.59\ci{1.8} & 73.78\ci{1.7} & 73.06\ci{1.8} & 75.72\ci{1.7} \\
ARC-Challenge  & 38.57\ci{3.0} & 40.53\ci{2.9} & \textbf{41.89}\ci{2.9} & 43.86\ci{2.8} & 44.37\ci{2.9} & 44.11\ci{2.9} \\
PIQA           & \textbf{75.52}\ci{1.9} & 74.16\ci{2.0} & 74.27\ci{2.0} & 77.48\ci{1.9} & 76.88\ci{1.9} & 73.56\ci{2.0} \\
WinoGrande     & 61.88\ci{2.6} & \textbf{64.09}\ci{2.7} & 62.27\ci{2.7} & 67.32\ci{2.6} & 66.77\ci{2.5} & 59.27\ci{2.8} \\
BoolQ          & \textbf{65.11}\ci{1.6} & 58.90\ci{1.7} & 62.87\ci{1.6} & 71.62\ci{1.5} & 70.95\ci{1.5} & 63.18\ci{1.6} \\
\midrule
Avg (5-task)   & 61.84\ci{1.0} & \textbf{63.00}\ci{0.9} & 62.75\ci{0.9} & 66.58\ci{1.0} & 65.99\ci{0.9} & 62.50\ci{0.9} \\
\bottomrule
\end{tabular}
}
\end{table*}

\section[Full Results of the Parser Ablation]{Full Results of the Parser Ablation}
\label{app:parser_full}\label{app:stride_int}
\providecommand{\ci}[1]{\,{\scriptsize$\pm$#1}}
\begin{table*}[t]
\centering
\caption{\textbf{Full results of the $100$M parser ablation with $95\%$ confidence intervals.} Values are followed by the half-width of the $95\%$ bootstrap interval; $\Delta$ is the paired difference to OnlineBPE (Llama~3, 128K) with its interval, in bold when the interval excludes zero. BPB is resampled over held-out batches and accuracy over items. Vocabulary sizes of the corpus-built dictionaries are given in parentheses. Training setup in Appendix~\ref{app:setup_100m}. $^\dagger$Trained with an earlier version of the training code under the same configuration. $^\ast$Integer-stride controls (Appendix~\ref{app:parser_full}), reported without intervals.}
\label{tab:parser_ablation_full}\label{tab:parser_stride_int}
\small
\setlength{\tabcolsep}{3pt}
\fitcolumn[\textwidth]{%
\begin{tabular}{lcccccccc}
\toprule
& & & \multicolumn{4}{c}{\textbf{0-shot Acc} $\uparrow$} & & \\
\cmidrule(lr){4-7}
 & \textbf{B/patch} & \textbf{BPB} $\downarrow$ & \textbf{HS} & \textbf{ARC-E} & \textbf{PIQA} & \textbf{Avg} & $\Delta$\textbf{BPB} & $\Delta$\textbf{Avg} \\
\midrule
\multicolumn{9}{l}{\emph{Boundary rule}} \\
OnlineBPE (Llama~3, 128K) & $4.58$ & $1.107$\ci{0.019} & $30.9$\ci{0.9} & $34.2$\ci{2.0} & $60.8$\ci{2.2} & $42.0$\ci{1.1} & -- & -- \\
\quad boundary $+1$ & $4.58$ & $1.118$\ci{0.019} & $30.2$\ci{0.9} & $33.3$\ci{1.9} & $59.1$\ci{2.2} & $40.9$\ci{1.0} & $\mathbf{+0.012}$\,{\scriptsize[$+0.011$, $+0.013$]} & $\mathbf{-1.1}$\,{\scriptsize[$-2.1$, $-0.1$]} \\
\quad boundary $+2$ & $4.59$ & $1.128$\ci{0.018} & $30.3$\ci{0.9} & $32.2$\ci{1.9} & $59.0$\ci{2.2} & $40.5$\ci{1.0} & $\mathbf{+0.021}$\,{\scriptsize[$+0.019$, $+0.023$]} & $\mathbf{-1.5}$\,{\scriptsize[$-2.5$, $-0.5$]} \\
Fixed Pattern & $4.56$ & $1.156$\ci{0.019} & $30.0$\ci{0.9} & $34.6$\ci{2.0} & $58.4$\ci{2.2} & $41.0$\ci{1.0} & $\mathbf{+0.050}$\,{\scriptsize[$+0.047$, $+0.052$]} & $\mathbf{-1.0}$\,{\scriptsize[$-1.9$, $-0.0$]} \\
Stride $4$$^\ast$ & $4.00$ & $1.149$ & $30.4$ & $32.9$ & $58.7$ & $40.7$ & -- & -- \\
Stride $5$$^\ast$ & $5.00$ & $1.164$ & $30.0$ & $32.6$ & $56.7$ & $39.8$ & -- & -- \\
AUNet (whitespace)$^\dagger$ & $4.89$ & $1.111$\ci{0.019} & $31.8$\ci{0.9} & $36.0$\ci{2.0} & $59.1$\ci{2.2} & $42.3$\ci{1.1} & $\mathbf{+0.004}$\,{\scriptsize[$+0.003$, $+0.005$]} & $+0.4$\,{\scriptsize[$-0.5$, $+1.3$]} \\
\midrule
\multicolumn{9}{l}{\emph{OnlineBPE vocabulary}} \\
Llama~3 (32K) & $4.25$ & $1.107$\ci{0.019} & $31.0$\ci{0.9} & $33.7$\ci{1.9} & $60.1$\ci{2.2} & $41.6$\ci{1.0} & $+0.000$\,{\scriptsize[$-0.001$, $+0.001$]} & $-0.4$\,{\scriptsize[$-1.3$, $+0.5$]} \\
GPT-2 (50K) & $4.41$ & $1.106$\ci{0.019} & $30.9$\ci{0.9} & $32.3$\ci{1.9} & $58.4$\ci{2.2} & $40.5$\ci{1.0} & $-0.001$\,{\scriptsize[$-0.002$, $+0.000$]} & $\mathbf{-1.4}$\,{\scriptsize[$-2.3$, $-0.6$]} \\
Qwen3 (152K) & $4.50$ & $1.105$\ci{0.018} & $31.1$\ci{0.9} & $34.3$\ci{1.9} & $60.1$\ci{2.2} & $41.8$\ci{1.0} & $\mathbf{-0.002}$\,{\scriptsize[$-0.003$, $-0.001$]} & $-0.1$\,{\scriptsize[$-1.0$, $+0.7$]} \\
GPT-4o (200K) & $4.63$ & $1.107$\ci{0.019} & $30.6$\ci{0.9} & $34.6$\ci{2.0} & $59.7$\ci{2.2} & $41.6$\ci{1.0} & $+0.000$\,{\scriptsize[$-0.001$, $+0.001$]} & $-0.3$\,{\scriptsize[$-1.2$, $+0.5$]} \\
N-gram vocab (44.5K) & $4.64$ & $1.157$\ci{0.019} & $29.7$\ci{0.9} & $35.0$\ci{1.9} & $58.5$\ci{2.3} & $41.1$\ci{1.0} & $\mathbf{+0.051}$\,{\scriptsize[$+0.049$, $+0.053$]} & $-0.9$\,{\scriptsize[$-1.9$, $+0.1$]} \\
LZW vocab (74.6K) & $4.78$ & $1.161$\ci{0.019} & $29.4$\ci{0.9} & $33.8$\ci{1.9} & $57.5$\ci{2.3} & $40.2$\ci{1.0} & $\mathbf{+0.054}$\,{\scriptsize[$+0.052$, $+0.057$]} & $\mathbf{-1.7}$\,{\scriptsize[$-2.6$, $-0.8$]} \\
LZ78 vocab (90.6K) & $4.95$ & $1.164$\ci{0.019} & $29.6$\ci{0.9} & $33.5$\ci{1.9} & $57.9$\ci{2.3} & $40.3$\ci{1.1} & $\mathbf{+0.058}$\,{\scriptsize[$+0.055$, $+0.060$]} & $\mathbf{-1.6}$\,{\scriptsize[$-2.6$, $-0.6$]} \\
\bottomrule
\end{tabular}}
\end{table*}

Table~\ref{tab:parser_ablation_full} lists every $100$M model of the parser ablation with $95\%$ confidence intervals, including Qwen3, GPT-2, and the LZ78 dictionary, which Table~\ref{tab:parser_ablation_100m} omits. The intervals use the paired bootstrap of Appendix~\ref{app:ci}: accuracy is resampled over items, and BPB over the $75$ held-out batches of $2 \times 8{,}192$ bytes. Each model is trained with a single seed, so the intervals cover evaluation sampling only, not training variance.
The interval of a single BPB value ($\pm 0.019$) mostly reflects which held-out text is drawn. All models score the same bytes, so the paired differences are much tighter (about $\pm 0.002$).
Every alternative BPE vocabulary stays within $0.002$ BPB of OnlineBPE; only GPT-2 has a significantly lower average accuracy ($-1.4$, mostly from ARC-E and PIQA).
Delaying the boundary, \textit{Fixed Pattern}, and the three corpus-built dictionaries all raise BPB significantly, by $0.012$ to $0.058$. Their average accuracy is also significantly lower, except for \textit{N-gram vocab}, whose interval reaches $+0.1$.

\paragraph{Integer-stride controls.} \textit{Fixed Pattern} matches OnlineBPE's compression with a fixed 4/5-byte pattern: its $j$-th patch ends at byte $\lceil 4.57\,j \rceil$ regardless of content ($4.56$ bytes per patch as measured). To check that this mixture does not distort the comparison, we also train \emph{Stride $k$} models, which close a patch every $k$ bytes, for $k\in\{4,5\}$ (rows marked $^\ast$ in Table~\ref{tab:parser_stride_int}). BPB increases with patch length ($1.149$, $1.156$, and $1.164$ at $4.00$, $4.56$, and $5.00$ bytes per patch), and even stride $4$, which uses $14\%$ more patches than OnlineBPE, has $0.042$ higher BPB. Zero-shot accuracy follows the same ranking, but the differences are only one to two standard errors.

\paragraph{Robustness and retrieval across seeds.} We retrain every model of Table~\ref{tab:parser_ablation_100m} with two more seeds and evaluate robustness and retrieval with the protocol of the 1B models (Table~\ref{tab:parser_robust_seeds}). Robustness is close across parsers: \textit{Noise} and \textit{Typo} differ by at most $0.7$ points, about the seed-to-seed variation, and under \textit{Despace} the parsers without a BPE vocabulary drop no more than OnlineBPE ($4.2$--$4.9$ vs.\ $5.6$), so at $100$M we see no \textit{Despace} benefit from the BPE vocabulary. Retrieval separates the parsers clearly: every parser without a BPE vocabulary loses $45$--$56$ points of S-NIAH in all three seeds.

\providecommand{\ci}[1]{\,{\scriptsize$\pm$#1}}
\begin{table}[t]
\centering
\caption{\textbf{Robustness and retrieval of the $100$M parser ablation.} Mean $\pm$ standard deviation over three seeds. \textit{PBP}, \textit{Noise}, and \textit{Typo} are $|\Delta$Acc$|$ averaged over the four benchmarks of Table~\ref{tab:main_robust}; \textit{Despace} is the drop on the full HellaSwag, ARC-Easy, and PIQA sets of Table~\ref{tab:parser_ablation_100m}, as in Table~\ref{tab:aunet_capped}. S-NIAH is the mean of S-NIAH-1/2/3. AUNet is trained under the same setup for reference.}
\label{tab:parser_robust_seeds}
\small
\setlength{\tabcolsep}{2.5pt}
\fitcolumn{%
\begin{tabular}{lcccccc}
\toprule
& \multicolumn{4}{c}{\textbf{Robustness} $\downarrow$} & \multicolumn{2}{c}{\textbf{Retrieval} $\uparrow$} \\
\cmidrule(lr){2-5}\cmidrule(lr){6-7}
 & PBP & Noise & Typo & Despace & S-NIAH & S-NIAH-3 \\
\midrule
OnlineBPE & 0.21 & 4.8\ci{0.3} & 5.4\ci{0.2} & 5.6\ci{0.4} & 79.2\ci{2.5} & 57.8\ci{2.7} \\
\quad boundary $+1$ & 0.19 & 4.7\ci{0.1} & 5.3\ci{0.1} & 5.9\ci{0.6} & 84.0\ci{1.4} & 62.5\ci{2.7} \\
\quad boundary $+2$ & 0.14 & 4.3\ci{0.1} & 5.0\ci{0.1} & 4.7\ci{0.5} & 78.4\ci{3.3} & 46.0\ci{2.0} \\
Fixed Pattern & 0.18 & 5.0\ci{0.2} & 5.5\ci{0.2} & 4.9\ci{0.1} & 29.0\ci{0.3} & 20.7\ci{0.9} \\
Llama~3 (32K) & 0.13 & 4.4\ci{0.2} & 5.2\ci{0.1} & 5.8\ci{0.1} & 84.4\ci{1.3} & 62.2\ci{4.0} \\
GPT-4o (200K) & 0.15 & 4.4\ci{0.3} & 5.0\ci{0.1} & 6.3\ci{0.5} & 83.8\ci{1.6} & 60.3\ci{2.7} \\
N-gram vocab & 0.16 & 4.8\ci{0.3} & 5.2\ci{0.4} & 4.7\ci{0.4} & 23.7\ci{5.7} & 15.4\ci{2.0} \\
LZW vocab & 0.24 & 4.5\ci{0.2} & 5.2\ci{0.1} & 4.2\ci{0.6} & 33.9\ci{5.0} & 16.0\ci{4.6} \\
\midrule
AUNet & 0.22 & 6.2\ci{0.6} & 6.8\ci{0.4} & 6.5\ci{1.1} & 71.1\ci{2.9} & 28.3\ci{0.9} \\
\bottomrule
\end{tabular}
}
\end{table}

\paragraph{AUNet with a bounded patch length.}
\label{app:aunet_capped}
Removing spaces makes AUNet's patches long ($18.8$ bytes). To test whether bounding the patch length alone explains BPEByte's smaller Despace drop and its retrieval, we bound AUNet's patches at $k$ bytes in two ways. A \emph{fixed cap} keeps AUNet's boundaries and splits any longer patch every $k$ bytes; a \emph{regex cap} writes the bound into the word rule itself (\texttt{\textbackslash S+?\textbackslash s} becomes \texttt{\textbackslash S\{1,3\}\textbackslash s|\textbackslash S\{4\}} for $k{=}4$), as AUNet already does for digits and punctuation. We set $k{=}4$, which matches BPEByte's patch length on despaced text. Table~\ref{tab:aunet_capped} gives the results. At $100$M, with each rule used in training and inference, the caps leave the Despace drop unchanged ($6.4$ and $6.6$ vs.\ $6.5$), and all parsers reach nearly the same despaced accuracy ($36.1$--$36.5$), so there is no Despace gap to attribute at this scale. On the UUID needle, the caps raise AUNet from $28.3$ to $32.5$ and $34.3\%$, whereas OnlineBPE reaches $57.8\%$ and the short-patch parsers without a BPE vocabulary reach $15.4$--$20.7\%$; short patches alone therefore do not give OnlineBPE's retrieval. At 1B, the caps make AUNet's despaced patches as short as BPEByte's, but its despaced accuracy stays at $34.8\%$ against $42.1\%$ for BPEByte; the smaller drops come only from lower clean accuracy. Because these caps are applied only at inference, this test does not rule out bounded patch length as the source of BPEByte's Despace advantage.

\providecommand{\ci}[1]{\,{\scriptsize$\pm$#1}}
\begin{table}[t]
\centering
\caption{\textbf{AUNet with a bounded patch length.} B/patch is measured on the Despace inputs before / after removing spaces. Top: $100$M models trained with each rule (three seeds, $\pm$ standard deviation; accuracy over the benchmarks of Table~\ref{tab:parser_ablation_100m}). Bottom: the cap applied at inference to the 1B AUNet ($\pm$ $95\%$ confidence interval; protocol of Table~\ref{tab:main_robust}). $\Delta$ is the drop from clean to despaced accuracy.}
\label{tab:aunet_capped}
\small
\setlength{\tabcolsep}{2pt}
\fitcolumn{%
\begin{tabular}{lccccc}
\toprule
\textbf{Parser} & \textbf{B/patch} & \textbf{Clean} $\uparrow$ & \textbf{Despaced} $\uparrow$ & $\Delta$ $\downarrow$ & \textbf{UUID} $\uparrow$ \\
\midrule
\multicolumn{6}{l}{\emph{$100$M, trained with the rule}} \\
OnlineBPE & 4.57 / 3.68 & 41.8\ci{0.3} & 36.2\ci{0.2} & 5.6\ci{0.4} & \textbf{57.8}\ci{2.7} \\
Fixed Pattern & 4.42 / 4.39 & 41.1\ci{0.1} & 36.2\ci{0.1} & 4.9\ci{0.1} & 20.7\ci{0.9} \\
N-gram vocab & 4.45 / 3.34 & 40.9\ci{0.2} & 36.2\ci{0.6} & 4.7\ci{0.4} & 15.4\ci{2.0} \\
AUNet & 4.84 / 18.95 & 43.1\ci{0.1} & 36.5\ci{1.0} & 6.5\ci{1.1} & 28.3\ci{0.9} \\
\quad + fixed cap 4\,B & 2.99 / 3.60 & 42.7\ci{0.3} & 36.4\ci{0.8} & 6.4\ci{1.1} & 32.5\ci{2.4} \\
\quad + regex cap 4 chars & 3.32 / 3.53 & 42.7\ci{0.5} & 36.1\ci{0.2} & 6.6\ci{0.5} & 34.3\ci{1.8} \\
\midrule
\multicolumn{6}{l}{\emph{1B, cap applied at inference}} \\
BPEByte & 4.63 / 3.71 & 58.8\ci{1.1} & \textbf{42.1}\ci{1.1} & 16.7\ci{1.3} & \textbf{95.6}\ci{1.3} \\
AUNet & 4.89 / 18.83 & 58.3\ci{1.1} & 35.0\ci{1.1} & 23.3\ci{1.4} & 55.5\ci{3.1} \\
\quad + fixed cap 4\,B & 2.99 / 3.60 & 49.8\ci{1.1} & 34.8\ci{1.0} & 15.0\ci{1.3} & 27.8\ci{2.8} \\
\quad + regex cap 4 chars & 3.32 / 3.53 & 44.2\ci{1.1} & 34.8\ci{1.1} & 9.5\ci{1.3} & 0.2\ci{0.3} \\
\bottomrule
\end{tabular}
}
\end{table}

\paragraph{LZ78 and LZW dictionaries.}
\label{app:lz_dict}
\textit{LZW vocab} in Table~\ref{tab:parser_ablation_100m} replaces the BPE vocabulary with the dictionary of a classical compressor, built by compressing DCLM training documents in order and frozen at the size that matches OnlineBPE's compression ($74.6$K entries); we also train the LZ78~\citep{lz78} counterpart ($90.6$K entries), which differs only in skipping the byte that ends each match, and add the $256$ single bytes to it. Both dictionaries contain every prefix of every entry, so OnlineBPE's greedy parse on them is longest-match parsing. The two perform almost identically (training BPB $1.133$ for both; zero-shot accuracy within $0.1$ points) and are $0.054$--$0.058$ BPB behind OnlineBPE, on par with \textit{N-gram vocab} and \textit{Fixed Pattern}, so a dictionary optimized for compression does not reproduce the benefit of the BPE vocabulary.

\section{Comparison with MaxMatch Algorithm}
\label{app:maxmatch}

Section~\ref{sec:bpe_root_greedy} states that OnlineBPE, unlike MaxMatch~\citep{bert, maxmatch, maxmatchfast}, does not back off when a match ends. Here we write both parsers in the notation of Equation~\ref{eq:onlinebpe} and describe what this difference implies for causality.

Both parsers extend the current match $s_{t-1}$ one byte at a time, and both stop at the same byte: the first $x_t$ with $s_{t-1} \Vert (x_t) \notin \mathrm{Prefix}(\mathcal{R})$. They differ in what they emit there. MaxMatch emits the longest prefix of the match that is a complete vocabulary item,
\begin{equation}
u^{\star} = \operatorname*{arg\,max}_{u \,\preceq\, s_{t-1},\; u \,\in\, \mathcal{R}} |u|,
\end{equation}
where $|u|$ is the length of $u$ in bytes, and restarts at the byte that follows $u^{\star}$. Such a prefix always exists, since every single byte belongs to $\mathcal{R}$. The bytes of $s_{t-1}$ after $u^{\star}$ are then read again as part of the next match. OnlineBPE instead keeps the whole match $s_{t-1}$, closes the patch at $x_t$ ($b_t = 1$), and restarts at $x_t$, so only this one byte is read twice.
The key difference is that the back-off makes MaxMatch non-causal in the sense of Equation~\ref{eq:parse_func}. Its boundary lies at the end of $u^{\star}$, at a position $q < t$, but it is fixed only after $x_t$ has been read: whether a boundary follows $x_q$ depends on $x_{q+1}, \dots, x_t$ and cannot be written as a function of $x_{\le q}$. In OnlineBPE, $b_t$ depends only on $x_{\le t}$, so a boundary is never revised and is available as soon as its byte is generated.
For example, consider
\begin{equation}
\mathcal{R}=
\{\texttt{a}, \texttt{ab}, \texttt{abcd}\}
\end{equation}
and the input sequence \texttt{abcx}, where the remaining single-byte vocabulary items of $\mathcal{R}$ are omitted for brevity.
Both parsers match \texttt{abc} and stop at \texttt{x}, because \texttt{abcx} $\notin \mathrm{Prefix}(\mathcal{R})$.
MaxMatch backs off to $u^{\star} = \texttt{ab}$, emits it, and restarts at \texttt{c}.
OnlineBPE keeps the match \texttt{abc}, which is not an element of $\mathcal{R}$ but is a prefix of \texttt{abcd}; \texttt{x} closes the patch \texttt{abcx} ($b_4 = 1$), and the next match restarts at \texttt{x}.
If the fourth byte were \texttt{d} instead, MaxMatch would emit \texttt{abcd} and place no boundary after \texttt{b}: its decision at the second byte depends on the fourth.

This distinction reflects the different roles assigned to the BPE vocabulary.
A subword tokenizer must emit complete vocabulary items, because they are the input and prediction units of the model.
BPEByte predicts bytes, so a patch need not be a vocabulary item, and the vocabulary serves only as a corpus-derived dictionary for placing boundaries (Section~\ref{sec:method_motivation}).
In practice, most matches are complete vocabulary items nonetheless ($97.7$--$99.7\%$ on clean inputs; Appendix~\ref{app:invocab}).

\section{External Byte-Level Baselines: BLT and H-Net}
\label{app:external}
We evaluate the released \texttt{facebook/blt-1b}~\cite{BLT} and \texttt{cartesia-ai/hnet\_1stage\_XL}~\cite{HNet} as external references. Neither is trained under our matched setting (data, context, and recipe differ), so their results are not directly comparable.

\subsection{Byte Latent Transformer}
\label{app:blt}\label{app:calibrated_BLT_threshold}\label{app:blt_threshold}
BLT places patch boundaries where the next-byte entropy of an auxiliary byte LM exceeds a threshold. It is trained on about $1$T bytes with a $4{,}096$-byte context. At its released threshold ($\theta{=}1.335$), its patches on our clean downstream prompts are shorter than those of the matched models ($3.66$ vs.\ $4.64$--$4.90$ bytes), so we also report $\theta{=}1.61$, found by bisection to give $4.65$ bytes per patch on those prompts. A higher threshold only removes boundaries, and it costs little: no downstream task changes by more than $1.6$ points, held-out BPB rises from $0.840$ to $0.849$, and S-NIAH recall drops from $97.7\%$ to $96.8\%$.

\subsection{H-Net}
\label{app:hnet}
H-Net learns its chunk boundaries end to end with a dynamic-chunking router and Mamba-2 encoder/decoder blocks; the released model is trained on FineWeb-Edu (${\approx}460$B bytes).

\subsection{Parameter Comparison}
\label{app:param_accounting}
\begin{table}
\centering
\caption{{\textbf{Parameter counts (in millions) of the matched subword baseline, BPEByte, and the external byte-level references.}}}
\label{tab:ext_params}
\small
\setlength{\tabcolsep}{3pt}
\fitcolumn{%
\begin{tabular}{lrrrr}
\toprule
\textbf{(M params)} & \textbf{Transformer} & \textbf{BPEByte} & \textbf{BLT} & \textbf{H-Net} \\
\midrule
Global model ($d{=}2048$) & $1{,}284.6$ & $1{,}284.6$ & $1{,}284.6$ & $1{,}214.4$ \\
\quad \# layers & $25$ & $25$ & $25$ & $24$ \\
Local encoder/decoder & $525.3$ & $39.6$ & $3{,}348.8$ & $56.4$ \\
\midrule
\textbf{Total} & $\mathbf{1{,}809.9}$ & $\mathbf{1{,}324.2}$ & $\mathbf{4{,}633.4}$ & $\mathbf{1{,}270.8}$ \\
\bottomrule
\end{tabular}
}
\end{table}

Table~\ref{tab:ext_params} compares the parameter counts of the global Transformer and of the local encoder/decoder for each model, measured from the released weights and our checkpoints. BLT's local row is dominated by its hash $n$-gram embedding table ($3{,}072.0$M).

\subsection[BLT on the S-NIAH-1]{BLT on the S-NIAH-1}
\label{app:blt_sniah}
The S-NIAH-1 haystack repeats one short passage, which BLT's entropy model soon predicts almost perfectly, and the released configuration sets no maximum patch length. On the 4k prompts, BLT forms $141$ patches per input (BPEByte: $1{,}075$), with a median longest patch of $2{,}698$ bytes. Recall falls with the distance between needle and question, and capping BLT's patches at $32$ bytes restores 4k recall from $87.6\%$ to $99.6\%$, so the deficit comes from the very long patches.

\section[Patch-Length Statistics]{Patch-Length Statistics}
\label{app:patch_stats}

\begin{table*}[t]
\centering
\caption{\textbf{Mean patch length in bytes of each model's parser.} Measured on the byte sequences that each evaluation scores; $\pm$ is the standard deviation over patches. \emph{In-voc.}: share (\%) of BPEByte patches whose closing match is an item of the Llama~3 vocabulary $\mathcal{R}$ (Appendix~\ref{app:invocab}).}
\label{tab:patch_stats}\label{tab:invocab}
\small
\setlength{\tabcolsep}{5pt}
\fitcolumn[\textwidth]{%
\begin{tabular}{lcccccc|c}
\toprule
\textbf{Benchmark} & \textbf{Transformer} & \textbf{AUNet} & \textbf{BPEByte} & \multicolumn{2}{c}{\textbf{BLT$^{\dagger}$}} & \textbf{H-Net$^{\ddagger}$} & \textbf{In-voc.} \\
\cmidrule(lr){5-6}
 &  &  &  & $\theta{=}1.34$ & $\theta{=}1.61$ &  & \\
\midrule
\multicolumn{8}{l}{\emph{Held-out pretraining text (BPB, latency)}} \\
\quad DCLM windows & 4.55 {\scriptsize$\pm$2.61} & 4.89 {\scriptsize$\pm$2.90} & 4.58 {\scriptsize$\pm$2.63} & 4.09 {\scriptsize$\pm$3.59} & 5.03 {\scriptsize$\pm$4.14} & 4.23 {\scriptsize$\pm$2.74} & 98.16 \\
\midrule
\multicolumn{8}{l}{\emph{Downstream (0-shot prompt + gold answer)}} \\
\quad HellaSwag & 4.50 {\scriptsize$\pm$2.23} & 4.73 {\scriptsize$\pm$2.37} & 4.52 {\scriptsize$\pm$2.25} & 3.34 {\scriptsize$\pm$2.67} & 4.19 {\scriptsize$\pm$3.20} & 4.33 {\scriptsize$\pm$2.25} & 98.70 \\
\quad ARC-Easy & 4.98 {\scriptsize$\pm$2.75} & 5.20 {\scriptsize$\pm$2.93} & 4.89 {\scriptsize$\pm$2.79} & 4.10 {\scriptsize$\pm$3.46} & 5.26 {\scriptsize$\pm$3.98} & 4.90 {\scriptsize$\pm$2.87} & 97.96 \\
\quad ARC-Challenge & 4.94 {\scriptsize$\pm$2.75} & 5.14 {\scriptsize$\pm$2.91} & 4.88 {\scriptsize$\pm$2.78} & 4.13 {\scriptsize$\pm$3.46} & 5.26 {\scriptsize$\pm$3.98} & 4.87 {\scriptsize$\pm$2.84} & 98.44 \\
\quad PIQA & 4.35 {\scriptsize$\pm$2.31} & 4.62 {\scriptsize$\pm$2.51} & 4.33 {\scriptsize$\pm$2.34} & 3.55 {\scriptsize$\pm$2.93} & 4.64 {\scriptsize$\pm$3.51} & 3.97 {\scriptsize$\pm$2.29} & 98.65 \\
\quad WinoGrande & 4.81 {\scriptsize$\pm$2.32} & 5.01 {\scriptsize$\pm$2.39} & 4.81 {\scriptsize$\pm$2.33} & 3.35 {\scriptsize$\pm$2.59} & 4.11 {\scriptsize$\pm$2.94} & 4.06 {\scriptsize$\pm$2.39} & 98.98 \\
\quad BoolQ & 4.57 {\scriptsize$\pm$2.70} & 4.88 {\scriptsize$\pm$2.98} & 4.56 {\scriptsize$\pm$2.73} & 4.67 {\scriptsize$\pm$4.14} & 5.67 {\scriptsize$\pm$4.87} & 4.14 {\scriptsize$\pm$2.74} & 98.21 \\
\midrule
\multicolumn{8}{l}{\emph{Retrieval (S-NIAH, 0.5k--4k bytes)}} \\
\quad S-NIAH-1 & 3.86 {\scriptsize$\pm$1.90} & 3.89 {\scriptsize$\pm$1.93} & 3.86 {\scriptsize$\pm$1.91} & 16.31 {\scriptsize$\pm$145.83} & 20.83 {\scriptsize$\pm$169.76} & 3.90 {\scriptsize$\pm$1.84} & 99.67 \\
\quad S-NIAH-2 & 4.59 {\scriptsize$\pm$2.62} & 4.97 {\scriptsize$\pm$2.88} & 4.61 {\scriptsize$\pm$2.64} & 3.82 {\scriptsize$\pm$3.40} & 4.70 {\scriptsize$\pm$3.95} & 4.29 {\scriptsize$\pm$2.79} & 97.72 \\
\quad S-NIAH-3 & 4.30 {\scriptsize$\pm$2.61} & 4.79 {\scriptsize$\pm$2.85} & 4.32 {\scriptsize$\pm$2.63} & 3.59 {\scriptsize$\pm$3.29} & 4.35 {\scriptsize$\pm$3.84} & 3.94 {\scriptsize$\pm$2.76} & 97.91 \\
\midrule
\multicolumn{8}{l}{\emph{Robustness suite (HellaSwag, ARC-E, ARC-C, PIQA)}} \\
\quad \textit{Clean} / \textit{PBP} & 4.65 {\scriptsize$\pm$2.49} & 4.89 {\scriptsize$\pm$2.66} & 4.63 {\scriptsize$\pm$2.52} & 3.70 {\scriptsize$\pm$3.09} & 4.72 {\scriptsize$\pm$3.63} & 4.46 {\scriptsize$\pm$2.55} & 98.46 \\
\quad \textit{Noise} & 2.57 {\scriptsize$\pm$1.40} & 3.86 {\scriptsize$\pm$2.82} & 2.64 {\scriptsize$\pm$1.51} & 1.76 {\scriptsize$\pm$1.52} & 1.97 {\scriptsize$\pm$1.83} & 2.11 {\scriptsize$\pm$1.58} & 96.17 \\
\quad \textit{Typo} & 3.57 {\scriptsize$\pm$2.09} & 4.89 {\scriptsize$\pm$2.71} & 3.69 {\scriptsize$\pm$2.15} & 2.03 {\scriptsize$\pm$1.91} & 2.39 {\scriptsize$\pm$2.29} & 3.11 {\scriptsize$\pm$2.23} & 94.40 \\
\quad \textit{Despace} & 3.45 {\scriptsize$\pm$1.84} & 18.83 {\scriptsize$\pm$22.27} & 3.71 {\scriptsize$\pm$1.75} & 1.70 {\scriptsize$\pm$1.58} & 1.97 {\scriptsize$\pm$1.96} & 2.72 {\scriptsize$\pm$2.05} & 89.47 \\
\bottomrule
\end{tabular}
}
\end{table*}

\begin{table*}[t]
\centering
\caption{\textbf{Patch-length distribution (bytes) per evaluation benchmarks and 1B models.}}
\label{tab:patch_dist}
\small
\setlength{\tabcolsep}{5pt}
\fitcolumn[\textwidth]{%
\begin{tabular}{lrrrrrrr}
\toprule
\textbf{Model} & \textbf{DCLM} & \textbf{Downstream} & \textbf{S-NIAH} & \textbf{\textit{Clean}} & \textbf{\textit{Noise}} & \textbf{\textit{Typo}} & \textbf{\textit{Despace}} \\
\midrule
\multicolumn{8}{l}{\emph{P95 / P99 (bytes)}} \\
\quad Transformer & 10 / 12 & 10 / 12 & 9 / 11 & 9 / 11 & 6 / 8 & 8 / 10 & 7 / 9 \\
\quad AUNet & 10 / 13 & 10 / 13 & 9 / 12 & 10 / 12 & 9 / 14 & 10 / 12 & 66 / 92 \\
\quad BPEByte (ours) & 10 / 12 & 10 / 12 & 9 / 11 & 9 / 11 & 6 / 8 & 8 / 10 & 7 / 9 \\
\quad \ext{BLT$^{\dagger}$ ($\theta{=}1.34$)} & \ext{11 / 15} & \ext{11 / 17} & \ext{10 / 17} & \ext{9 / 14} & \ext{5 / 8} & \ext{6 / 9} & \ext{5 / 8} \\
\quad \ext{BLT$^{\dagger}$ ($\theta{=}1.61$)} & \ext{12 / 18} & \ext{13 / 20} & \ext{12 / 19} & \ext{11 / 17} & \ext{6 / 10} & \ext{8 / 10} & \ext{6 / 10} \\
\quad \ext{H-Net$^{\ddagger}$} & \ext{10 / 12} & \ext{10 / 13} & \ext{9 / 12} & \ext{9 / 12} & \ext{6 / 8} & \ext{8 / 10} & \ext{7 / 9} \\
\midrule
\multicolumn{8}{l}{\emph{Max (bytes)}} \\
\quad Transformer & 64 & 49 & 77 & 17 & 18 & 17 & 16 \\
\quad AUNet & 107 & 38 & 104 & 21 & 34 & 24 & 187 \\
\quad BPEByte (ours) & 64 & 64 & 77 & 17 & 19 & 17 & 16 \\
\quad \ext{BLT$^{\dagger}$ ($\theta{=}1.34$)} & \ext{363} & \ext{196} & \ext{3{,}583} & \ext{50} & \ext{98} & \ext{46} & \ext{38} \\
\quad \ext{BLT$^{\dagger}$ ($\theta{=}1.61$)} & \ext{368} & \ext{291} & \ext{3{,}658} & \ext{59} & \ext{110} & \ext{49} & \ext{58} \\
\quad \ext{H-Net$^{\ddagger}$} & \ext{19} & \ext{60} & \ext{74} & \ext{21} & \ext{18} & \ext{22} & \ext{16} \\
\midrule
\multicolumn{8}{l}{\emph{Bytes in patches $>$16\,B (\%)}} \\
\quad Transformer & 0.06 & 0.04 & 0.04 & 0.01 & 0.00 & 0.00 & 0.00 \\
\quad AUNet & 0.26 & 0.17 & 0.16 & 0.03 & 1.60 & 0.11 & 82.26 \\
\quad BPEByte (ours) & 0.06 & 0.04 & 0.04 & 0.01 & 0.02 & 0.00 & 0.00 \\
\quad \ext{BLT$^{\dagger}$ ($\theta{=}1.34$)} & \ext{3.67} & \ext{5.05} & \ext{28.76} & \ext{2.17} & \ext{0.41} & \ext{0.31} & \ext{0.18} \\
\quad \ext{BLT$^{\dagger}$ ($\theta{=}1.61$)} & \ext{6.48} & \ext{8.70} & \ext{30.86} & \ext{4.42} & \ext{0.84} & \ext{0.65} & \ext{0.61} \\
\quad \ext{H-Net$^{\ddagger}$} & \ext{0.10} & \ext{0.15} & \ext{0.06} & \ext{0.04} & \ext{0.00} & \ext{0.01} & \ext{0.00} \\
\bottomrule
\end{tabular}
}
\end{table*}

Table~\ref{tab:patch_stats} reports each parser's mean patch length on the exact byte sequences evaluated in Tables~\ref{tab:main_robust} and~\ref{tab:downstream_0shot}: the context followed by the gold answer, excluding BOS. Patch length is the number of bytes between consecutive boundaries, so the mean patch length is the number of input bytes per global-Transformer position (or, for the Transformer, per Llama~3 token).
The robustness rows cover all conditions in Table~\ref{tab:main_robust} and pool its {four benchmarks}. \textit{Noise}, \textit{Typo}, and \textit{Despace} perturb both context and answer options; \textit{PBP} leaves the input bytes unchanged and thus produces the same patches as \textit{Clean}.

Table~\ref{tab:patch_dist} summarizes the patch-length distributions, pooling benchmarks by evaluation family: P95/P99 are percentiles over patches, and \emph{Bytes in patches $>$16\,B} is the fraction of input bytes pooled into patches longer than $16$ bytes.

On clean inputs, the matched models have similar patch lengths ($4.3$--$5.2$ bytes). Under \textit{Despace}, AUNet's mean patch length rises to $18.8$ bytes, with $82\%$ of input bytes in patches longer than $16$ bytes, whereas BPEByte stays at $3.71$ bytes (maximum $16$). On the repetitive S-NIAH-1 haystack, a single BLT patch can cover nearly the entire input ($3{,}583$ bytes).

\begin{figure*}[t]
\begin{quote}\footnotesize\ttfamily\raggedright\setlength{\emergencystretch}{3em}

\textbf{Transformer} (17 patches, 3.9~B/patch):\\[1pt]
A\allowbreak{}\bb{\textvisiblespace{}}\allowbreak{}m\allowbreak{}a\allowbreak{}n\allowbreak{}\bb{\textvisiblespace{}}\allowbreak{}i\allowbreak{}s\allowbreak{}\bb{\textvisiblespace{}}\allowbreak{}s\allowbreak{}i\allowbreak{}t\allowbreak{}t\allowbreak{}i\allowbreak{}n\allowbreak{}g\allowbreak{}\bb{\textvisiblespace{}}\allowbreak{}o\allowbreak{}n\allowbreak{}\bb{\textvisiblespace{}}\allowbreak{}a\allowbreak{}\bb{\textvisiblespace{}}\allowbreak{}r\allowbreak{}o\allowbreak{}o\allowbreak{}f\allowbreak{}\bb{.}\allowbreak{}\bb{\textvisiblespace{}}\allowbreak{}h\allowbreak{}e\allowbreak{}\bb{\textvisiblespace{}}\allowbreak{}s\allowbreak{}t\allowbreak{}a\allowbreak{}r\allowbreak{}t\allowbreak{}s\allowbreak{}\bb{\textvisiblespace{}}\allowbreak{}p\allowbreak{}u\allowbreak{}l\allowbreak{}l\allowbreak{}i\allowbreak{}n\allowbreak{}g\allowbreak{}\bb{\textvisiblespace{}}\allowbreak{}u\allowbreak{}p\allowbreak{}\bb{\textvisiblespace{}}\allowbreak{}r\allowbreak{}o\allowbreak{}o\allowbreak{}f\allowbreak{}i\allowbreak{}n\allowbreak{}g\allowbreak{}\bb{\textvisiblespace{}}\allowbreak{}o\allowbreak{}n\allowbreak{}\bb{\textvisiblespace{}}\allowbreak{}a\allowbreak{}\bb{\textvisiblespace{}}\allowbreak{}r\allowbreak{}o\allowbreak{}o\allowbreak{}f\allowbreak{}\bb{.}\allowbreak{}\\[6pt]
\textbf{AUNet} (17 patches, 3.9~B/patch):\\[1pt]
A\allowbreak{}\bb{\textvisiblespace{}}\allowbreak{}m\allowbreak{}a\allowbreak{}n\allowbreak{}\bb{\textvisiblespace{}}\allowbreak{}i\allowbreak{}s\allowbreak{}\bb{\textvisiblespace{}}\allowbreak{}s\allowbreak{}i\allowbreak{}t\allowbreak{}t\allowbreak{}i\allowbreak{}n\allowbreak{}g\allowbreak{}\bb{\textvisiblespace{}}\allowbreak{}o\allowbreak{}n\allowbreak{}\bb{\textvisiblespace{}}\allowbreak{}a\allowbreak{}\bb{\textvisiblespace{}}\allowbreak{}r\allowbreak{}o\allowbreak{}o\allowbreak{}f\allowbreak{}\bb{.}\allowbreak{}\bb{\textvisiblespace{}}\allowbreak{}h\allowbreak{}e\allowbreak{}\bb{\textvisiblespace{}}\allowbreak{}s\allowbreak{}t\allowbreak{}a\allowbreak{}r\allowbreak{}t\allowbreak{}s\allowbreak{}\bb{\textvisiblespace{}}\allowbreak{}p\allowbreak{}u\allowbreak{}l\allowbreak{}l\allowbreak{}i\allowbreak{}n\allowbreak{}g\allowbreak{}\bb{\textvisiblespace{}}\allowbreak{}u\allowbreak{}p\allowbreak{}\bb{\textvisiblespace{}}\allowbreak{}r\allowbreak{}o\allowbreak{}o\allowbreak{}f\allowbreak{}i\allowbreak{}n\allowbreak{}g\allowbreak{}\bb{\textvisiblespace{}}\allowbreak{}o\allowbreak{}n\allowbreak{}\bb{\textvisiblespace{}}\allowbreak{}a\allowbreak{}\bb{\textvisiblespace{}}\allowbreak{}r\allowbreak{}o\allowbreak{}o\allowbreak{}f\allowbreak{}\bb{.}\allowbreak{}\\[6pt]
\textbf{BPEByte} (17 patches, 3.9~B/patch):\\[1pt]
A\allowbreak{}\bb{\textvisiblespace{}}\allowbreak{}m\allowbreak{}a\allowbreak{}n\allowbreak{}\bb{\textvisiblespace{}}\allowbreak{}i\allowbreak{}s\allowbreak{}\bb{\textvisiblespace{}}\allowbreak{}s\allowbreak{}i\allowbreak{}t\allowbreak{}t\allowbreak{}i\allowbreak{}n\allowbreak{}g\allowbreak{}\bb{\textvisiblespace{}}\allowbreak{}o\allowbreak{}n\allowbreak{}\bb{\textvisiblespace{}}\allowbreak{}a\allowbreak{}\bb{\textvisiblespace{}}\allowbreak{}r\allowbreak{}o\allowbreak{}o\allowbreak{}f\allowbreak{}\bb{.}\allowbreak{}\bb{\textvisiblespace{}}\allowbreak{}h\allowbreak{}e\allowbreak{}\bb{\textvisiblespace{}}\allowbreak{}s\allowbreak{}t\allowbreak{}a\allowbreak{}r\allowbreak{}t\allowbreak{}s\allowbreak{}\bb{\textvisiblespace{}}\allowbreak{}p\allowbreak{}u\allowbreak{}l\allowbreak{}l\allowbreak{}i\allowbreak{}n\allowbreak{}g\allowbreak{}\bb{\textvisiblespace{}}\allowbreak{}u\allowbreak{}p\allowbreak{}\bb{\textvisiblespace{}}\allowbreak{}r\allowbreak{}o\allowbreak{}o\allowbreak{}f\allowbreak{}i\allowbreak{}n\allowbreak{}g\allowbreak{}\bb{\textvisiblespace{}}\allowbreak{}o\allowbreak{}n\allowbreak{}\bb{\textvisiblespace{}}\allowbreak{}a\allowbreak{}\bb{\textvisiblespace{}}\allowbreak{}r\allowbreak{}o\allowbreak{}o\allowbreak{}f\allowbreak{}\bb{.}\allowbreak{}\\[6pt]
\textbf{H-Net} (16 patches, 4.2~B/patch):\\[1pt]
A\allowbreak{}\bb{\textvisiblespace{}}\allowbreak{}m\allowbreak{}a\allowbreak{}n\allowbreak{}\bb{\textvisiblespace{}}\allowbreak{}i\allowbreak{}s\allowbreak{}\bb{\textvisiblespace{}}\allowbreak{}s\allowbreak{}i\allowbreak{}t\allowbreak{}t\allowbreak{}i\allowbreak{}n\allowbreak{}g\allowbreak{}\bb{\textvisiblespace{}}\allowbreak{}o\allowbreak{}n\allowbreak{}\bb{\textvisiblespace{}}\allowbreak{}a\allowbreak{}\bb{\textvisiblespace{}}\allowbreak{}r\allowbreak{}o\allowbreak{}o\allowbreak{}f\allowbreak{}.\allowbreak{}\bb{\textvisiblespace{}}\allowbreak{}h\allowbreak{}e\allowbreak{}\bb{\textvisiblespace{}}\allowbreak{}s\allowbreak{}t\allowbreak{}a\allowbreak{}r\allowbreak{}t\allowbreak{}s\allowbreak{}\bb{\textvisiblespace{}}\allowbreak{}p\allowbreak{}u\allowbreak{}\bb{l}\allowbreak{}l\allowbreak{}i\allowbreak{}n\allowbreak{}g\allowbreak{}\bb{\textvisiblespace{}}\allowbreak{}u\allowbreak{}p\allowbreak{}\bb{\textvisiblespace{}}\allowbreak{}r\allowbreak{}o\allowbreak{}o\allowbreak{}f\allowbreak{}i\allowbreak{}n\allowbreak{}g\allowbreak{}\bb{\textvisiblespace{}}\allowbreak{}o\allowbreak{}n\allowbreak{}\bb{\textvisiblespace{}}\allowbreak{}a\allowbreak{}\bb{\textvisiblespace{}}\allowbreak{}r\allowbreak{}o\allowbreak{}o\allowbreak{}f\allowbreak{}.\allowbreak{}\\[6pt]
\textbf{BLT} (24 patches, 2.8~B/patch):\\[1pt]
A\allowbreak{}\bb{\textvisiblespace{}}\allowbreak{}\bb{m}\allowbreak{}\bb{a}\allowbreak{}\bb{n}\allowbreak{}\textvisiblespace{}\allowbreak{}\bb{i}\allowbreak{}s\allowbreak{}\textvisiblespace{}\allowbreak{}\bb{s}\allowbreak{}\bb{i}\allowbreak{}t\allowbreak{}t\allowbreak{}i\allowbreak{}n\allowbreak{}g\allowbreak{}\textvisiblespace{}\allowbreak{}\bb{o}\allowbreak{}n\allowbreak{}\textvisiblespace{}\allowbreak{}a\allowbreak{}\textvisiblespace{}\allowbreak{}\bb{r}\allowbreak{}o\allowbreak{}\bb{o}\allowbreak{}f\allowbreak{}.\allowbreak{}\textvisiblespace{}\allowbreak{}\bb{h}\allowbreak{}e\allowbreak{}\textvisiblespace{}\allowbreak{}\bb{s}\allowbreak{}\bb{t}\allowbreak{}a\allowbreak{}r\allowbreak{}t\allowbreak{}s\allowbreak{}\textvisiblespace{}\allowbreak{}\bb{p}\allowbreak{}\bb{u}\allowbreak{}\bb{l}\allowbreak{}l\allowbreak{}i\allowbreak{}n\allowbreak{}g\allowbreak{}\textvisiblespace{}\allowbreak{}\bb{u}\allowbreak{}p\allowbreak{}\textvisiblespace{}\allowbreak{}\bb{r}\allowbreak{}o\allowbreak{}\bb{o}\allowbreak{}f\allowbreak{}i\allowbreak{}n\allowbreak{}g\allowbreak{}\textvisiblespace{}\allowbreak{}\bb{o}\allowbreak{}n\allowbreak{}\textvisiblespace{}\allowbreak{}\bb{a}\allowbreak{}\textvisiblespace{}\allowbreak{}\bb{r}\allowbreak{}o\allowbreak{}o\allowbreak{}f\allowbreak{}\bb{.}\allowbreak{}\\[6pt]
\end{quote}
\caption{\textbf{Parsing boundaries of each model on a HellaSwag example.} Highlighted bytes (\bb{pink}) follow the per-model convention of Appendix~\ref{app:boundary_examples}. The first byte is not highlighted: the boundary before it belongs to BOS ($b_0{=}1$; Appendix~\ref{app:architecture}), which is omitted here.}
\label{fig:boundary_examples_hs}
\end{figure*}

\subsection[Vocabulary Membership of OnlineBPE Patches]{Vocabulary Membership of OnlineBPE Patches}
\label{app:invocab}
OnlineBPE keeps the full trie path as its match rather than backing off to a complete vocabulary item, so a patch can close on a prefix of an element of $\mathcal{R}$ (Section~\ref{sec:method}). The \emph{In-voc.} column of Table~\ref{tab:patch_stats} gives the share of BPEByte patches whose closing match $s_{p_i-1}$ (Equation~\ref{eq:onlinebpe}) belongs to $\mathcal{R}$: $97.7$--$99.7\%$ on clean inputs, where the rest are mostly beginnings of longer items (e.g., \texttt{Washing}, \texttt{\textvisiblespace barbe}), falling to $96.2\%$ under \textit{Noise}, $94.4\%$ under \textit{Typo}, and $89.5\%$ under \textit{Despace}, where trie traversal can cross word boundaries (e.g., \texttt{.Them}, \texttt{ingto}).

\subsection[Boundary Preservation under Despace]{Boundary Preservation under Despace}
\label{app:despace_boundaries}

\begin{table*}[t]
\centering
\caption{\textbf{Patching on clean ($p{=}0\%$) and fully despaced ($p{=}100\%$) inputs.}}
\label{tab:despace_ladder}
\small
\setlength{\tabcolsep}{4.5pt}
\begin{tabular}{llrrrrrrrrrr}
\toprule
\textbf{Model} & \textbf{$p$} & \textbf{Patches} & \textbf{B/patch} & \textbf{Byte-wt.} & \textbf{P90} & \textbf{Max} & \textbf{$>$16\,B (\%)} & \textbf{Cut R} & \textbf{Cut P} & \textbf{Patch J} & \textbf{$\Delta$Acc} \\
\midrule
AUNet & 0\% & 34.38 & 5.01 & 6.43 & 9 & 21 & 0.10 & 1.000 & 1.000 & 1.000 & -- \\
 & 100\% & 6.79 & 21.29 & 46.39 & 56 & 197 & 84.21 & 0.169 & 1.000 & 0.073 & $-23.3$ \\
\midrule
BPEByte (ours) & 0\% & 36.94 & 4.66 & 6.04 & 8 & 17 & 0.07 & 1.000 & 1.000 & 1.000 & -- \\
 & 100\% & 38.66 & 3.74 & 4.56 & 6 & 16 & 0.00 & 0.644 & 0.611 & 0.248 & $-16.7$ \\
\bottomrule
\end{tabular}
\end{table*}

\begin{table}[t]
\centering
\caption{\textbf{Accuracy change ($\Delta$Acc, points) under \textit{Despace} by quartile of per-item cut recall.} Quartiles are formed within each benchmark and then pooled; Q1 retains the fewest clean boundaries, and the mean cut recall of each quartile is given in parentheses. $\rho$ is the Spearman correlation between an item's cut recall and its accuracy change, averaged over benchmarks.}
\label{tab:despace_recall_quartiles}
\small
\setlength{\tabcolsep}{6pt}
\begin{tabular}{lcc}
\toprule
\textbf{Recall quartile} & \textbf{AUNet} & \textbf{BPEByte (ours)} \\
\midrule
Q1 & $-24.28$ {\scriptsize(0.12)} & $-20.14$ {\scriptsize(0.55)} \\
Q2 & $-25.34$ {\scriptsize(0.16)} & $-17.09$ {\scriptsize(0.63)} \\
Q3 & $-26.05$ {\scriptsize(0.21)} & $-18.69$ {\scriptsize(0.69)} \\
Q4 & $-22.80$ {\scriptsize(0.30)} & $-13.81$ {\scriptsize(0.77)} \\
\midrule
$\rho$ & $+0.013$ & $+0.043$ \\
\bottomrule
\end{tabular}
\end{table}

To measure how despacing changes boundaries, we compare AUNet and BPEByte parses on clean and despaced inputs. We use the first $2{,}000$ items from each of the {four benchmarks} in Table~\ref{tab:main_robust}, including every answer option, and parse each context--option pair as presented to the model, excluding BOS. Because despacing preserves the order of non-space bytes, we project both parses onto the same space-free sequence and compare their boundaries directly.

Cut recall is the fraction of clean boundaries retained after despacing, cut precision the fraction of despaced boundaries that also occur in the clean parse, and patch Jaccard the overlap between their patch spans. AUNet only merges patches: it adds no boundaries (cut precision $1.00$) and keeps $0.17$ of its clean boundaries, and its mean patch length grows from $5.0$ to $21.3$ bytes, with $84\%$ of input bytes in patches longer than $16$ bytes. BPEByte both removes and adds boundaries (recall $0.64$, precision $0.61$), and its patches become shorter on average ($4.66$ to $3.74$ bytes). Only a quarter of its patches remain unchanged (Jaccard $0.25$), but the new parse retains a similar granularity.

Per-item boundary retention explains little of the accuracy drop (Table~\ref{tab:despace_recall_quartiles}): its Spearman correlation with accuracy change is $+0.01$ for AUNet and $+0.04$ for BPEByte. AUNet's accuracy loss is nearly flat across cut-recall quartiles; BPEByte loses less in the highest-recall quartile, but the middle quartiles are not ordered. The degradation therefore appears more consistent with a shift in the overall patch-length distribution than with the loss of particular boundaries.
Appendix~\ref{app:aunet_capped} tests whether bounding AUNet's patch length alone closes this gap.

\section{Parsing-Boundary Examples}
\label{app:boundary_examples}

To make the five boundary mechanisms directly comparable, we take one HellaSwag item and highlight every boundary byte in \bb{pink} (Figure~\ref{fig:boundary_examples_hs}). {For AUNet, BPEByte, and H-Net, this is the byte with $b_t = 1$, which closes a patch and whose representation is passed to the global Transformer (Section~\ref{sec:preliminary}):} AUNet uses the whitespace word rule, BPEByte the OnlineBPE parser, and H-Net the learned router of the released model. {BLT rows mark the first byte of each patch of} the released entropy patcher, i.e., the setting used in our accuracy evaluations{, and Transformer rows the first byte of each subword token (Llama~3 BPE).}

\section{Chinese Results}
\label{app:chinese_results}
\subsection{Results with AUNet and at larger scale}
\label{app:zh_aunet}

\begin{table*}[t]
    \centering
    \caption{\textbf{Chinese results including AUNet, at two scales.} fineweb2-zh, 50\,GB; the core is the Transformer body
    or the byte model's trunk (GPT-2 Medium: $1024{\times}24$, GPT-2 Large: $1280{\times}36$). HS = HellaSwag, XWino = XWinograd;
    $\pm$: 95\% CI. \textbf{Bold} compares the Transformer and BPEByte within each scale. AUNet (Fixed Pattern) closes patches every $3$ and $4$ bytes in turn ($3,4,3,4,3$, repeated), matching BPEByte's patch length; it is retrained with BPEByte's trunk, data, and seed.}
    \label{tab:zh_aunet}
    \small
    \setlength{\tabcolsep}{3pt}
    \fitcolumn[\textwidth]{\begin{tabular}{@{}lc|c|ccc|c|cc|cccc|c@{}}
        \toprule
        & & \textbf{LM} $\downarrow$ & \multicolumn{4}{c|}{\textbf{Downstream} $\uparrow$} & \multicolumn{7}{c}{\textbf{Robustness} $|\Delta$Acc$|$ $\downarrow$} \\
        & & & & & & & \multicolumn{2}{c|}{\textit{Common}} & \multicolumn{4}{c|}{\textit{Chinese}~\cite{su2022rocbert,zhou2026cssbench}} & \\
        \textbf{Model} & B/patch & BPB & C3 & HS & XWino & Avg & Noise & Typo & Homophone & Glyph & Script & Zero-width & Avg \\
        \midrule
        \multicolumn{14}{@{}l}{\textit{GPT-2 Medium (300M), 50\,GB}} \\
        Transf.\ (BPE) & 3.53 & \textbf{1.015} & \textbf{46.1} & \textbf{34.9} & \textbf{67.5} & \textbf{49.5}{\scriptsize$\pm$1.5} & 4.8{\scriptsize$\pm$0.7} & 7.5{\scriptsize$\pm$1.0} & \textbf{3.2}{\scriptsize$\pm$0.6} & 3.2{\scriptsize$\pm$0.8} & 4.2{\scriptsize$\pm$0.6} & 8.2{\scriptsize$\pm$1.0} & 5.2{\scriptsize$\pm$0.6} \\
        AUNet (space) & 21.25 & 1.490 & 37.2 & 29.1 & 53.8 & 40.0{\scriptsize$\pm$1.6} & 2.2{\scriptsize$\pm$0.5} & 3.7{\scriptsize$\pm$1.0} & 1.4{\scriptsize$\pm$0.5} & 1.4{\scriptsize$\pm$0.7} & 1.8{\scriptsize$\pm$0.5} & 2.4{\scriptsize$\pm$1.0} & 2.1{\scriptsize$\pm$0.5} \\
        AUNet (Fixed Pattern) & 3.40 & 1.125 & 46.6 & 34.1 & 64.1 & 48.3{\scriptsize$\pm$1.5} & 4.1{\scriptsize$\pm$0.6} & 6.8{\scriptsize$\pm$1.0} & 3.0{\scriptsize$\pm$0.6} & 3.1{\scriptsize$\pm$0.8} & 4.2{\scriptsize$\pm$0.5} & 3.8{\scriptsize$\pm$0.8} & 4.2{\scriptsize$\pm$0.5} \\
        BPEByte (ours) & 3.43 & 1.068 & 46.0 & 33.8 & \textbf{67.5} & 49.1{\scriptsize$\pm$1.5} & \textbf{4.0}{\scriptsize$\pm$0.7} & \textbf{6.8}{\scriptsize$\pm$1.0} & 3.3{\scriptsize$\pm$0.6} & \textbf{2.9}{\scriptsize$\pm$0.8} & \textbf{3.8}{\scriptsize$\pm$0.5} & \textbf{1.3}{\scriptsize$\pm$0.8} & \textbf{3.7}{\scriptsize$\pm$0.5} \\
        \midrule
        \multicolumn{14}{@{}l}{\textit{GPT-2 Large (700M), 50\,GB}} \\
        Transf.\ (BPE) & 3.53 & \textbf{0.957} & \textbf{48.0} & \textbf{36.3} & \textbf{71.0} & \textbf{51.8}{\scriptsize$\pm$1.5} & 5.3{\scriptsize$\pm$0.7} & 8.2{\scriptsize$\pm$1.1} & \textbf{3.5}{\scriptsize$\pm$0.6} & \textbf{3.4}{\scriptsize$\pm$0.8} & \textbf{4.3}{\scriptsize$\pm$0.5} & 9.7{\scriptsize$\pm$1.1} & 5.7{\scriptsize$\pm$0.6} \\
        BPEByte (ours) & 3.43 & 1.000 & \textbf{48.0} & 35.8 & 69.6 & 51.1{\scriptsize$\pm$1.5} & \textbf{5.0}{\scriptsize$\pm$0.7} & \textbf{7.8}{\scriptsize$\pm$1.0} & 3.7{\scriptsize$\pm$0.6} & 3.8{\scriptsize$\pm$0.8} & 4.4{\scriptsize$\pm$0.6} & \textbf{2.8}{\scriptsize$\pm$0.8} & \textbf{4.6}{\scriptsize$\pm$0.5} \\
        \bottomrule
    \end{tabular}}
    \vspace{5pt}
    \begin{minipage}[c]{0.51\textwidth}
        \centering
        \includegraphics[width=\linewidth]{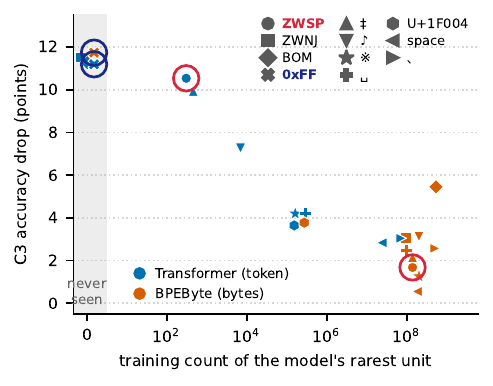}\\[-2pt]
        {\footnotesize (a) Accuracy drop vs.\ training count of the model's units}
    \end{minipage}\hfill
    \begin{minipage}[c]{0.46\textwidth}
        \centering
        \includegraphics[width=\linewidth]{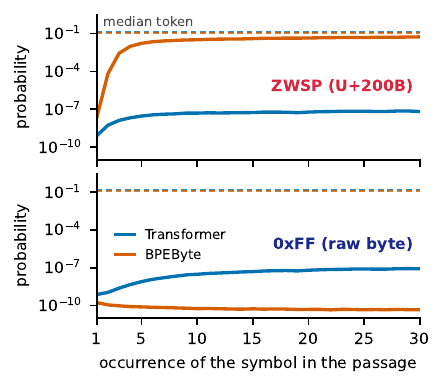}
        {\footnotesize (b) Probability of the symbol vs.\ its occurrence}
    \end{minipage}
    \captionof{figure}{Symbol ablation on C3: each symbol replaces ZWSP at the same positions in the passage and options.
    ZWNJ = zero-width non-joiner (U+200C), BOM = byte-order mark (U+FEFF). \textbf{(a) Accuracy drop against the training count
    of the model's rarest unit} (Transformer: token or byte-fallback piece; BPEByte: byte, counted in all text, so ZWSP's
    bytes occur ${>}10^{8}$ times although ZWSP itself occurs ${<}10^{3}$ times). Shaded: never seen in training. Overlapping markers are shifted slightly. \textbf{(b) Probability of ZWSP (top) and \zwff\
    (bottom) at their $k$-th occurrence in the passage} (geometric mean over passages); dashed: median probability of an
    ordinary token. Counts are estimated from a 1\,GB sample scaled to 50\,GB.}
    \label{fig:zw_symbols}
\end{table*}

\paragraph{A rule matched to BPEByte's patch length.} AUNet's default rule splits at whitespace, which is rare in Chinese, so its patches are six times longer than BPEByte's. To separate the effect of the rule from that of patch length, we retrain AUNet with the Fixed Pattern rule of Section~\ref{sec:parser_ablation}, closing patches every $3$ and $4$ bytes in turn ($3.40$ bytes per patch; Table~\ref{tab:zh_aunet}). With a matched patch length, most of the gap closes: BPB falls from $1.490$ to $1.125$, and downstream accuracy rises from $40.0$ to $48.3$, within the CI of BPEByte ($49.1$). A BPB gap to BPEByte remains ($1.125$ vs.\ $1.068$), similar to the one in English (Table~\ref{tab:parser_ablation_100m}). In retrieval, however, the Fixed Pattern rule reaches only $19.8\%$ on S-NIAH-zh, against $81.7\%$ for BPEByte and $79.0\%$ for the Transformer (S-NIAH-1/2/3: $24.7$/$26.8$/$7.9\%$; whitespace AUNet: $0.0\%$), as the same rule does in English at $100$M ($29.0$ vs.\ $79.2\%$; Table~\ref{tab:parser_robust_seeds}).

\paragraph{S-NIAH-zh.} We port S-NIAH-1/2/3 to Chinese with translated prompts. The haystack is held-out fineweb2-zh text of $1$k, $2$k, $4$k, and $8$k bytes ($250$ items per task and length), and the needle is a number (S-NIAH-1/2) or a UUID (S-NIAH-3). Scoring follows the English protocol (Appendix~\ref{app:protocol}).

Table~\ref{tab:zh_aunet} adds AUNet to Table~\ref{tab:zh}. AUNet uses AUNet's default
rule-based patcher (whitespace, punctuation and digits) with otherwise identical training.
Chinese has no spaces between words, so this patcher makes long patches ($21.25$ bytes per patch,
against $3.43$ for BPEByte). AUNet reaches $1.490$ BPB and $40.0$ downstream accuracy, well below
the other models. Its accuracy changes under perturbation are smaller, but it also has less
accuracy to lose, so we do not read them as robustness.
B/patch is the mean number of bytes per patch (per token for the Transformer) on the downstream inputs, and bold compares the Transformer and BPEByte only.

At GPT-2 Large scale (700M core), the conclusions of Table~\ref{tab:zh} hold. The BPB gap narrows
($1.000$ vs.\ $0.957$, against $1.068$ vs.\ $1.015$ at 300M), downstream accuracy stays within CI ($51.1$
vs.\ $51.8$), and zero-width insertion remains the only large robustness gap ($2.8$ vs.\ $9.7$).

\subsection{Zero-width analysis}
\label{app:zh_zw}

Averaged over C3 and HellaSwag, zero-width insertion (the zero-width space ZWSP, U+200B, after $15\%$ of Chinese characters) lowers \texttt{acc\_norm} by $8.2$ points for the Transformer and $1.3$ for BPEByte (Table~\ref{tab:zh}). The Transformer reads U+200B as one token that is rarely seen in training (${\sim}300$ occurrences), whereas BPEByte reads it as three bytes (\texttt{e2 80 8b}), each frequent as part of other characters. As U+200B recurs in a C3 passage, BPEByte learns it: the probability of its three bytes rises from $2{\times}10^{-8}$ at the 1st occurrence to $0.03$ at the 10th (Figure~\ref{fig:zw_symbols}b, top), whereas the Transformer's goes from $8{\times}10^{-10}$ to only $5{\times}10^{-8}$. Likelihood scoring multiplies the probability of an option by this value for every U+200B it contains, and for the Transformer these factors can outweigh the evidence from the option's content.

\paragraph{The drop follows how often the model's units occur in training.} Inserting ten other symbols at the same positions (Figure~\ref{fig:zw_symbols}a) shows that the Transformer's C3 drop falls as the training count of the symbol's token grows: symbols seen at most ${\sim}450$ times (ZWNJ, U+200C; BOM, U+FEFF; U+200B; and \ddag) lower accuracy by $9.9$--$11.5$ points, invisible or not, and symbols seen ${\sim}10^{5}$ times or more by $2.8$--$4.2$. BPEByte reads every multi-byte symbol through bytes seen ${\geq}10^{5}$ times, and its drop stays at most $3.8$--$5.4$. The raw byte \zwff, which never occurs in valid UTF-8, breaks BPEByte as well: it does not learn the byte from the passage, and C3 accuracy drops by $11.7$ points, as much as for the Transformer ($11.2$). What matters is whether the model's own units are trained, not whether it reads tokens or bytes.

\end{document}